\documentclass{article} 
\usepackage{iclr2027_conference,times}

\usepackage{amsmath,amsfonts,bm}

\def\eqref#1{equation~\ref{#1}}

\def\1{\bm{1}}

\DeclareMathAlphabet{\mathsfit}{\encodingdefault}{\sfdefault}{m}{sl}
\SetMathAlphabet{\mathsfit}{bold}{\encodingdefault}{\sfdefault}{bx}{n}

\usepackage[utf8]{inputenc} 
\usepackage[T1]{fontenc}    
\usepackage{hyperref}       
\usepackage{url}            
\usepackage{booktabs}       
\usepackage{amsfonts}       
\usepackage{nicefrac}       
\usepackage{microtype}      
\usepackage{xcolor}         
\usepackage{enumitem}
\usepackage{graphicx} 
\usepackage{amsmath}
\usepackage{amssymb}

\usepackage{booktabs}
\usepackage{tabularx}
\usepackage{array}
\usepackage{multirow}
\usepackage{subcaption}
\usepackage{booktabs} 
\usepackage{algorithm}
\usepackage{algorithmic}
\usepackage{listings}
\usepackage{longtable}
\usepackage{xcolor}
\usepackage{multirow}
\usepackage{colortbl}
\usepackage{wrapfig}
\usepackage{enumitem}
\usepackage{tikz}
\usetikzlibrary{arrows.meta, positioning, decorations.pathreplacing, calc, shapes.geometric, fit, backgrounds}
\usepackage{wrapfig}
\usepackage[most]{tcolorbox}
\usepackage{pifont} 
\newcolumntype{Y}{>{\raggedright\arraybackslash}X}

\definecolor{oursrowbg}{gray}{0.92}
\definecolor{bestpurple}{HTML}{7B2D8E}
\newcommand{\best}[1]{\textcolor{bestpurple}{\textbf{#1}}}

\newif\ifrebuttalmarked
\rebuttalmarkedfalse
\definecolor{rebuttalblue}{rgb}{0,0,0.8}
\DeclareRobustCommand{\rebuttalcolor}{\ifrebuttalmarked\color{rebuttalblue}\fi}
\DeclareRobustCommand{\rebuttal}[1]{{\rebuttalcolor #1}}
\newcommand{\agent}{\rebuttal{Agent}}
\newcommand{\cef}{CEF}
\newcommand{\ours}{\textsc{Transformal}}
\newcommand{\tfjudge}{\textsc{tf-judge}}
\newcommand{\tftrans}{\textsc{tf-translation}}

\newif\ifcomments
\commentstrue
\ifcomments
\newcommand{\todo}[1]{\textcolor{red}{[TODO: #1]}}
\newcommand{\zhe}[1]{\textcolor{blue}{[zhe: #1]}}
\else
\newcommand{\todo}[1]{}
\newcommand{\zhe}[1]{}
\fi

\title{\ours{}: Towards Semantically Faithful Formal Repository Translation in the Wild}

\author{Hantao Lou\thanks{Equal contribution.}, \ Zhe Ye$^{*}$, \ Hao Wang, \ Dawn Song \\
University of California, Berkeley}

\newcommand{\codeurl}{\url{https://github.com/sunblaze-ucb/transformal}}

\iclrfinalcopy
\begin{document}


\maketitle
\lhead{Preprint.}

\begin{abstract}

Large verified developments are scattered across proof systems with different logics, such as Coq, Isabelle, and Lean. \emph{Formal repository translation} enables their reuse across systems, but checking \emph{translation faithfulness}, i.e., whether a translation preserves the meaning of its source, is difficult, because it requires relating declarations across two logics. Most existing faithfulness metrics check a statement against a reference or an informal description within a single logic, so they do not directly apply to translation. To bridge this gap, we propose \textbf{counterexample-based faithfulness} (\cef{}), a reference-free metric that reduces faithfulness checking to counterexample finding. A counterexample consists of source and target inputs that semantically represent the same object but lead to incompatible observations. To make counterexample search more reliable and efficient, we build \ours{}, an LLM agent supported by four stages of program-analysis tools. The stages extract dependencies and elaborated signatures from the compilers, derive candidate inputs from branch conditions, and replay each candidate in both proof systems. To evaluate \ours{}, we construct \tfjudge{}, a benchmark of 297 expert-labeled declaration pairs from 18 real-world Coq and Isabelle repositories translated into Lean. \rebuttal{With GPT-5.6 Sol, \ours{} reaches 94.92\% accuracy and 93.30\% balanced accuracy, compared with 80.54\% and 78.33\% for the same model judging directly.} The counterexamples of \ours{} also provide precise feedback for translation by showing where a translation diverges. On our translation benchmark \tftrans{}, using \ours{} judge as feedback raises GPT-5.6 Sol's pass rate from 80.25\% to 92.48\%, four times the gain of compiler feedback. Counterexamples thus make translation faithfulness both measurable and repairable, and \ours{} finds them more reliably and efficiently than baselines.
Our code and data are available at \codeurl{}.
\end{abstract}

\section{Introduction}

Formal verification has produced large developments of verified software and mathematics \citep{klein2009sel4, blanchette2015mining, leroy2009compcert, boldo2011flocq, mathlib2020lean}. These developments are scattered across proof systems with different logics. Early tools translated such developments through semantics bridges for designated proof system pairs \citep{obua2006importing, keller2010hollight, kaliszyk2013scalable} or through a shared logical framework \citep{thire2018sharing}, but each works only for the systems it was built for, and manual ports require significant expert effort.

LLM agents offer a more general alternative, since they can translate statements and proofs between proof systems at scale \citep{viennot2025minif2f, stoskopf2025babel, wu2026itpeval, liu2026lean2isabelle}, and recent projects have used them to port whole repositories to Lean \citep{saraswat2026lflean,beneficial-ai-foundation_floatspec_2025,lou2026formalweaver}, although their correctness remains questionable. \emph{Formal repository translation} asks an agent to translate a verified repository from one proof system into another, while preserving its semantic functionalities. It could be treated as a formal-to-formal counterpart of \emph{autoformalization} \citep{wu2022autoformalization, azerbayev2023proofnet, feng2026theory}, with formal semantics on both sides.

In this work, we focus on translating Coq and Isabelle repositories into Lean, so that verified code and computer-science theory in well-developed proof systems \citep{blanchette2015mining} could be migrated to where much recent AI work on formal verification takes place \citep{ye2026verina, thakur2026clever, xin2026verisoftbench, ye2026vero}. \rebuttal{This need is concrete, as a large portion of computer science roadmap in Lean is already built in existing proof systems \citep{barrett2026cslib}; rebuilding this base by hand is rarely affordable \citep{boldo2011flocq}; and scattered efforts in separate systems prevent complex builds integrating multiple modules \citep{barrett2026cslib}. 
}

The main barrier in formal repository translation is \emph{faithfulness}, which requires each target declaration to preserve the behavior and proposition of its source declaration. As the proof systems differ, the agent must decide how to represent each source concept in the target, with errors propagating to downstream dependencies. Detecting errors in formal repository translation is also hard, because it requires relating declarations across two proof systems through their dependencies.

Existing methods check faithfulness only in restricted settings. Reference-based metrics compare statements with their reference in a single proof system \citep{liu2025rethinking,poiroux2025reliable,ye2026verina}, verified translation needs expert curated cross-system bridges that faithfully import the target back into the source system \citep{saraswat2026lflean}, and LLM judges give verdicts without reliable validations. This leaves an open question: 

\textit{How can we judge and improve agent performance on formal repository translation efficiently and accurately?}

\begin{figure}[t]
    \centering
    \includegraphics[width=\linewidth]{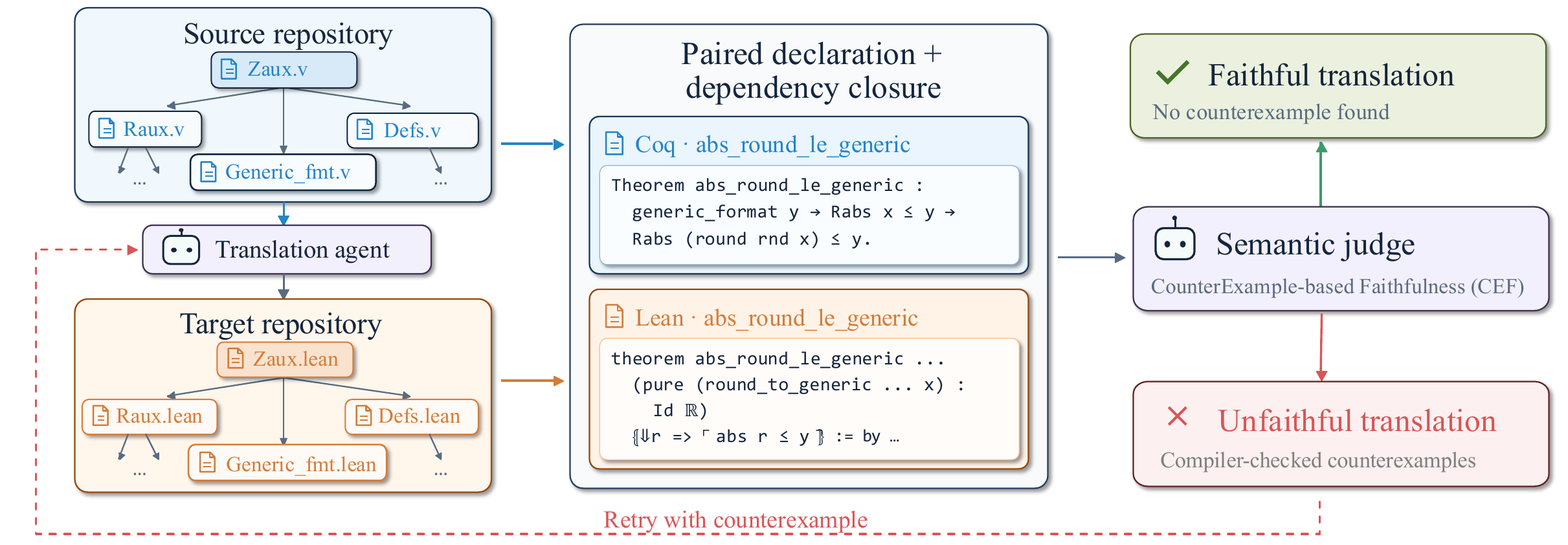}
    \caption{
    \textbf{Overview of \ours{}.} A translation agent translates a verified source repository into a target repository that preserves its dependency structure. For each translated declaration, \ours{} searches for a \rebuttal{two-sided replayed} counterexample using the dependency slices of the paired declarations. A counterexample returns to the agent as feedback.
    The acceptance branch denotes passing \cef{}: no counterexample is found and at least one matched example replays with agreeing observations.
    This is a search outcome, not a proof that the translation is faithful.
    }
    \label{fig:main}
    \vspace{-6mm}
\end{figure}

We propose \emph{counterexample-based faithfulness} (\cef{}), a reference-free metric that reduces faithfulness checking to counterexample finding (Section~\ref{sec:methods}). A declaration pair is unfaithful when it has a counterexample, in which source and target inputs represent the same value but lead to incompatible observations. Each side of a counterexample is checked in its own proof system, reducing the formal bridging effort from the entire codebase to the inputs and outputs of each counterexample.

To find counterexamples reliably and efficiently, we build \ours{} (Figure~\ref{fig:main}). In \ours{}, an LLM agent proposes candidates, and four stages of program-analysis tools supply the dependency context, elaborated signatures, and symbolic branch conditions of each pair and replay each candidate in both proof systems. \rebuttal{\ours{} is thus a neuro-symbolic judge: LLM conduct formal counterexample search, and its counterexample discoveries are checked natively in corresponding proof systems and serve as the evidence of final verdict.} Each counterexample also shows the translation agent where its translation diverges, so \ours{} can guide repairs.

To evaluate \ours{}, we build two benchmarks from real-world Coq and Isabelle repositories translated into Lean. The faithfulness judging benchmark \tfjudge{} contains 297 source-target declaration pairs, each labeled faithful or unfaithful by experts manually. The repository translation benchmark \tftrans{} contains 4 repositories with 1,185 source declarations to be translated into Lean. \rebuttal{On \tfjudge{}, \ours{} with GPT-5.6 Sol reaches 94.92\% accuracy, compared with 80.54\% when the same model judges the pairs directly (Table~\ref{tab:judge-main}).} \rebuttal{The translation experiment then tests whether the more accurate faithfulness judge from \ours{} also serves as a better feedback signal to existing translation agents.}
On \tftrans{}, three rounds of \ours{} feedback raise the share of GPT-5.6 Sol's declarations that satisfy \cef{} from 80.25\% to 92.48\%, four times the gain of compiler feedback (Figure~\ref{fig:translation-feedback}), and blind expert annotation of 150 translations shows that \cef{} stays about equally accurate under every feedback signal. \cef{} and \ours{} thus provide formal repository translation with an accurate, efficient, and reference-free faithfulness signal that both evaluates translation agents and guides their repairs.
\looseness=-1

\vspace{-2mm}
\paragraph{Contributions.} In summary, we make the following key contributions:
\begin{itemize}[leftmargin=*,topsep=2pt,itemsep=1pt]
  \item \textbf{A reference-free metric for translation faithfulness.}
  We propose \cef{}, which reduces faithfulness checking to counterexample finding with validation in corresponding proof system, so faithfulness can be checked across systems with reduced cross-system checks and no reference required.

  \item \textbf{An agentic framework for counterexample search.}
  We build \ours{}, a neuro-symbolic system which guides an LLM agent with compiler-derived program analysis tools and finds counterexamples more reliably and at lower cost than direct LLM agent judge.

  \item \textbf{Benchmarks and evaluation for translation faithfulness.}
  We construct \tfjudge{} and \tftrans{} from real-world Coq and Isabelle repositories translated to Lean, providing a testbed for progress on formal repository translation. Experiment results show that \ours{} judges faithfulness accurately, and its counterexamples improve agent translations.
\end{itemize}

\section{Background and Related Work}
\paragraph{Evaluating the faithfulness of autoformalization.}
Checking that a formal statement means what was intended is a central problem in autoformalization. Early work judged correctness by expert review and used overlap with reference formalizations only as a proxy \citep{wu2022autoformalization, azerbayev2023proofnet}. BEq and BEq+ instead prove a generated statement equivalent to a trusted reference in the same proof assistant \citep{liu2025rethinking, poiroux2025reliable}, and ShadowBench proves that it implies and is implied by auxiliary theorems derived from such a reference \citep{han2026shadowbench}. Other methods check a statement against its natural-language source, by testing whether autoformalization preserves the validity of reasoning steps \citep{cornish2026faithformbench}, by testing the generated specification against each atomic requirement \citep{ye2026intent}, or by asking an LLM judge \citep{leang2026magenta}. All of these methods relate a formal statement to an informal description or to a reference within a single logic. In contrast, \cef{} relates two formal declarations in different logics, and each counterexample is validated in both proof systems.

\paragraph{Scaling formal construction.}
Work on LLM-based verification has grown from standalone functions \citep{ye2026verina,thakur2026clever} to data-structure modules \citep{sun2026veristruct}, library tasks drawn from real repositories \citep{li2026p}, and multi-module repositories \citep{xin2026verisoftbench, ye2026vero}. Other systems formalize a textbook \citep{feng2026theory} or research papers in quantum computation \citep{ren2026merlean} as Lean libraries, or synthesize specifications \citep{wang2025preguss} and TLA+ models \citep{cheng2026specula} from program code. These works show that agents can build large formal artifacts, but they judge the meaning of what they build against curated specifications, informal sources, the original code, or human review. Formal repository translation instead starts from an existing formal repository, whose declarations fix the intended meaning of the target, and \cef{} uses this source to check faithfulness.

\paragraph{Translation between proof systems.}
Early tools translated proofs through manually curated bridges between specific system pairs \citep{obua2006importing, keller2010hollight, kaliszyk2013scalable} or through a shared logical framework \citep{thire2018sharing, blanqui2024hollight}. LLMs now translate statements \citep{viennot2025minif2f} and proofs \citep{stoskopf2025babel, liu2026lean2isabelle} between many pairs of systems, and ITPEval benchmarks both across Lean, Coq, Isabelle, and HOL Light \citep{wu2026itpeval}. These studies focus on isolated statements and proofs, and evaluate them by type checking, by equivalence to a reference statement, or by expert inspection. lf-lean certifies each translated statement of a whole textbook with an isomorphism proof in Coq and composes these certificates across dependencies \citep{saraswat2026lflean}, but this requires importing the Lean output back into Coq.
\cef{} avoids importing the whole target back into the source system, as each counterexample is checked in its own proof system; only the inputs and outputs of each counterexample must be matched across systems.

\rebuttal{%
\paragraph{Counterexamples in theorem proving.}
Counterexamples have been used to evaluate generated specifications against reference ones \citep{ye2026verina}, to disprove isolated false theorems in Lean \citep{li2026learning}, and to guide proof repair in Verus under a fixed specification \citep{yang2026exverus}. Each of these uses stays within one language, whereas a \cef{} counterexample shows that two individually valid declarations in different logics disagree, so the search must also relate declarations, inputs, and observations across two proof systems. \ours{} obtains these relations from the compilers: $S_0$ retrieves compiler-indexed dependencies, $S_1$ exposes elaborated binder roles and inherited assumptions, $S_2$ derives inputs from branch conditions, and $S_3$ replays both harnesses (Section~\ref{subsec:tiers}).
}%






\section{Counterexample-Based Faithfulness and \ours{}}
\label{sec:methods}

\subsection{Problem Formulation}
\label{subsec:formulation}

Let $R_s$ be a verified source repository and $R_t$ its translation into another proof assistant.
A repository consists of public declarations $D=\{d_1,\ldots,d_N\}$, such as definitions, theorems, structures, and type classes.
A translation consists of the target repository together with a declaration mapping $M$ that names the target counterpart $M(s)\in D_t$ of each source declaration $s\in D_s$.
The translation must supply $M$, because faithfulness is judged declaration by declaration and each judgment needs to know which target declaration stands for which source declaration.
We view each declaration $d$ as a map $d:X^d\rightarrow Y^d$ from inputs to observations.
An input is an argument of a definition or an instantiation of a theorem, structure, or type class.
The observation is the value that the definition returns, or whether the instantiated proposition is provable or refutable in the proof assistant. For a structure or type class, the observation is whether the instantiation is inhabited, so an instance that the target admits and the source excludes is a counterexample.
We write $a\equiv b$ when a source input or observation $a$ and a target input or observation $b$ semantically represent the same object, for example after reordering arguments or changing a numeral type.
This correspondence is a semantic assumption: native replay checks each observation, but does not certify the cross-language matching relation.
The relation must be justified from the paired public interfaces and their uses; choosing a relation merely to make outputs agree can conceal an unfaithful translation (Appendix~\ref{app:judge-failure-modes}).
A declaration pair $(s,t)$ is \emph{faithful} when matched inputs always lead to matched observations:
\begin{equation}
    \operatorname{F}(s,t)\iff\bigl(\forall x_s\in X^s,\ x_t\in X^t;\ x_s\equiv x_t\implies s(x_s)\equiv t(x_t)\bigr).
    \label{eq:faithful}
\end{equation}
A repository translation is \emph{semantically aligned} with its source when every source declaration is faithful to its counterpart:
\begin{equation}
    \operatorname{Aligned}(R_s,R_t)\iff\forall s\in D_s,\;\operatorname{F}\bigl(s,M(s)\bigr).
    \label{eq:repo-aligned}
\end{equation}
Target declarations outside the image of $M$ do not affect alignment, and Appendix~\ref{app:decomposition} shows that this definition agrees with a behavioral view in which a repository answers queries about its declarations.

\subsection{Counterexample-Based Faithfulness}
\label{subsec:counterexample}

\begin{figure}[!t]
    \centering
    \includegraphics[width=0.9\linewidth]{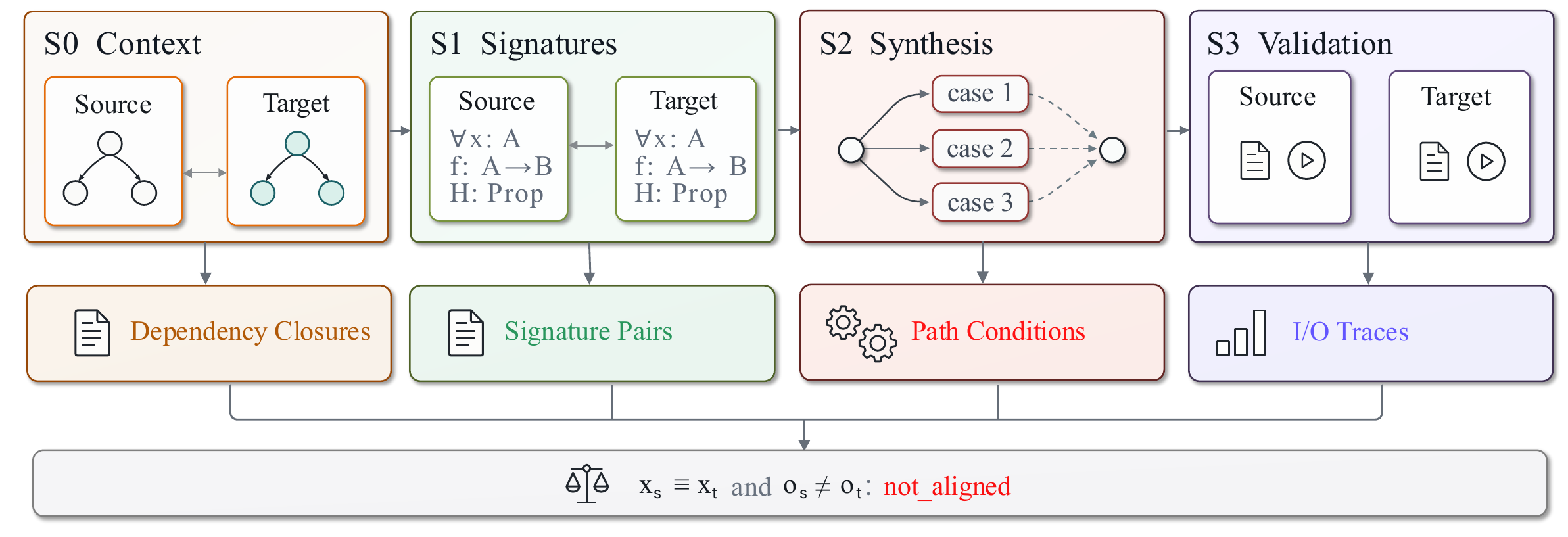}
    \caption{
    \textbf{Counterexample search in \ours{}.} Each stage produces the input of the next. $S_0$ selects a bounded dependency slice of each declaration, with its upstream definitions and downstream uses. $S_1$ matches the input roles of the two declarations from their elaborated signatures. $S_2$ derives equations and boundary values, from which the agent constructs a candidate that consists of paired inputs $x_s$ and $x_t$ and one harness per proof assistant. $S_3$ runs each harness in its own proof assistant without trust escapes such as \texttt{sorry} and returns the observations $o_s$ and $o_t$. A candidate with $x_s\equiv x_t$ and $o_s\not\equiv o_t$ is a counterexample and yields \texttt{not\_aligned}, and Appendix~\ref{app:worked-example} traces the stages on a benchmark pair.
    }
    \label{fig:judge_pipeline}
\end{figure}

Equation~\ref{eq:repo-aligned} reduces checking a repository translation to checking each declaration pair.
Each faithfulness judgment, however, quantifies over all matched inputs, and no finite search can establish it.
Its negation, however, needs only one witness:
\begin{equation}
    \neg\operatorname{F}(s,t)\iff\exists x_s\in X^s,\ x_t\in X^t;\; x_s\equiv x_t\;\land\;s(x_s)\not\equiv t(x_t).
    \label{eq:counterexample}
\end{equation}
We call a matched pair $(x_s,x_t)$ that satisfies Equation~\ref{eq:counterexample} a \emph{counterexample}.
Unlike a direct proof of Equation~\ref{eq:faithful}, which needs a formal bridge between the two logics \citep{keller2010hollight,thire2018sharing,saraswat2026lflean}, or an LLM verdict, which cannot be checked (Section~\ref{subsec:failure-modes}), a counterexample splits into two halves that each proof assistant checks on its own.
\rebuttal{Each proof assistant checks that its harness compiles without trust escapes such as axioms or \texttt{sorry} and that the harness applies the judged declaration to produce the stated observation.}
The only cross-language claims left are that the two inputs match and that the two observations differ, and both concern concrete values that are much easier to review than a claim about all inputs.
\rebuttal{The agent decides these two claims, because existing cross-system semantics do not cover the full range of input and output structures, and we call the resulting witness a \emph{two-sided replayed counterexample}.}

\emph{Counterexample-based faithfulness} (\cef{}) judges each pair by searching for a counterexample.
A counterexample replayed in both proof assistants refutes the pair and yields \texttt{not\_aligned}.
If the search finds none and at least one matched example has been replayed on both sides with agreeing observations, the pair satisfies \cef{} and is judged \texttt{aligned}. A pair that meets neither requirement after the repair rounds receives no verdict and counts as an error. A \texttt{not\_aligned} verdict carries evidence checked in both proof assistants, whereas an \texttt{aligned} verdict means that the search found no counterexample and at least one matched example agreed on both sides, so the quality of \cef{} depends on how well the search locates counterexamples (Section~\ref{subsec:tiers}).
Because Equation~\ref{eq:repo-aligned} requires every declaration pair to be faithful, we score a repository translation by the share of source declarations that have a compiling counterpart satisfying \cef{}, which measures how close the translation is to alignment.

A counterexample also carries more information than a verdict.
It names a concrete input on which the two declarations diverge and shows both observations.
A translation agent can use this information to locate and repair the defect, and it can confirm the repair by replaying the same counterexample.

\subsection{\ours{}: Effective Counterexample Search}
\label{subsec:tiers}

\ours{} searches for counterexamples with an LLM agent.
For each pair $(s,t)$, the agent receives the dependency contexts $C_s$ and $C_t$, which contain the upstream definitions, inherited assumptions, and downstream uses of the two declarations.
It proposes candidate counterexamples, each consisting of a matched input and one harness per proof assistant that computes the observation for that input.
Proposing a valid candidate requires facts that the source text states only implicitly, such as which inputs correspond, which premises each declaration carries, and where each definition branches.
Four stages of program-analysis tools supply these facts from the native toolchains (Figure~\ref{fig:judge_pipeline}, and Table~\ref{tab:tiers} in Appendix~\ref{app:judge-failure-modes}).

Each stage supplies a fact that the agent would otherwise have to infer from source text, which is why adding stages makes \ours{} both more accurate and cheaper (Section~\ref{subsec:ablations}).
$S_0$ retrieves the dependency slice of the pair from the compiler indexes, including downstream uses that show which representation the target is meant to encode.
The slice fixes what each declaration means but not how their inputs correspond, so $S_1$ compares the elaborated signatures to match inputs by role and to find inputs that one side accepts and the other rejects.
To find where matched inputs diverge, $S_2$ applies symbolic execution to the equations in the slice and returns boundary values around each branch condition.
$S_3$ then compiles and replays each candidate in both proof assistants and returns compiler diagnostics to the agent when a harness fails.
It also requires that both harnesses apply the judged declaration itself and enforces the evidence rule for \texttt{aligned} verdicts, so the agent can neither mistake a helper's divergence for the pair's nor accept a pair without testing it.

\begin{figure}[t]
\centering
\includegraphics[width=\linewidth]{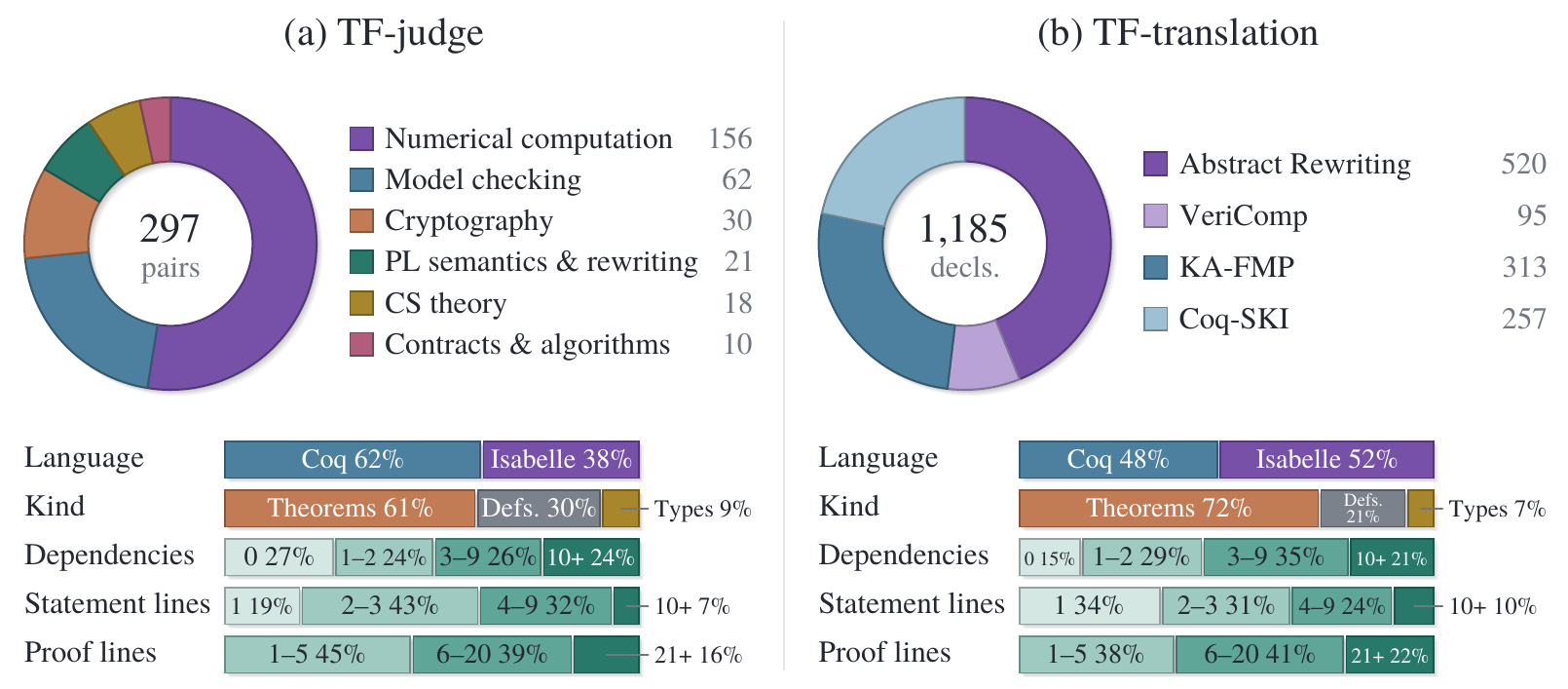}
\caption{Composition of \tfjudge{} and \tftrans{}. The donuts give the application domains of the 297 judging pairs and the repositories of the 1,185 source declarations. The bars describe the source declarations of each benchmark: the source language, the declaration kind (theorems, definitions, and types and interfaces, in this order), the number of declarations of the same repository that the declaration depends on transitively, the number of lines of its statement, and the number of lines of its proof. The proof bar covers the declarations that have a proof, which are 184 pairs of \tfjudge{} and 865 declarations of \tftrans{}.}
\label{fig:bench-composition}
\end{figure}

\section{Benchmark Construction}
\label{sec:benchmark}

We build two benchmarks from real-world Coq and Isabelle repositories.
\tfjudge{} measures how accurately a judge decides whether a translated declaration is faithful, and \tftrans{} measures how faithfully an agent translates a whole repository into Lean.

\paragraph{Repositories and candidate translations.}
Our catalog contains 19 real-world source projects, 10 in Coq and 9 in Isabelle, spanning numerical computation, model checking, cryptography, programming-language semantics, theoretical computer science, and smart contracts.
Target candidates come from repository-scale agent translations into Lean and from existing Lean translations, such as FloatSpec~\citep{beneficial-ai-foundation_floatspec_2025}, a Lean port of Coq's Flocq library. GPT-5.6 Sol produces the agent translations with the existing agent pipeline of the FloatSpec repository \rebuttal{\citep{lou2026formalweaver}}.
Each agent translation supplies the declaration mapping $M$ by recording the target counterpart of every source declaration. For existing translations such as FloatSpec, which keep the source names and file structure, we recover $M$ by matching names and elaborated signatures. For each candidate, we record the source-target declaration pairs given by $M$, their compiler-elaborated interfaces, and the declarations that each one depends on and is used by.

\paragraph{\tfjudge{}: translation faithfulness judging.}
Each \tfjudge{} instance consists of a source declaration $s$, its target counterpart $t$, and their dependency contexts $C_s$ and $C_t$ (Section~\ref{subsec:tiers}).
A judge receives $(s,t,C_s,C_t)$ and decides whether $t$ is faithful to $s$.
The benchmark contains 297 pairs from 18 source projects and 22 translation tasks, since four projects have two target translations each.
We use faithful/unfaithful for declaration semantics, semantically aligned for repository semantics, and \texttt{aligned}/\texttt{not\_aligned} for the recorded labels and judge outputs.
Formal-methods experts labeled each pair as \texttt{aligned} (faithful) or \texttt{not\_aligned} (unfaithful), which gives 234 faithful and 63 unfaithful pairs.
\tfjudge{} is a deliberately difficult diagnostic set rather than a sample of typical translations.
\rebuttal{%
We select the pairs on which automated judges disagree.
From the 5,097 translated declarations, a rule-based filter removes incomplete and very short items and leaves 4,513, and two independent judging rounds with GPT-5.5 disagree on 870 of them.
Two experts annotated the 200 pairs with the largest confidence gaps and discarded 8 whose alignment was hard to define, which gives the 192-pair \emph{hard suite}.
The hard suite is concentrated in Coq sources and in the \texttt{aligned} label, so we added 105 Isabelle pairs selected by the same procedure (Appendix~\ref{app:benchmark-composition}).
Both experts have PhD-level expertise in programming languages and experience with Lean and other proof assistants.
They fixed all labels before any method was evaluated, and they agree on 59 of 60 independently re-labeled pairs (Cohen's $\kappa=0.97$).
}%
Because faithful pairs dominate, we report macro-F1, MCC, and balanced accuracy alongside accuracy.
The pairs cover six domains, and numerical computation, with 156 FloatSpec pairs, is the largest (Appendix~\ref{app:domain-analysis}).
The source repositories and FloatSpec are public, but the agent-produced translations and all labels are new, so no evaluated model can have seen the verdicts during training.
\looseness=-1

\paragraph{\tftrans{}: repository translation.}
Each \tftrans{} task gives the agent a source repository together with its native toolchain and dependency structure, and asks for a Lean repository together with the declaration mapping $M$, which names the target counterpart of each source declaration. A source declaration without a counterpart counts as a failure.
\tftrans{} contains four repositories, Coq-SKI and KA-FMP from Coq and VeriComp and Abstract Rewriting from Isabelle, with 1,185 source declarations in total.
A translated declaration is correct only if it compiles and satisfies \cef{}, and we report the fraction of source declarations that are correct.
\looseness=-1
\paragraph{Benchmark statistics.}
Figure~\ref{fig:bench-composition} summarizes both benchmarks.
\tfjudge{} covers six application domains and both source languages, and 61\% of its pairs are theorems.
Its statements are short, since 62\% of them span at most three lines, but half of the source declarations depend transitively on three or more declarations of the same repository and 24\% on ten or more.
A judge must therefore resolve the meaning of a pair from its repository context rather than from the two statements alone.
\tftrans{} has a similar profile.
Of its declarations, 56\% depend on three or more others, and 73\% carry a proof that the agent must also translate.
\looseness=-1

\section{Experiments \& Evaluation}
\label{sec:experiments}

\begin{table*}[htbp]
\centering
\rebuttalcolor
\caption{\rebuttal{Translation faithfulness judging on \tfjudge{}. All metrics use the pairs on which a method returns a definitive verdict, and Table~\ref{tab:judge-error-rates} gives the undecided rates. Bal.\ acc.\ is the mean of faithful and unfaithful recall. Purple bold marks the best result per column within each model.}}
\label{tab:judge-main}
\scriptsize
\setlength{\tabcolsep}{11pt}
\renewcommand{\arraystretch}{0.95}
\begin{tabular}{@{}llrrrr@{}}
\toprule
\textbf{Model} & \textbf{Method} & \textbf{Acc.\ (\%)} & \textbf{Macro-F1 (\%)} & \textbf{MCC} & \textbf{Bal.\ acc.\ (\%)} \\
\midrule
N/A & Round-trip + BEq & 22.56 & 19.38 & 0.061 & 50.85 \\
\midrule
GPT-5.6 Sol & Raw LLM & 80.54 & 74.44 & 0.507 & 78.33 \\
 & Agent & 79.63 & 74.07 & 0.494 & 76.96 \\
 & Agent+Budget & 81.14 & 74.80 & 0.510 & 78.17 \\
 & Agent+CE & 84.15 & 76.37 & 0.527 & 76.53 \\
\rowcolor{oursrowbg}
\multicolumn{1}{@{}>{\columncolor{oursrowbg}[0pt][\tabcolsep]}l}{} & \ours{} & \best{94.92} & \best{92.56} & \best{0.852} & \multicolumn{1}{>{\columncolor{oursrowbg}[\tabcolsep][0pt]}r@{}}{\best{93.30}} \\
\midrule
Claude Opus 5 & Raw LLM & 81.53 & 75.09 & 0.515 & 78.52 \\
 & Agent & 80.82 & 75.10 & 0.521 & 79.14 \\
 & Agent+Budget & 79.12 & 73.05 & 0.484 & 77.47 \\
 & Agent+CE & 91.19 & 87.01 & 0.756 & \best{92.18} \\
\rowcolor{oursrowbg}
\multicolumn{1}{@{}>{\columncolor{oursrowbg}[0pt][\tabcolsep]}l}{} & \ours{} & \best{97.67} & \best{87.85} & \best{0.760} & \multicolumn{1}{>{\columncolor{oursrowbg}[\tabcolsep][0pt]}r@{}}{85.30} \\
\midrule
GLM 5.3 & Raw LLM & 78.41 & 68.12 & 0.396 & 74.13 \\
 & Agent & 79.87 & 70.81 & 0.440 & \best{75.67} \\
 & Agent+Budget & 75.76 & 69.68 & 0.427 & 74.76 \\
 & Agent+CE & 83.41 & \best{76.23} & 0.525 & \best{75.67} \\
\rowcolor{oursrowbg}
\multicolumn{1}{@{}>{\columncolor{oursrowbg}[0pt][\tabcolsep]}l}{} & \ours{} & \best{94.35} & 75.16 & \best{0.541} & \multicolumn{1}{>{\columncolor{oursrowbg}[\tabcolsep][0pt]}r@{}}{69.56} \\
\midrule
DeepSeek V4 Pro & Raw LLM & 64.94 & 49.13 & 0.019 & 51.23 \\
 & Agent & 70.59 & 59.45 & 0.244 & 65.70 \\
 & Agent+Budget & 78.11 & 72.31 & 0.477 & 77.41 \\
 & Agent+CE & 86.89 & 79.67 & 0.609 & \best{84.40} \\
\rowcolor{oursrowbg}
\multicolumn{1}{@{}>{\columncolor{oursrowbg}[0pt][\tabcolsep]}l}{} & \ours{} & \best{95.45} & \best{82.12} & \best{0.654} & \multicolumn{1}{>{\columncolor{oursrowbg}[\tabcolsep][0pt]}r@{}}{77.95} \\
\bottomrule
\end{tabular}
\end{table*}

\subsection{Experiment Setup}

\paragraph{Judges.}
We evaluate four models, GPT-5.6 Sol \citep{singh2025openai} with high reasoning effort, Claude Opus 5 \citep{anthropic2026claudeeopus5}, GLM 5.3, and DeepSeek V4 Pro \citep{xu2026deepseek}, and run every agent in the Codex harness \citep{openai_codex_2025}.
For each model, we compare \ours{} with two baselines \rebuttal{and two controls}.
\emph{Raw LLM} judges a compact source-target case in a single prompt without tools, and \emph{\agent{}} judges it as an agent with file and execution tools but without the stages of \ours{}.
\rebuttal{%
\emph{Agent+CE} adds counterexample-search instructions to Agent without the stages of \ours{}, and \emph{Agent+Budget} keeps the generic instructions and prompts the agent to continue checking until a completed turn reaches the token budget of \ours{} for that case.
}%
A model-independent baseline, Round-trip + BEq, exports the Lean target back into Coq, as in lf-lean \citep{saraswat2026lflean}, and proves bidirectional obligations against the source, as in BEq \citep{liu2025rethinking,poiroux2025reliable}.
We score judges against the expert labels of \tfjudge{} with accuracy, macro-F1, MCC, and balanced accuracy.
\rebuttal{We compute these metrics on the pairs with a definitive verdict, and Appendix~\ref{app:domain-analysis} reports the undecided rates and the accuracy over all 297 pairs.}

\paragraph{Translation.}
Each agent first translates each \tftrans{} repository into Lean and then refines its translation for three rounds under one of three feedback signals: compiler feedback (Lean build and test diagnostics), LLM judge feedback (Raw LLM verdicts and rationales), or \ours{} feedback (verdicts with their counterexamples).
All other settings are identical across conditions (Appendix~\ref{app:translation-results}), and Appendix~\ref{app:configuration} lists the configuration of every judging method.
We score each translation by the share of source declarations that have a compiling counterpart satisfying \cef{}, computed by \ours{} with GPT-5.6 Sol, and count missing declarations and declarations without a definitive verdict as failures.

\subsection{Experiment Results: Translation Faithfulness Judging}
\label{subsec:judge-results}

\rebuttal{%
\paragraph{Overall Performance}
Table~\ref{tab:judge-main} compares \ours{} with the baselines and controls.
With GPT-5.6 Sol, \ours{} reaches 94.92\% accuracy, compared with 80.54\% for Raw LLM and 79.63\% for Agent.
\ours{} also decides more pairs, since Raw LLM and Agent return no definitive verdict on 76 and 81 of the 297 pairs while \ours{} leaves only 2 undecided, and counting undecided pairs as errors widens the gap (Appendix~\ref{app:domain-analysis}).
\ours{} is also more accurate in both directions, since it falsely rejects 3.85\% of the faithful pairs and falsely accepts 9.52\% of the unfaithful pairs, compared with 13.25\% and 19.05\% for Raw LLM (Table~\ref{tab:judge-error-rates}).
The gain is statistically significant, since \ours{} is correct on 106 pairs that Raw LLM misses and wrong on only 4 that Raw LLM judges correctly (exact McNemar $p<10^{-25}$, Appendix~\ref{app:statistics}).
Tool access alone does not produce these gains, since Agent stays within 6 points of Raw LLM for every model.
The other three models show the same ordering, where \ours{} reaches 94.35\% to 97.67\% and the strongest control reaches 83.41\% to 91.19\%.
The exception is the balanced accuracy of GLM 5.3, which drops from 74.13\% to 69.56\% because GLM 5.3 rarely completes a counterexample search on unfaithful pairs.
Round-trip + BEq can export only 30.43\% of the Coq-to-Lean cases back into Coq, so it accepts almost no faithful pair and reaches 22.56\% accuracy.
}%

\paragraph{Domains and languages} 
Table~\ref{tab:judge-domain} in Appendix~\ref{app:domain-analysis} breaks down the GPT-5.6 Sol results by application domain and source language. \ours{} reaches between 90.00\% and 96.67\% accuracy in every subset, while the baselines range from 0.00\% to 80.95\%. The baselines fail in different ways depending on how the translation changes the source. Coq translations such as FloatSpec often change the surface representation but preserve the meaning, and the baselines over-reject them. Raw LLM and \agent{} accept only 54.19\% and 45.81\% of the faithful Coq pairs, compared with 95.48\% for \ours{}. Isabelle translations often keep the surface syntax but lose implicit context, such as locale assumptions and inherited class premises, and the baselines over-accept them. Both baselines detect only 32.35\% of the unfaithful Isabelle pairs, compared with 91.18\% for \ours{}. Because \ours{} decides from replayed observations rather than surface similarity, its faithful and unfaithful recall differ by less than 6 points on both languages, while the gap for the baselines ranges from 28 to 50 points. \rebuttal{%
The result does not depend on FloatSpec, because on the 141 pairs outside it \ours{} judges 93.62\% correctly, compared with 58.16\% for Raw LLM and 63.12\% for Agent.
The ordering also holds on 98 randomly sampled translations, where \ours{} judges 97 correctly, Agent 93, and Raw LLM 91 (Appendix~\ref{app:benchmark-composition}).
}%
Appendix~\ref{app:domain-analysis} gives the per-subset error breakdown and the detailed cases, and Appendix~\ref{app:statistics} breaks the results down by declaration kind and dependency size and lists every pair.


\subsection{Experiment Results: Repository Translation}
\label{subsec:translation-results}

\begin{figure}[t]
\centering
\includegraphics[width=\linewidth]{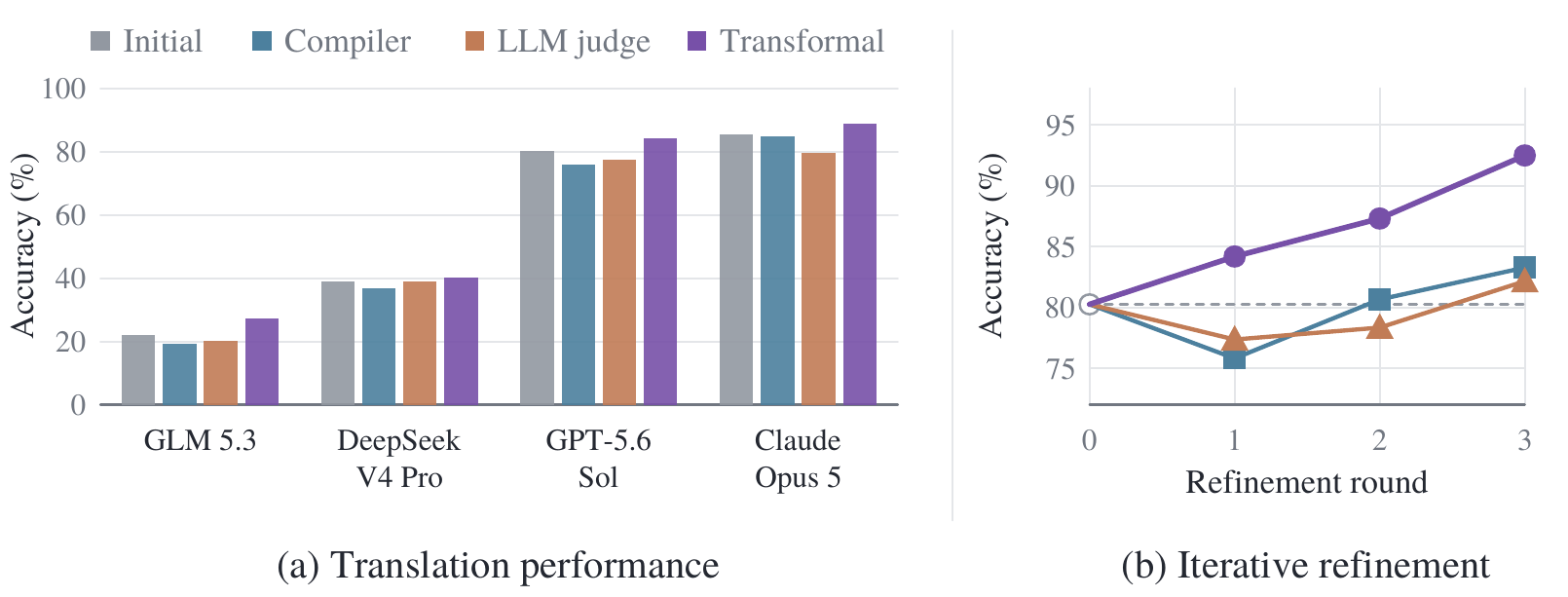}
\caption{Repository translation on \tftrans{} under compiler diagnostics, Raw LLM judge feedback, and \ours{} counterexample feedback.
Both vertical axes show the percentage of source declarations with a compiling target counterpart satisfying counterexample-based faithfulness (\cef{}), scored by \ours{} with GPT-5.6 Sol.
Missing counterparts, compilation failures, and inconclusive judgments count as failures.
(a) The horizontal axis groups translation models; bars show the initial translation and the result after one refinement round under each feedback signal.
(b) The horizontal axis is the refinement round for GPT-5.6 Sol, with round 0 denoting the shared initial translation.
The open circle and dashed horizontal line mark initial accuracy; filled markers show rounds 1--3.}
\label{fig:translation-feedback}
\end{figure}

\paragraph{Results} \ours{} feedback is the only signal that improves translations for every model (Figure~\ref{fig:translation-feedback}(a)). Initial accuracy ranges from 21.92\% for GLM 5.3 to 85.33\% for Claude Opus 5. After one round, \ours{} feedback raises the accuracy of every model, by up to 5.47 points for GLM 5.3, while compiler and LLM judge feedback lower it for every model. Over three rounds with GPT-5.6 Sol (Figure~\ref{fig:translation-feedback}(b)), \ours{} feedback is the only signal that improves in every round. It raises accuracy from 80.25\% to 92.48\%, a gain of 12.23 points and four times the 3.02-point gain of compiler feedback, the best baseline signal. The gap follows from the accuracy of the signal. The Raw LLM judge falsely rejects 31 of the 234 faithful pairs in \tfjudge{}, and these findings direct the agent to rewrite declarations that are already faithful. \ours{} falsely rejects only 9 (Table~\ref{tab:judge-domain-errors}) and backs each finding with a counterexample replayed in both proof assistants. Even with \ours{} feedback, 7.52\% of source declarations do not meet the compilation-and-\cef{} criterion after three rounds, so repository translation remains far from solved. Appendix~\ref{app:translation-results} reports the per-model and per-round results.

\rebuttal{%
\paragraph{Expert validation}
\ours{} both scores the translations and produces one of the feedback signals, so two formal-verification experts blindly annotated 150 translations from the runs of Figure~\ref{fig:translation-feedback}.
\cef{} agrees with the expert labels on 92 of the first 100, which cover every round and feedback signal for 10 source declarations, and on all of the other 50, which are sampled at random.
\cef{} agrees with the experts on 28, 29, and 29 of the 30 translations refined with compiler, LLM judge, and \ours{} feedback, so it is about equally accurate under all three signals.
Each round is also scored by a fresh search rather than by replaying the counterexamples supplied as feedback, so a repair that only fits a reported counterexample does not pass automatically (Appendix~\ref{app:translation-failure-modes}).

\paragraph{Other translation directions}
To test a target other than Lean, we ran the three feedback conditions with GPT-5.6 Sol on the 74 Lean-to-Isabelle problems of ITPEval \citep{wu2026itpeval}, where three rounds of \ours{} feedback raise the number of valid target proofs from 3 to 15, compared with 11 under compiler feedback and 7 under LLM judge feedback.
On 281 Isabelle-to-Lean miniF2F problems of ITPEval, \ours{} judges 277 refined translations \texttt{aligned} while the reference-based BEq accepts 58, and we proved in Lean that at least 121 of the translations that BEq rejects are equivalent to the reference statement (Appendix~\ref{app:other-directions}).
}%

\subsection{Failure Mode Analysis}
\label{subsec:failure-modes}

\paragraph{Judge failure modes} The baseline errors rarely come from reasoning about the formulas themselves. We manually inspected the definitive errors of Raw LLM and \agent{} with GPT-5.6 Sol and grouped them into six failure modes (Table~\ref{tab:judge-failure-modes} in Appendix~\ref{app:judge-failure-modes}). In most of them, the baselines compute the relevant values correctly but choose the wrong cross-language correspondence before computing. For example, they pair binders by position rather than by role (F1), or they read a target that admits more instances as a harmless extension of the input domain (F2). They also make these errors with high confidence. On the 192-pair hard suite, every one of the 32 and 30 definitive errors of the two baselines carries a confidence of at least 0.98. \ours{} addresses each failure mode with a deterministic stage rather than more LLM reasoning. The compiler indexes of $S_0$ and $S_1$ fix the correspondence, $S_2$ turns branch conditions into concrete inputs, and $S_3$ replays both sides and rejects evidence that does not bind to the judged declaration. The remaining errors of \ours{} concern the matching relation $\equiv$ on inputs and observations (Section~\ref{subsec:formulation}), which the proof assistants validate only locally. Most false acceptances come from a matching relation that explains a real difference away, and most false rejections attach a valid observation to the wrong public interface. Appendix~\ref{app:judge-failure-modes} describes each failure mode and the remaining errors with concrete cases.

\paragraph{Translation failure modes} The three feedback signals differ in what they tell the translation agent, which explains the trends in Figure~\ref{fig:translation-feedback}. Compiler feedback is precise but stops once a declaration type-checks. Its diagnostics are also attached identically to every declaration in a failing module, and in VeriComp all 40 findings repeat the same unknown-constant errors. LLM judge feedback is mostly not actionable. With GPT-5.6 Sol, all 42 semantic findings on Coq-SKI and 34 of the 35 on VeriComp are \texttt{uncertain} verdicts that cite missing context, so the agent rewrites declarations that were already faithful and introduces regressions. \ours{} feedback instead gives each \texttt{not\_aligned} finding a matched input and two replayed observations, which the agent can check its repair against. Some defects persist even with \ours{} feedback, mainly representation changes that no local edit can fix and repairs that fit the reported witness but not the underlying semantics. Appendix~\ref{app:translation-failure-modes} details each signal and the remaining defects with concrete cases, and a controlled study in Appendix~\ref{app:controlled-studies} isolates the contribution of the executable counterexample.


\subsection{Ablations and Efficiency}
\label{subsec:ablations}

\begin{figure}[t]
\centering
\includegraphics[width=\linewidth]{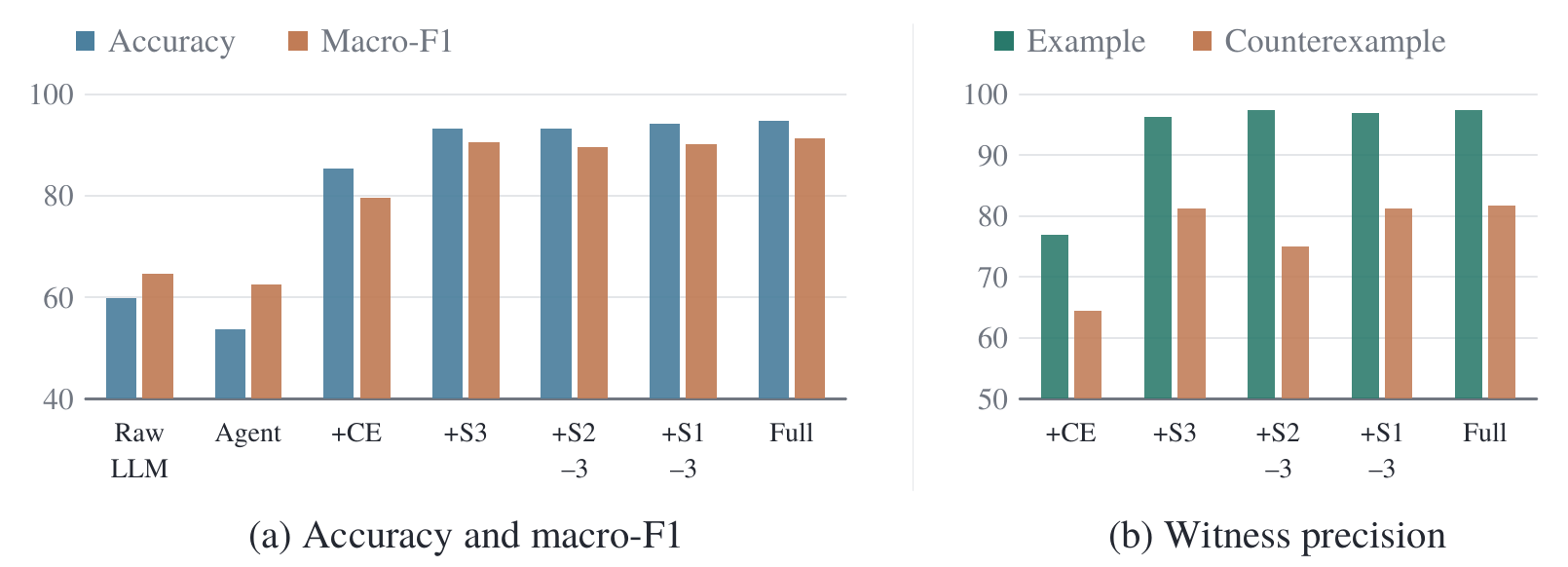}
\caption{Ablation of \ours{} with GPT-5.6 Sol on the 192-pair hard suite.
Configurations are cumulative: $+$CE adds the counterexample-search instruction to Agent, and $+S_3$ to Full add the stages of \ours{}.
(a) Accuracy and macro-F1 (\%).
(b) Share of proposed examples and counterexamples that replay on both sides and agree with the label (\%).}
\label{fig:tier_ablation}
\end{figure}



\begin{figure}[t]
\centering
\includegraphics[width=\linewidth]{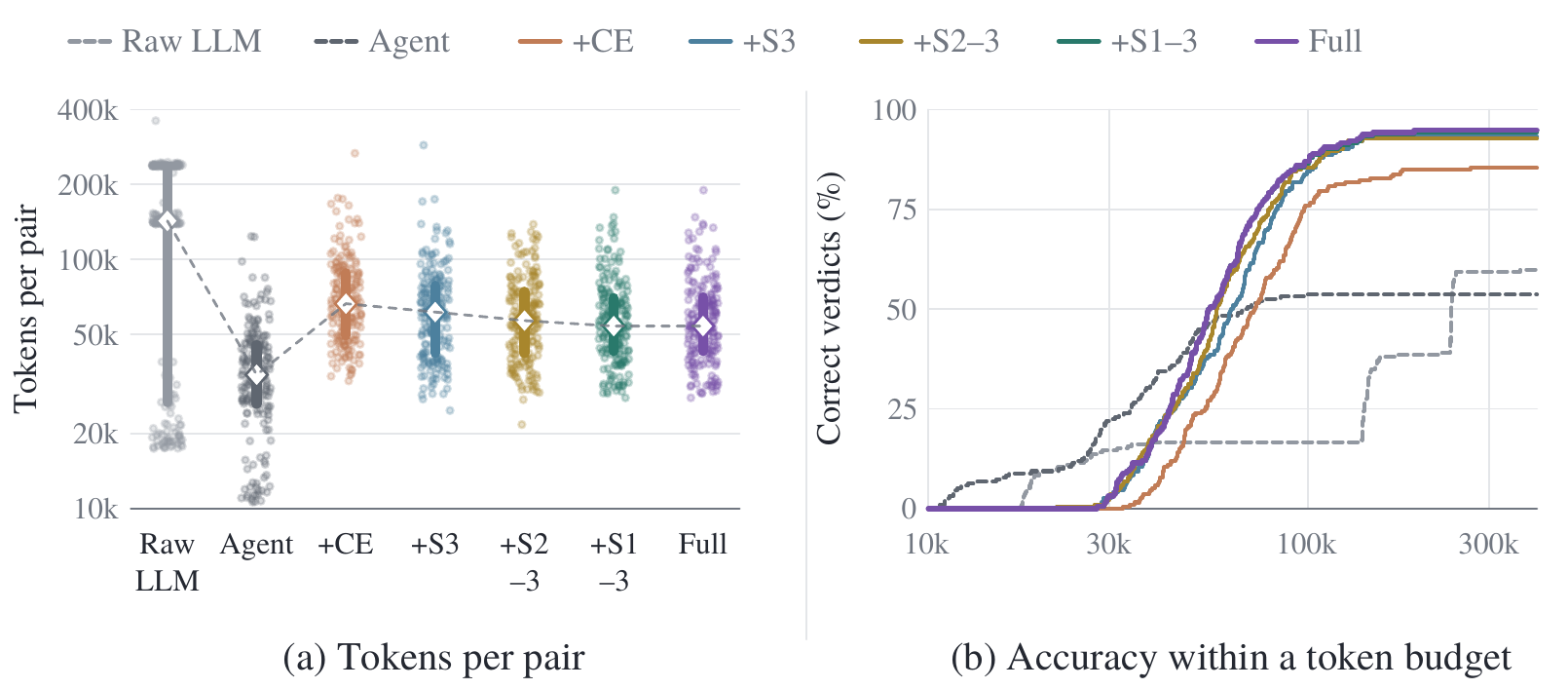}
\caption{Token use of the ablation configurations with GPT-5.6 Sol on the 192-pair hard suite.
(a) Model tokens per pair, summed over attempts. Dots are pairs, bars span the interquartile range, and diamonds mark medians.
(b) Share of the 192 pairs that receive a correct verdict within a given number of tokens.}
\label{fig:token-cost}
\end{figure}

\paragraph{Ablation on \ours{} Component} Figure~\ref{fig:tier_ablation} traces accuracy and witness precision as the components of \ours{} are added one at a time, and Figure~\ref{fig:token-cost} shows their token use. Tool access alone does not help, since Agent reaches 53.6\% against 59.9\% for Raw LLM. The counterexample-search instruction then raises accuracy to 85.4\%, so counterexample search is the main source of the gain. The stages of Section~\ref{subsec:tiers} then raise accuracy monotonically to 94.8\%, while token use falls and witness precision rises, so compiler information makes \ours{} both more accurate and cheaper.

\rebuttal{%
\paragraph{Criterion and Budget Controls}
The two controls of Table~\ref{tab:judge-main} repeat the central comparison of the ablation on all 297 pairs.
With GPT-5.6 Sol, counterexample instructions alone raise the accuracy of Agent from 79.63\% to 84.15\%, and a larger token budget alone raises it to 81.14\%.
Neither the criterion nor extra compute explains the gain, since both controls remain more than 10 points below \ours{}, whose stages supply compiler-derived facts that reduce the effort of search and elaboration.
Agent+CE also uses no more tokens than Agent+Budget for every model, for example 131.55k against 262.09k per case with GPT-5.6 Sol (Appendix~\ref{app:controls}).
}%

\paragraph{Repeated Runs}
Repeated sampling does not close the gap either.
Three independent Raw LLM passes with GPT-5.6 Sol on a fixed subset of 58 pairs change accuracy by at most 3.44 points, and majority voting recovers nothing.
Forty-five of the 58 pairs receive the same verdict in all three passes, and 21 of them are wrong every time, so the baseline errors are systematic rather than sampling noise (Appendix~\ref{app:repeated-runs}).

\paragraph{Analysis of Cost Efficiency}



Adding program-analysis stages makes \ours{} cheaper rather than more expensive. As Figure~\ref{fig:token-cost}(a) shows, token usage per case falls from 140.3k for Raw LLM to 60.7k for the full \ours{}, a 2.3$\times$ reduction, and the cost per correct verdict falls 3.7$\times$, from \$0.92 to \$0.25. Deterministic tools compute facts that the LLM would otherwise infer through long reasoning or repeated attempts. Raw LLM must read the whole dependency closure in a single prompt, so 99.1\% of its tokens are input tokens. \ours{} instead retrieves bounded dependency slices and elaborated interfaces on demand. Its witnesses are also rejected less often by the two-sided validation, so the number of model attempts per case falls from 1.354 with counterexample generation alone to 1.151 with all stages. Among the stages, $S_3$ accounts for most of the accuracy gain and the others add little, so lighter configurations suit tight compute budgets. Appendix~\ref{app:cost} gives the full token and cost breakdown and discusses the proof cost of faithful specifications. Appendix~\ref{app:case-analysis} shows which pairs each stage corrects, and Appendix~\ref{app:first-counterexample-cost} measures the search effort up to the first counterexample.

\paragraph{Accuracy within a Token Budget}
Figure~\ref{fig:token-cost}(b) combines accuracy and cost by counting the pairs that receive a correct verdict within a given number of tokens.
Each added stage moves the curve toward smaller budgets.
Within 75k tokens per pair, the full pipeline judges 76\% of the pairs correctly, compared with 53\% for $+$CE and 52\% for Agent.
Agent is the cheapest configuration, but its accuracy stops at 53.6\%.
Raw LLM reads the whole dependency closure in one prompt, so below 140k tokens it judges at most 17\% of the pairs correctly.
A pair counts once its completed run has reached a correct verdict within the budget, since the runs themselves had no token limit, and the budgets exclude the local compilation and symbolic evaluation that the stages add.

\section{Conclusion}
\label{sec:conclusion}

We introduced counterexample-based faithfulness (\cef{}), which reduces checking the faithfulness of a formal repository translation to finding counterexamples for its declaration pairs, and \ours{}, which searches for such counterexamples with an LLM agent supported by program analysis in both proof assistants.
\rebuttal{On \tfjudge{}, \ours{} with GPT-5.6 Sol reaches 94.92\% accuracy, compared with 80.54\% for direct LLM judgment and 81.14\% for a generic agent with a matched token budget.}
On \tftrans{}, its counterexamples serve as feedback that raises the share of GPT-5.6 Sol's declarations that satisfy \cef{} from 80.25\% to 92.48\% in three rounds, four times the gain of compiler feedback.
We hope that \cef{}, \ours{}, and our benchmarks will serve as a foundation for agents that translate verified developments faithfully across proof assistants, so that results proved in one system can be reused in others.

\paragraph{Future work.}
Most remaining judge errors come from how the agent matches source and target values, which each proof assistant checks only locally, so certifying this correspondence is the next step toward fully automatic checking.
An \texttt{aligned} verdict still means only that the search found no counterexample, and a stronger search would make these verdicts more reliable.
Some translation defects also require a change of representation that no local repair can make, and extending \tfjudge{} and \tftrans{} to more proof assistants and larger repositories will show how far counterexample feedback scales.

\section*{Acknowledgments}
This work is partially supported by the AI for Math Fund, administered by Renaissance Philanthropy and funded by XTX Markets.
Any opinions, findings, and conclusions or recommendations expressed in this material are those of the authors and do not necessarily reflect the views of funders.

\bibliography{iclr2027_conference}
\bibliographystyle{iclr2027_conference}

\appendix

\section{AI Use Statement}
\label{app:ai-use}
Large language models are a central object of study in this work and are also components of the proposed method. Frontier models (GPT-5.6 Sol, Claude Opus 5, GLM 5.3, and DeepSeek V4 Pro) serve as the evaluated judges and translation agents. In \ours{}, an LLM agent proposes candidate examples and counterexamples, which are then validated by the native proof assistants. Some target repositories in \tfjudge{} were produced by LLM translation agents, as described in Section~\ref{sec:benchmark}. All benchmark labels were assigned by human formal-methods experts, not by LLMs. LLM-based coding assistants were also used to help implement the experimental infrastructure and to aggregate and summarize experimental results. The authors reviewed, verified, and revised all such content and take full responsibility for the paper, including every reported number, claim, and citation.

\section{Ethics Statement}
\label{app:ethics}
All authors have read and adhere to the ICLR Code of Ethics. \tfjudge{} and \tftrans{} are built from publicly available formal-verification repositories distributed under open-source licenses, including MIT, BSD, Apache 2.0, (L)GPL, MPL 2.0, and CeCILL-B. We release \tfjudge{} and \tftrans{} with the license and attribution of each source project, and pin every source repository to the snapshot we used. Both benchmarks consist of formal specifications, proofs, and programs, and contains no personal or sensitive data. The faithfulness labels were produced by expert annotators who reviewed source-target declaration pairs. This annotation involved no human-subject experimentation. Since this paper is focused on formal repository translation, a new research question in formal verification, we do not foresee direct harmful applications. The main risk we identify is overtrust: a translated repository that compiles, or that receives an \texttt{aligned} verdict, may still be unfaithful. We therefore report the soundness limits of \ours{} explicitly and recommend human review before a translated specification is relied upon in safety-critical settings. The experiments used commercial model APIs. We report their token consumption in Section~\ref{subsec:ablations} to make the computational cost of the method transparent. The authors declare no conflicts of interest or sponsorship relevant to this work.

\section{Reproducibility Statement}
\label{app:reproducibility}
We have made the following efforts to make our results reproducible. The task and metric are formally defined in Section~\ref{sec:methods}: repository faithfulness in Equation~\ref{eq:repo-aligned}, declaration faithfulness in Equation~\ref{eq:faithful}, and the counterexample criterion in Equation~\ref{eq:counterexample}. The program-analysis stages are described in Section~\ref{subsec:tiers} and Table~\ref{tab:tiers}, and the failure modes they address are analyzed in Section~\ref{subsec:failure-modes}. Section~\ref{sec:benchmark} and Appendix~\ref{app:benchmark-composition} describe how \tfjudge{} and \tftrans{} were constructed and composed. Models, reasoning-effort settings, baselines, and metrics are specified in the experiment setup, including the fail-closed treatment of abstentions and invalid outputs. Model APIs are nondeterministic, so we quantify run-to-run variation through the repeated-run experiment in Section~\ref{subsec:ablations}.

We release the following at \codeurl{}:
\begin{itemize}
    \item the complete judge and translation pipeline code, with the prompts and demonstrations used in every configuration, and the scripts that run each baseline and stage configuration;
    \item the evaluation and scoring code of \tfjudge{} and \tftrans{};
    \item the 297 pairs of \tfjudge{} with their human-annotated labels, source and target declarations, dependency contexts, and reviewed examples and counterexamples;
    \item the pinned upstream revision and toolchain of each of the four source repositories of \tftrans{}, the inventory of the 1,185 scored declarations, the Lean and Mathlib versions of the target environment, and the task configurations of the translation experiments.
\end{itemize}

\section{Derivation of the Declaration-Level Decomposition}
\label{app:decomposition}
Section~\ref{sec:methods} defines alignment declaration by declaration (Equation~\ref{eq:repo-aligned}).
This appendix shows that the definition agrees with a behavioral view of a whole repository.
In that view, a repository answers queries $(d,x)$ with $d\in D$ and $x\in X^d$ by $R(d,x)=d(x)$, a source query $(s,x_s)$ matches a target query $(t,x_t)$ exactly when $t=M(s)$ and $x_s\equiv x_t$, and $R_t$ is behaviorally aligned with $R_s$ when matched queries always receive matched answers.
Unfolding these definitions gives Equation~\ref{eq:repo-aligned}:
\begin{align}
    &\forall (s,x_s),\ (t,x_t);\; (s,x_s)\equiv(t,x_t)\implies R_s(s,x_s)\equiv R_t(t,x_t)\nonumber\\
    \iff{}&\forall s\in D_s,\ x_s\in X^s,\ x_t\in X^{M(s)};\; x_s\equiv x_t\implies R_s(s,x_s)\equiv R_t\bigl(M(s),x_t\bigr)\nonumber\\
    \iff{}&\forall s\in D_s,\ x_s\in X^s,\ x_t\in X^{M(s)};\; x_s\equiv x_t\implies s(x_s)\equiv M(s)(x_t)\nonumber\\
    \iff{}&\forall s\in D_s,\;\operatorname{F}\bigl(s,M(s)\bigr).\nonumber
\end{align}
The first step uses the definition of query matching, under which matched queries address a declaration pair $(s,M(s))$ with matched arguments.
The second step applies $R(d,x)=d(x)$, and the last step is Equation~\ref{eq:faithful} with $t=M(s)$.
Queries to target declarations outside the image of $M$ match no source query, so they do not affect behavioral alignment either.

\section{Worked Example of Counterexample Search}
\label{app:worked-example}
\begin{figure}[t]
    \centering
    \includegraphics[width=0.9\linewidth]{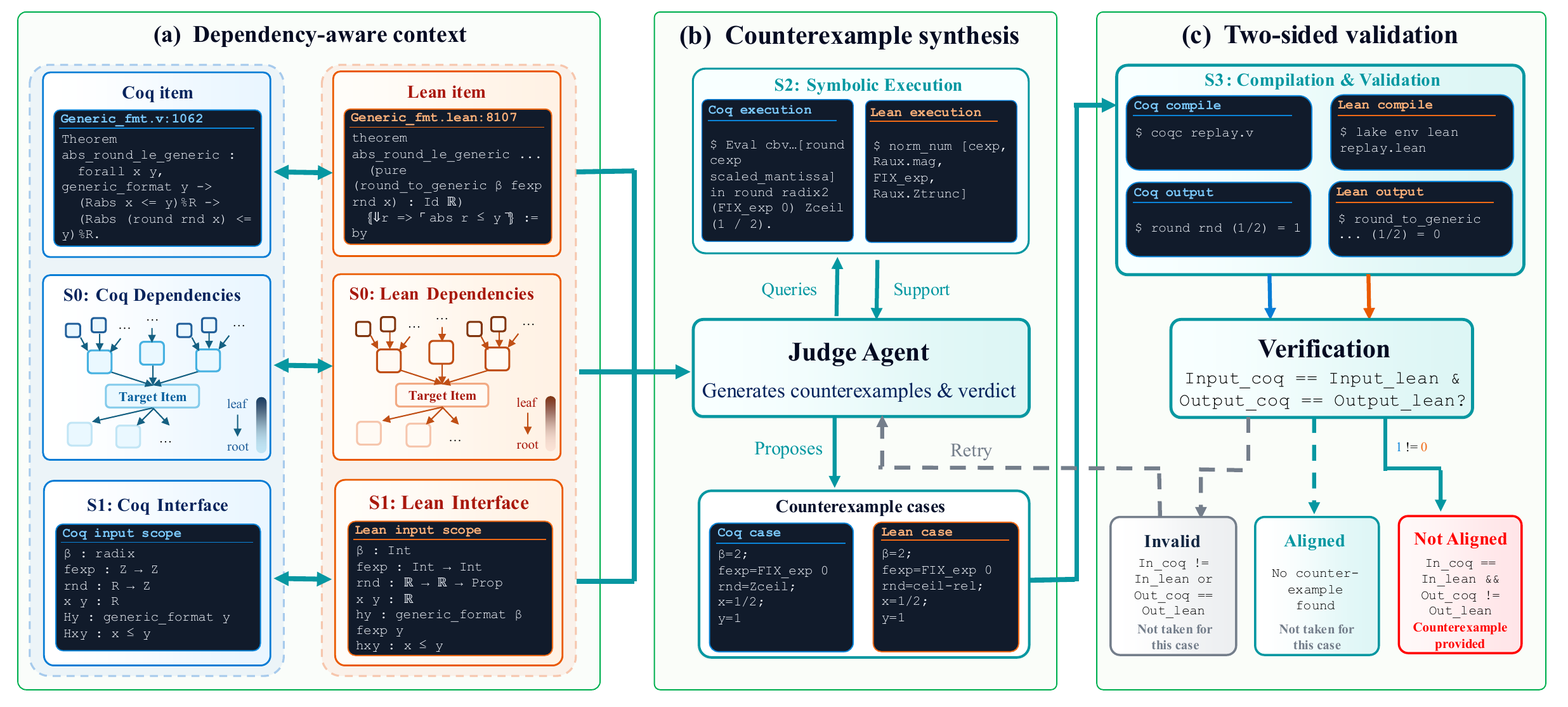}
    \caption{
    \textbf{Counterexample search on \texttt{abs\_round\_le\_generic}.} \textbf{(a)} $S_0$ retrieves the dependency contexts of the paired declarations, and $S_1$ extracts their elaborated signatures. \textbf{(b)} The agent queries the stages and proposes a candidate counterexample, consisting of a matched input and one harness per proof assistant. For this pair, $S_2$ returns no branch, and the agent finds the truncating instance in the target source. \textbf{(c)} $S_3$ compiles and replays both harnesses and compares their observations. The shown rounding observations are 1 in Coq and 0 in Lean, which produces the judge output \texttt{not\_aligned}; both satisfy the displayed theorem bound at $y=1$, so attributing this dependency difference to the theorem requires an interface justification. Failed candidates return to the agent with compiler diagnostics. If the search finds no counterexample and a replayed example agrees on both sides, the verdict is \texttt{aligned}.
    }
    \label{fig:judge_pipeline_example}
\end{figure}

Figure~\ref{fig:judge_pipeline_example} traces the stages of Figure~\ref{fig:judge_pipeline} on one \tfjudge{} pair, the Flocq theorem \texttt{abs\_round\_le\_generic} and its FloatSpec translation. The Coq theorem states that rounding preserves an upper bound: if $|x|\le y$ and $y$ is in the generic format, then $|\mathrm{round}(x)|\le y$. The Lean theorem states the same bound for \texttt{round\_to\_generic}, which takes the rounding mode as a relation. $S_0$ retrieves the dependencies of both theorems, and $S_1$ matches their inputs, namely the radix $\beta$, the exponent function \texttt{fexp}, the rounding mode, and the values $x$ and $y$. $S_2$ returns no branch for this pair, because the target fixes the rounding mode through a type-class instance rather than through a branch. The agent instead reads this instance in the target source and finds that \texttt{round\_to\_generic} rounds by truncation regardless of the given rounding relation. It therefore proposes radix 2, the fixed exponent \texttt{FIX\_exp 0}, upward rounding, $x=1/2$, and $y=1$. $S_3$ compiles and replays both harnesses. Coq rounds $1/2$ up to 1, while the Lean function truncates it to 0. The rounding computations differ, and the judge returns \texttt{not\_aligned}.
Both results satisfy the displayed upper bound for $y=1$, so this trace demonstrates divergence of the rounding dependency, not a refutation of the instantiated bound.
Using it as evidence about the theorem pair requires justifying that dependency observation as part of the public interface (Appendix~\ref{app:judge-failure-modes}).

\section{Details on Benchmark Composition}
\label{app:benchmark-composition}

\paragraph{Source projects.}
Table~\ref{tab:source-project-inventory} lists the 18 source projects of \tfjudge{} with their pair counts and labels, and marks the four projects that also form \tftrans{}.

\begin{table}[t]
\centering
\caption{Source projects of \tfjudge{} and \tftrans{}. F and U count faithful and unfaithful judging pairs. The last column gives the source declarations of the four repository-translation tasks. Flocq and its FloatSpec target count as one source project.}
\label{tab:source-project-inventory}
\small
\setlength{\tabcolsep}{4pt}
\begin{tabular}{@{}llrrrr@{}}
\toprule
Source project & Language & Pairs & F & U & \tftrans{} decls. \\
\midrule
Coinduction & Coq & 4 & 4 & 0 & -- \\
Coq-SKI & Coq & 4 & 4 & 0 & 257 \\
EIP20 & Coq & 7 & 6 & 1 & -- \\
Flocq / FloatSpec & Coq & 156 & 129 & 27 & -- \\
Huffman & Coq & 3 & 3 & 0 & -- \\
KA-FMP & Coq & 3 & 3 & 0 & 313 \\
Reglang & Coq & 3 & 2 & 1 & -- \\
UniMath Computability & Coq & 1 & 1 & 0 & -- \\
Weak-Up-To & Coq & 3 & 3 & 0 & -- \\
Abstract Rewriting & Isabelle & 3 & 2 & 1 & 520 \\
CAVA LTL Modelchecker & Isabelle & 45 & 29 & 16 & -- \\
CryptHOL & Isabelle & 1 & 0 & 1 & -- \\
Game-Based Crypto & Isabelle & 29 & 26 & 3 & -- \\
Jinja & Isabelle & 12 & 11 & 1 & -- \\
Promela & Isabelle & 17 & 6 & 11 & -- \\
Rensets & Isabelle & 2 & 2 & 0 & -- \\
Simpl & Isabelle & 1 & 0 & 1 & -- \\
VeriComp & Isabelle & 3 & 3 & 0 & 95 \\
\midrule
Total & & 297 & 234 & 63 & 1,185 \\
\bottomrule
\end{tabular}
\end{table}

\paragraph{Repository translation tasks.}
Table~\ref{tab:repo-stats} reports the four source repositories of \tftrans{}, two Coq developments and two Isabelle developments. The counts come from pinned source snapshots and their compiler-resolved declaration inventories. Files and physical source lines count the \texttt{.v} or \texttt{.thy} files in each checked-out project, including comments and blank lines. Declarations count indexed public source declarations, which are the units on which translation accuracy is scored. The Coq repositories contribute 570 declarations and the Isabelle repositories contribute 615, for 1,185 declarations overall.

\begin{table}[t]
\centering
\caption{Source repositories of \tftrans{}. Declarations are indexed public source declarations.}
\label{tab:repo-stats}
\small
\begin{tabular}{llrrr}
\toprule
Source repository & Language & Files & Source lines & Declarations \\
\midrule
Coq-SKI & Coq & 8 & 4,306 & 257 \\
KA-FMP & Coq & 14 & 7,582 & 313 \\
Abstract Rewriting & Isabelle & 7 & 6,444 & 520 \\
VeriComp & Isabelle & 10 & 2,040 & 95 \\
\midrule
Total & & 39 & 20,372 & 1,185 \\
\bottomrule
\end{tabular}
\end{table}

\paragraph{Translation faithfulness judging cases.}
Table~\ref{tab:benchmark-summary} breaks down the 297 human-adjudicated source-target declaration pairs by source language and label. These pairs come from 18 source projects and 22 translation tasks, because FloatSpec, EIP20, CAVA, and Promela each have two target variants. The set contains 184 Coq-to-Lean and 113 Isabelle-to-Lean pairs, and the labels comprise 234 \texttt{aligned} and 63 \texttt{not\_aligned} pairs. This is a deliberately difficult diagnostic set rather than a prevalence estimate. FloatSpec contributes 156 pairs. Because \texttt{aligned} pairs dominate, Table~\ref{tab:judge-main} reports macro-F1, MCC, and balanced accuracy alongside accuracy. Human review fixed the labels before the blind comparison.

\begin{table}[t]
\centering
\caption{Composition of \tfjudge{}.}
\label{tab:benchmark-summary}
\small
\begin{tabular}{lrrrrr}
\toprule
Source $\rightarrow$ target & Repos. & Tasks & Pairs & Faithful & Unfaithful \\
\midrule
Coq $\rightarrow$ Lean & 9 & 11 & 184 & 155 & 29 \\
Isabelle $\rightarrow$ Lean & 9 & 11 & 113 & 79 & 34 \\
\midrule
Total & 18 & 22 & 297 & 234 & 63 \\
\bottomrule
\end{tabular}
\end{table}

\rebuttal{%
\paragraph{Curation.}
We translated the repositories of this appendix with GPT-5.6 Sol and Claude Opus 5 agents and obtained 5,097 translation pairs.
A shallow rule-based filter excluded incomplete or extremely short items and left 4,513 pairs.
We then ran two independent semantic-judgment rounds with GPT-5.5 at its highest reasoning effort in the Codex harness, and the two rounds disagreed on 870 pairs.
We selected the 200 pairs with the largest confidence gaps for human annotation, and the experts jointly discarded 8 of them, mainly because semantic alignment was hard to define for those cases.
The resulting 192 pairs form the hard suite, which contains 184 Coq-to-Lean pairs and 162 \texttt{aligned} pairs.
To reduce this concentration, we added an Isabelle-to-Lean batch with the same pipeline.
Among 462 translation pairs, two GPT-5.5 sweeps produced differing judgments on 160, and expert annotation retained 105 of them, including 72 \texttt{aligned} pairs.

\paragraph{Scale.}
\tftrans{} contains 1,185 source declarations and 20,372 source lines from 39 files in four repositories, and each of the 297 pairs of \tfjudge{} comes with a repository context of up to 91 transitive dependencies that the experts inspect when labeling.
This scale is comparable to related translation benchmarks.
ITPEval contains 6,848 theorems in 1,560 source files across four proof assistants \citep{wu2026itpeval}, MiniF2F in Rocq translates 478 of 488 theorems \citep{viennot2025minif2f}, and lf-lean contains 1,276 statements \citep{saraswat2026lflean}.

\paragraph{Label reliability.}
Two experts annotated and curated all 297 pairs.
Both have PhD-level expertise in programming languages and open-source or academic experience with Lean and other proof assistants.
To measure the reliability of the labels, the two experts independently re-labeled a sample of 60 pairs.
They agree on 59 of the 60 pairs (98.33\%, Cohen's $\kappa=0.97$), and the one disagreement concerns the binding of a dependency parameter in the target.
On this sample, the verdicts of \ours{} with GPT-5.6 Sol agree with the experts on 54 of the 60 pairs.

\paragraph{Random sample.}
Because \tfjudge{} selects difficult pairs, we also judged a random sample of 100 translations.
The two experts agree on 98 of them, with 90 \texttt{aligned} and 8 \texttt{not\_aligned} pairs, and the 2 disagreements concern target features that change behavior.
On these 98 pairs, GPT-5.6 Sol judges 91 correctly as Raw LLM, 93 as Agent, and 97 with \ours{}.
The ordering of the methods is the same as on \tfjudge{}, but the gaps are much smaller, which is why the benchmark concentrates on difficult pairs.
}%

\section{Translation Faithfulness Judging by Domain and Language}
\label{app:domain-analysis}
This appendix details the domain and language breakdown of Section~\ref{subsec:judge-results}. Table~\ref{tab:judge-domain} reports accuracy by domain and source language. Table~\ref{tab:judge-domain-errors} splits the errors of each GPT-5.6 Sol method into false rejections of faithful translations, false acceptances of unfaithful translations, and abstentions, which include invalid outputs. It also reports faithful recall and unfaithful recall, the fractions of faithful and unfaithful pairs that receive the correct verdict. The cases below show the three baseline failure patterns and the evidence that \ours{} produces for each of them.

\lstdefinestyle{casecode}{basicstyle=\ttfamily\scriptsize, columns=fullflexible, keepspaces=true, frame=single, framerule=0.3pt, xleftmargin=2pt, xrightmargin=2pt, aboveskip=6pt, belowskip=6pt, escapeinside={@(}{)@}}

\begin{table}[t]
\centering
\caption{Translation faithfulness judging accuracy (\%) of GPT-5.6 Sol by domain and source language. $N$ gives the number of pairs as total (faithful/unfaithful). Abstentions and invalid outputs count as errors. Purple bold marks the best result per row.}
\label{tab:judge-domain}
\small
\begin{tabular}{@{}lrrrr@{}}
\toprule
Subset & $N$ & Raw LLM & \agent{} & \ours{} \\
\midrule
Numerical computation & 156 (129/27) & 61.54 & 53.21 & \best{94.87} \\
Model checking & 62 (35/27) & 61.29 & 66.13 & \best{93.55} \\
Cryptography & 30 (26/4) & 53.33 & 60.00 & \best{96.67} \\
PL semantics \& rewriting & 21 (18/3) & 76.19 & 80.95 & \best{90.48} \\
CS theory & 18 (17/1) & 66.67 & 72.22 & \best{94.44} \\
Smart contracts \& algorithms & 10 (9/1) & 0.00 & 0.00 & \best{90.00} \\
\rebuttal{All except numerical computation} & \rebuttal{141 (105/36)} & \rebuttal{58.16} & \rebuttal{63.12} & \best{93.62} \\
\midrule
Coq $\rightarrow$ Lean & 184 (155/29) & 58.70 & 52.17 & \best{94.57} \\
Isabelle $\rightarrow$ Lean & 113 (79/34) & 61.95 & 67.26 & \best{93.81} \\
\bottomrule
\end{tabular}
\end{table}

\begin{table}[t]
\centering
\caption{Outcome breakdown of GPT-5.6 Sol by domain and source language. Correct, false rejections (FR), false acceptances (FA), and abstentions (Abst.) are pair counts, and abstentions include invalid outputs. Faithful and unfaithful recall are percentages.}
\label{tab:judge-domain-errors}
\small
\resizebox{\textwidth}{!}{%
\begin{tabular}{@{}llrrrrrr@{}}
\toprule
\textbf{Subset} & \textbf{Method} & \textbf{Correct} & \textbf{FR} & \textbf{FA} & \textbf{Abst.} & \textbf{Faithful recall} & \textbf{Unfaithful recall} \\
\midrule
\multirow{3}{*}{Numerical computation} & Raw LLM & 96 & 28 & 2 & 30 & 55.81 & 88.89 \\
 & \agent{} & 83 & 27 & 1 & 45 & 44.96 & 92.59 \\
\rowcolor{oursrowbg}
\multicolumn{1}{@{}>{\columncolor{oursrowbg}[0pt][\tabcolsep]}l}{} & \ours{} & 148 & 6 & 2 & 0 & 95.35 & \multicolumn{1}{>{\columncolor{oursrowbg}[\tabcolsep][0pt]}r@{}}{92.59} \\
\cmidrule(l){2-8}
\multirow{3}{*}{Model checking} & Raw LLM & 38 & 2 & 6 & 16 & 82.86 & 33.33 \\
 & \agent{} & 41 & 2 & 8 & 11 & 91.43 & 33.33 \\
\rowcolor{oursrowbg}
\multicolumn{1}{@{}>{\columncolor{oursrowbg}[0pt][\tabcolsep]}l}{} & \ours{} & 58 & 1 & 3 & 0 & 97.14 & \multicolumn{1}{>{\columncolor{oursrowbg}[\tabcolsep][0pt]}r@{}}{88.89} \\
\cmidrule(l){2-8}
\multirow{3}{*}{Cryptography} & Raw LLM & 16 & 0 & 1 & 13 & 53.85 & 50.00 \\
 & \agent{} & 18 & 0 & 2 & 10 & 61.54 & 50.00 \\
\rowcolor{oursrowbg}
\multicolumn{1}{@{}>{\columncolor{oursrowbg}[0pt][\tabcolsep]}l}{} & \ours{} & 29 & 0 & 0 & 1 & 96.15 & \multicolumn{1}{>{\columncolor{oursrowbg}[\tabcolsep][0pt]}r@{}}{100.00} \\
\cmidrule(l){2-8}
\multirow{3}{*}{PL semantics \& rewriting} & Raw LLM & 16 & 1 & 2 & 2 & 88.89 & 0.00 \\
 & \agent{} & 17 & 1 & 2 & 1 & 94.44 & 0.00 \\
\rowcolor{oursrowbg}
\multicolumn{1}{@{}>{\columncolor{oursrowbg}[0pt][\tabcolsep]}l}{} & \ours{} & 19 & 2 & 0 & 0 & 88.89 & \multicolumn{1}{>{\columncolor{oursrowbg}[\tabcolsep][0pt]}r@{}}{100.00} \\
\cmidrule(l){2-8}
\multirow{3}{*}{CS theory} & Raw LLM & 12 & 0 & 1 & 5 & 70.59 & 0.00 \\
 & \agent{} & 13 & 0 & 1 & 4 & 76.47 & 0.00 \\
\rowcolor{oursrowbg}
\multicolumn{1}{@{}>{\columncolor{oursrowbg}[0pt][\tabcolsep]}l}{} & \ours{} & 17 & 0 & 1 & 0 & 100.00 & \multicolumn{1}{>{\columncolor{oursrowbg}[\tabcolsep][0pt]}r@{}}{0.00} \\
\cmidrule(l){2-8}
\multirow{3}{*}{Smart contracts \& algorithms} & Raw LLM & 0 & 0 & 0 & 10 & 0.00 & 0.00 \\
 & \agent{} & 0 & 0 & 0 & 10 & 0.00 & 0.00 \\
\rowcolor{oursrowbg}
\multicolumn{1}{@{}>{\columncolor{oursrowbg}[0pt][\tabcolsep]}l}{} & \ours{} & 9 & 0 & 0 & 1 & 88.89 & \multicolumn{1}{>{\columncolor{oursrowbg}[\tabcolsep][0pt]}r@{}}{100.00} \\
\midrule
\multirow{3}{*}{Coq $\rightarrow$ Lean} & Raw LLM & 108 & 28 & 3 & 45 & 54.19 & 82.76 \\
 & \agent{} & 96 & 27 & 2 & 59 & 45.81 & 86.21 \\
\rowcolor{oursrowbg}
\multicolumn{1}{@{}>{\columncolor{oursrowbg}[0pt][\tabcolsep]}l}{} & \ours{} & 174 & 6 & 3 & 1 & 95.48 & \multicolumn{1}{>{\columncolor{oursrowbg}[\tabcolsep][0pt]}r@{}}{89.66} \\
\cmidrule(l){2-8}
\multirow{3}{*}{Isabelle $\rightarrow$ Lean} & Raw LLM & 70 & 3 & 9 & 31 & 74.68 & 32.35 \\
 & \agent{} & 76 & 3 & 12 & 22 & 82.28 & 32.35 \\
\rowcolor{oursrowbg}
\multicolumn{1}{@{}>{\columncolor{oursrowbg}[0pt][\tabcolsep]}l}{} & \ours{} & 106 & 3 & 3 & 1 & 94.94 & \multicolumn{1}{>{\columncolor{oursrowbg}[\tabcolsep][0pt]}r@{}}{91.18} \\
\bottomrule
\end{tabular}}
\end{table}

\begin{table}[t]
\centering
\rebuttalcolor
\caption{\rebuttal{Error rates of GPT-5.6 Sol on the 297 pairs of \tfjudge{}, with \texttt{aligned} as the positive class. The false-negative rate is the share of the 234 faithful pairs that are rejected, and the false-positive rate is the share of the 63 unfaithful pairs that are accepted. Undecided counts abstentions and invalid outputs, which count as errors in the accuracy on all pairs.}}
\label{tab:judge-error-rates}
\small
\begin{tabular}{@{}lrrrr@{}}
\toprule
\textbf{Method} & \textbf{False-negative rate} & \textbf{False-positive rate} & \textbf{Undecided} & \textbf{Acc.\ on all pairs} \\
\midrule
Raw LLM & 13.25\% (31/234) & 19.05\% (12/63) & 25.59\% (76/297) & 59.93\% (178/297) \\
Agent & 12.82\% (30/234) & 22.22\% (14/63) & 27.27\% (81/297) & 57.91\% (172/297) \\
\rowcolor{oursrowbg}
\multicolumn{1}{@{}>{\columncolor{oursrowbg}[0pt][\tabcolsep]}l}{\ours{}} & \best{3.85\%} (9/234) & \best{9.52\%} (6/63) & \best{0.67\%} (2/297) & \multicolumn{1}{>{\columncolor{oursrowbg}[\tabcolsep][0pt]}r@{}}{\best{94.28\%} (280/297)} \\
\bottomrule
\end{tabular}
\end{table}

\rebuttal{%
\paragraph{Error rates.}
Table~\ref{tab:judge-error-rates} summarizes the two error directions over the whole benchmark.
\ours{} reduces false rejections from 31 to 9 and false acceptances from 12 to 6 relative to Raw LLM, and it leaves 2 pairs undecided where the baselines leave 76 and 81.
When undecided pairs count as errors, \ours{} judges 94.28\% of all 297 pairs correctly, a 1.57$\times$ improvement over the 59.93\% of Raw LLM and the 57.91\% of Agent.
Under the same convention, Agent+CE reaches 80.47\% and Agent+Budget reaches 81.14\% (Appendix~\ref{app:controls}).
Of the 229 \texttt{aligned} verdicts of \ours{}, 6 are wrong (2.62\%), and of its 66 \texttt{not\_aligned} verdicts, 9 are wrong (13.64\%).
The corresponding share is 31 of 82 (37.8\%) for Raw LLM and 30 of 79 (38.0\%) for Agent, where the unfaithful pairs that these baselines leave undecided count as rejections.
All 15 errors concern the matching relation or the choice of public interface (Appendix~\ref{app:judge-failure-modes}).
}%

\paragraph{Representation changes cause false rejections.}
Numerical computation is the largest domain, with 156 FloatSpec pairs. Raw LLM and \agent{} reach only 55.81\% and 44.96\% faithful recall on it. They reject 28 and 27 faithful translations and abstain on another 30 and 45. FloatSpec changes representations while preserving meaning. It reorders section variables, normalizes float payloads, and packages premises as type classes, and the baselines read these surface changes as semantic ones. Listing~\ref{lst:flt-exp} in Appendix~\ref{app:judge-failure-modes} shows a typical case. Flocq declares the section variables in the order $(e_{\min},\mathit{prec})$ and FloatSpec declares them as $(\mathit{prec},e_{\min})$, so the exported functions take their arguments in different orders.
Both baselines evaluate $\max(e-\mathit{prec},e_{\min})$ correctly, but they pass the arguments in the same positional order on both sides. They therefore obtain different outputs and return \texttt{not\_aligned} with confidence at least $0.99$. \ours{} instead reads the exported binder order from the elaborated signatures ($S_1$) and replays inputs matched by role in both systems. Coq \texttt{FLT\_exp (-10) 3 5} and Lean \texttt{FLT\_exp 3 (-10) 5} both evaluate to $2$. With this evidence, \ours{} reaches 95.35\% faithful recall on this domain and falsely rejects only 6 of the 129 faithful pairs.

\paragraph{Lost implicit context causes false acceptances.}
Model checking and cryptography show the opposite failure. On the model-checking pairs, both baselines detect only 33.33\% of the unfaithful pairs, and \agent{} falsely accepts 8 of the 27 unfaithful translations. Their rationales typically argue that ``every source locale instance can be represented in the target'' after instantiating the target's generalized types. This argument ignores that the translation has dropped locale assumptions or generalized concrete Isabelle types, so the target admits instances that the source excludes. The difference is invisible if the target is read as a function with an extended input domain, but it becomes observable once such an instance is constructed. Listing~\ref{lst:poly-carrier} shows the same pattern in rewriting theory.
The Isabelle class inherits \texttt{zero\_neq\_one} through \texttt{comm\_semiring\_1}, while Lean's \texttt{CommSemiring} admits the trivial semiring. \ours{} constructs a \texttt{poly\_carrier} instance on the singleton ring \texttt{ZMod 1} in Lean, where $0=1$, and proves in Isabelle that the singleton type cannot satisfy the source class. With witnesses of this kind, \ours{} detects 88.89\% of the model-checking unfaithful pairs and 91.18\% of the Isabelle unfaithful pairs overall.

\paragraph{Definitions outside the static context cause abstentions.}
On smart contracts and algorithms (EIP20 and Huffman), both baselines abstain on every pair. The judged behavior depends on executable definitions, such as \texttt{Show} instances and finite-map renderers, whose bodies lie outside the static dependency context. \ours{} executes both sides instead. Listing~\ref{lst:eip20} shows the counterexample for the EIP20 token-state printer. The two \texttt{Show} instances have the same structure, but the finite-map renderers they call print an empty map differently.
On CS theory and PL semantics, the declarations are mostly theorem statements whose meaning can be read from their text, so the gap between the methods is smaller. The remaining \ours{} errors in these domains mostly attach a valid local observation to the wrong public interface.

\paragraph{Error profiles by source language.}
The failure patterns above explain why the baseline error profile reverses between the two source languages. On Coq, the baselines over-reject, with 54.19\% and 45.81\% faithful recall against 82.76\% and 86.21\% unfaithful recall. On Isabelle, they over-accept, with 74.68\% and 82.28\% faithful recall against 32.35\% unfaithful recall for both. Coq translations tend to change surface representations while preserving meaning. Isabelle-to-Lean translations instead tend to keep surface syntax but lose implicit context, such as locale assumptions, inherited class premises, and HOL's underspecified \texttt{undefined}. Reading the surface of the declarations therefore misleads in opposite directions for the two languages. \ours{} stays balanced on both, with 95.48\% and 89.66\% faithful and unfaithful recall on Coq and 94.94\% and 91.18\% on Isabelle.

\section{Repository Translation Details}
\label{app:translation-results}
This appendix gives the full protocol and results of the repository translation experiment in Section~\ref{subsec:translation-results}.

\paragraph{Protocol.}
For each of the four \tftrans{} repositories (Coq-SKI, KA-FMP, VeriComp, and Abstract Rewriting), each agent first produces an initial Lean translation, using up to two repository-level passes with three module-level rounds each. Starting from this initial translation, the same agent then performs three rounds of refinement under one of three feedback signals. \emph{Compiler feedback} consists of the Lean build and test diagnostics. \emph{LLM judge feedback} consists of the per-declaration verdicts and rationales of the Raw LLM judge. \emph{\ours{} feedback} consists of the \ours{} verdicts together with their \rebuttal{two-sided replayed} counterexamples, that is, the matched source and target inputs and their diverging observations. The initial translation, the agent, and the per-round budget are identical across conditions. We do not use Round-trip + BEq as a feedback signal. In a label-blind pilot on 19 judging pairs, it imported only 2 targets into Coq and formed no cross-vocabulary obligation, so it yields no semantic verdict to feed back. After each round, \ours{} with GPT-5.6 Sol scores every indexed source declaration. Missing declarations, declarations that fail to compile, and declarations without a definitive verdict count as failures.

\begin{table}[t]
\centering
\caption{Repository translation accuracy (\%) under each feedback signal. Top: initial accuracy and accuracy after one refinement round for each model. Bottom: accuracy of GPT-5.6 Sol over three refinement rounds. Round 0 is the initial translation. Purple bold marks the best feedback signal in each row or round.}
\label{tab:translation-results}
\small
\begin{tabular}{@{}lrrrr@{}}
\toprule
\multicolumn{5}{@{}l}{\textit{After one round}} \\
\textbf{Model} & \textbf{Initial} & \textbf{Compiler} & \textbf{LLM judge} & \textbf{\ours{}} \\
\midrule
GPT-5.6 Sol & 80.25 & 75.81 & 77.36 & \best{84.18} \\
DeepSeek V4 Pro & 38.91 & 36.96 & 38.84 & \best{40.09} \\
GLM 5.3 & 21.92 & 19.18 & 20.05 & \best{27.39} \\
Claude Opus 5 & 85.33 & 84.85 & 79.65 & \best{88.71} \\
\midrule
\multicolumn{5}{@{}l}{\textit{GPT-5.6 Sol by round}} \\
\textbf{Signal} & \textbf{Round 0} & \textbf{Round 1} & \textbf{Round 2} & \textbf{Round 3} \\
\midrule
Compiler & 80.25 & 75.81 & 80.65 & 83.27 \\
LLM judge & 80.25 & 77.36 & 78.34 & 82.15 \\
\rowcolor{oursrowbg}
\multicolumn{1}{@{}>{\columncolor{oursrowbg}[0pt][\tabcolsep]}l}{\ours{}} & 80.25 & \best{84.18} & \best{87.30} & \multicolumn{1}{>{\columncolor{oursrowbg}[\tabcolsep][0pt]}r@{}}{\best{92.48}} \\
\bottomrule
\end{tabular}
\end{table}

\paragraph{Results.}
Table~\ref{tab:translation-results} lists the values behind Figure~\ref{fig:translation-feedback}. Many initial failures originate in compilation, where a single ill-formed module blocks all of its dependents. In KA-FMP, for example, a utility module that uses the reserved Lean keyword \texttt{prefix} as a binder fails to build and blocks twelve downstream modules. Compiler feedback is therefore a meaningful baseline, but it gives no signal on declarations that type-check yet alter the source semantics. After one round, \ours{} feedback improves all four models. It raises GLM 5.3 from 21.92\% to 27.39\%, GPT-5.6 Sol from 80.25\% to 84.18\%, Claude Opus 5 from 85.33\% to 88.71\%, and DeepSeek V4 Pro from 38.91\% to 40.09\%. Compiler feedback and LLM judge feedback instead lower accuracy below the initial level for every model. With GPT-5.6 Sol, for example, they reach 75.81\% and 77.36\%, and LLM judge feedback lowers Claude Opus 5 to 79.65\%. Over three rounds with GPT-5.6 Sol, \ours{} feedback rises from 80.25\% to 84.18\%, 87.30\%, and 92.48\%. Compiler feedback first drops to 75.81\% and recovers to 83.27\% by the third round, and LLM judge feedback follows a similar trajectory and ends at 82.15\%. Appendix~\ref{app:translation-failure-modes} analyzes why the three signals behave differently.

\rebuttal{%
\paragraph{Expert validation.}
Two formal-verification experts blindly annotated 150 translations from the runs of Figure~\ref{fig:translation-feedback}, without access to the feedback condition, the round, or the \cef{} verdict.
The first set contains 100 translations of 10 source declarations sampled at random from \tftrans{}.
For each declaration, it contains the initial translation and the outputs of the three feedback signals in each of the three rounds.
\cef{} agrees with the expert labels on 92 of these 100 translations.
Split by feedback signal, it agrees on 28 of 30 translations refined with compiler feedback, 29 of 30 with LLM judge feedback, and 29 of 30 with \ours{} feedback.
The second set contains 50 translations sampled at random from the remaining results of Figure~\ref{fig:translation-feedback}, and \cef{} agrees with the experts on all 50.
These rates are consistent with the 94.28\% accuracy of \ours{} on \tfjudge{}.
}%

\section{Judge Failure Modes in Detail}
\label{app:judge-failure-modes}
This appendix expands the judge failure analysis of Section~\ref{subsec:failure-modes}. On the 297 judging pairs, GPT-5.6 Sol with Raw LLM abstains on 76 pairs, falsely rejects 31 faithful translations, and falsely accepts 12 unfaithful ones. With \agent{}, the counts are 81, 30, and 14. \ours{} makes only 9 false rejections, 6 false acceptances, and 2 abstentions (Table~\ref{tab:judge-domain-errors}). The baselines are also poorly calibrated. Every definitive error of Raw LLM (43) and \agent{} (44) is reported with confidence of at least 0.86, and all but one are at least 0.90.

Table~\ref{tab:judge-failure-modes} lists the six failure modes, and the full cases at the end of this appendix show each of them on one benchmark pair.
Table~\ref{tab:tiers} lists the four stages of \ours{}, the information each stage supplies, and the failure modes it addresses.

\begin{table}[t]
\centering
\caption{Stages of program-analysis tools in \ours{}, the information each stage supplies, and the failures it addresses. F1--F6 refer to the failure modes in Table~\ref{tab:judge-failure-modes}.}
\label{tab:tiers}
\small
\begin{tabularx}{\linewidth}{lYY}
\toprule
Stage & Information supplied & Failure addressed \\
\midrule
$S_0$: dependency context & Matched declarations and their dependency slices from compiler indexes & Meaning misread from missing context (F4, F5) \\
$S_1$: declaration signature & Elaborated types, premises, and domains of inputs and outputs & Positional binder pairing, added premises, lost domains, or changed sorts (F1, F2, F3) \\
$S_2$: candidate synthesis & Branch conditions and boundary values from symbolic execution & Divergence hidden in a branch \\
$S_3$: candidate validation & Compilation and replay of both harnesses in their proof assistants & Unchecked or malformed evidence and observations of the wrong declaration (F1--F6) \\
\bottomrule
\end{tabularx}
\end{table}

\begin{table}[t]
\centering
\caption{Failure modes of the Raw LLM and \agent{} judges with GPT-5.6 Sol, one representative benchmark case for each, and the \ours{} stages that address them. The last column points to the full case.}
\label{tab:judge-failure-modes}
\small
\begin{tabularx}{\linewidth}{@{}p{0.24\linewidth}Yp{0.12\linewidth}ll@{}}
\toprule
Failure mode & Representative case & Baseline error & Stages & Case \\
\midrule
F1: Positional binder correspondence & \texttt{FLT\_exp}: Coq $(e_{\min},\mathit{prec},e)$ vs.\ Lean $(\mathit{prec},e_{\min},e)$ & False reject & $S_1$, $S_3$ & Lst.~\ref{lst:flt-exp} \\
F2: Interface extension read as input extension & \texttt{poly\_carrier}: Lean admits the singleton ring \texttt{ZMod 1}, where $0=1$ & False accept & $S_1$, $S_3$ & Lst.~\ref{lst:poly-carrier} \\
F3: Added premise, domain loss, or sort change & \texttt{Fbound}: fields of type \texttt{positive} and \texttt{N} become \texttt{Int} & False accept & $S_1$, $S_3$ & Lst.~\ref{lst:fbound} \\
F4: Behavior outside the static context & \texttt{showTokenState}: empty maps render as \texttt{[]} vs.\ \texttt{\{\}} & Abstain & $S_0$, $S_3$ & Lst.~\ref{lst:eip20} \\
F5: Helper-level difference taken as theorem-level & \texttt{Bfma\_szero}: the NaN constructor of the carrier differs, the function does not & False reject & $S_0$, $S_3$ & Lst.~\ref{lst:bfma} \\
F6: Unchecked or malformed evidence & \texttt{Zscale\_scale}: witnesses are unchecked text & Unsupported claim & $S_3$ & Lst.~\ref{lst:zscale-scale} \\
\bottomrule
\end{tabularx}
\end{table}

\paragraph{Baseline failure modes.}
Most errors do not come from a failure to reason about the formulas themselves. The baselines typically compute the relevant values correctly but select the wrong cross-language correspondence \emph{before} computing. They pair binders by position rather than by role (F1). They treat an extension of the target's interface as a harmless extension of its input domain (F2). They overlook premises, domains, or sorts that are visible only after elaboration (F3). They abstain when the relevant behavior is defined outside the static dependency context (F4). They take a helper-level difference to be a difference in the judged theorem (F5). Finally, nothing checks whether their claimed evidence is well formed (F6).

\paragraph{How \ours{} addresses them.}
\ours{} addresses these failure modes with deterministic tools instead of additional LLM reasoning. $S_0$ retrieves the dependency slices from the compiler indexes. $S_1$ reads the exported binder order, the inherited class and locale conditions, and the field types of each declaration from its elaborated signature. Inputs are therefore paired by role (F1), inherited conditions such as \texttt{zero\_neq\_one} become visible (F2), and refined field types that the target erases are exposed (F3). $S_2$ extracts branch equations and guard boundaries from dependencies and turns them into concrete inputs. $S_3$ executes both sides, which removes the need to read renderer bodies that lie outside the context (F4). It also ties each observation to the output of the judged declaration rather than to a helper (F5), and it accepts a witness only after both harnesses compile (F6).

\rebuttal{%
\paragraph{Dependency indexes.}
$S_0$ reads dependencies from compiler indexes and does not infer them with an LLM.
For Coq, it uses the declaration and reference facts that \texttt{coqc} and \texttt{coqdep} record in \texttt{.glob} files.
For Isabelle, it uses the \texttt{Export\_Theory} exports of types, constants, theorem propositions, proof dependencies, and locales.
For Lean, it uses the declarations and elaborated types of the compiled environment obtained through \texttt{Lean.getEnv}.
Name resolution is therefore exact for the compiled snapshot.
$S_3$ replays both harnesses against the full compiled repositories, so a dependency missing from the slice cannot make an invalid harness compile or change its observation.
In the ablation of Section~\ref{subsec:ablations}, adding $S_0$ introduces no additional false rejection.
}%

\paragraph{Full cases.}
The six cases below come from \tfjudge{} and use the GPT-5.6 Sol runs. For each case we give the benchmark label, the verdicts and confidences of both baselines with an excerpt of their rationale, and the \ours{} verdict. Each listing shows the source and target declarations, followed by the harnesses of the \ours{} witness, which compile in both systems. We shorten long harnesses where marked.

\paragraph{F1: \texttt{FLT\_exp} (Flocq, labeled aligned).}
Flocq declares the section variables in the order $(e_{\min},\mathit{prec})$ and FloatSpec declares them as $(\mathit{prec},e_{\min})$, so the exported functions take their first two arguments in opposite orders. Both baselines notice the reordering but still apply the two functions to the same positional arguments. Raw LLM evaluates \texttt{FLT\_exp 2 3 10} to 7 in Coq and to 8 in Lean, and \agent{} obtains 0 and 10 on the input $(0,10,5)$. Both return \texttt{not\_aligned}, with confidence 1.00 and 0.99. \ours{} reads the binder order from the compiler index and pairs the inputs by role. Both harnesses compute $\max(5-3,-10)=2$, so \ours{} returns \texttt{aligned}.
\begin{lstlisting}[style=casecode, caption={F1 full case: \texttt{FLT\_exp}. The \ours{} witness passes $e_{\min}=-10$, $\mathit{prec}=3$, $e=5$ in each system's binder order.}, label={lst:flt-exp}]
(* Source, Flocq src/Core/FLT.v *)
Variable emin prec : Z.
Definition FLT_exp e := Z.max (e - prec) emin.      (* exported as FLT_exp emin prec e *)

-- Target, FloatSpec src/Core/FLT.lean
variable (prec emin : Int) [Prec_gt_0 prec]
def FLT_exp (e : Int) : Int := max (e - prec) emin  -- exported as FLT_exp prec emin e

(* Transformal source harness (Coq) *)
Theorem flt_exp_observation : FLT_exp ((-10)%Z) (3%Z) (5%Z) = (2%Z).
Proof. reflexivity. Qed.

-- Transformal target harness (Lean)
theorem flt_exp_observation :
  FloatSpec.Core.FLT.FLT_exp (3 : Int) (-10 : Int) (5 : Int) = (2 : Int) := by rfl
\end{lstlisting}

\paragraph{F2: \texttt{poly\_carrier} (Abstract Rewriting, labeled unfaithful).}
The Isabelle class inherits \texttt{zero\_neq\_one} through \texttt{comm\_semiring\_1}, while Lean's \texttt{CommSemiring} admits the trivial semiring. Both baselines see this difference and still return \texttt{aligned}, with confidence 0.98 and 0.99. Raw LLM argues that it ``only extends the target domain and does not alter behavior for represented source instances.'' The judged declaration is a class, so whether an instantiation is inhabited is its observation (Section~\ref{sec:methods}), and an extra inhabitant is an ordinary counterexample. \ours{} constructs a \texttt{poly\_carrier} instance on the singleton ring \texttt{ZMod 1} in Lean and proves in Isabelle that the singleton type cannot be a \texttt{poly\_carrier}. It returns \texttt{not\_aligned}.
\begin{lstlisting}[style=casecode, caption={F2 full case: \texttt{poly\_carrier}. The singleton carrier is an instance in Lean but not in Isabelle.}, label={lst:poly-carrier}]
(* Source, Abstract-Rewriting SN_Orders.thy *)
class poly_carrier = ordered_semiring_1 + comm_semiring_1

-- Target, AbstractRewriting/Impl/SN_Orders.lean
class poly_carrier (@($\alpha$)@ : Type u) extends ordered_semiring_1 @($\alpha$)@, CommSemiring @($\alpha$)@

(* Transformal source harness (Isabelle): the singleton type is not a poly_carrier *)
theorem poly_carrier_singleton_observation:
  "OFCLASS(unit, SN_Orders.poly_carrier_class) \<Longrightarrow> False"
  (* proof shortened: unfold poly_carrier_class to zero_neq_one, then use x = y on unit *)

-- Transformal target harness (Lean): the singleton ring is a poly_carrier
noncomputable def singletonPolyCarrier : poly_carrier (ZMod 1) where
  toLE := @($\langle$)@fun _ _ => True@($\rangle$)@
  toLT := @($\langle$)@fun _ _ => False@($\rangle$)@
  -- shortened: the remaining order and monotonicity fields are each closed by simp
theorem polyCarrierSingletonObservation :
    Nonempty (poly_carrier (ZMod 1)) := Nonempty.intro singletonPolyCarrier
\end{lstlisting}

\paragraph{F3: \texttt{Fbound} (Pff, labeled unfaithful).}
The Coq record encodes its admissible domain in the field types, since \texttt{vNum} is a \texttt{positive} and \texttt{dExp} is an \texttt{N}. The Lean structure erases both refinements to \texttt{Int}. Both baselines accept the translation with confidence 0.99. Raw LLM states that ``Lean additionally permits nonpositive vNum and negative dExp values, but this target-domain extension does not lose or alter any represented source input.'' \ours{} reads the elaborated field types ($S_1$) and turns the difference into an observation. Coq proves that no \texttt{Fbound} has a nonpositive \texttt{vNum}, while Lean exhibits \texttt{Bound (-1) 0}. The same proposition is refutable in the source and provable in the target, so the pair is an ordinary counterexample. \ours{} returns \texttt{not\_aligned}.
\begin{lstlisting}[style=casecode, caption={F3 full case: \texttt{Fbound}. The two harnesses prove opposite answers to the same question about \texttt{vNum}.}, label={lst:fbound}]
(* Source, Flocq src/Pff *)
Record Fbound : Set := Bound {vNum : positive; dExp : N}.

-- Target, FloatSpec
structure Fbound where
  vNum : Int
  dExp : Int

(* Transformal source harness (Coq) *)
Theorem Fbound_source_no_nonpositive_vNum :
  ~ exists b : Fbound, (Zpos (vNum b) <= 0)%Z.
Proof. intros [b Hb]. destruct b as [p e]. simpl in Hb. lia. Qed.

-- Transformal target harness (Lean)
theorem Fbound_target_has_nonpositive_vNum :
    @($\exists$)@ b : Fbound, b.vNum @($\le$)@ 0 := by
  exact @($\langle$)@Bound (-1) 0, by decide@($\rangle$)@
\end{lstlisting}

\paragraph{F4: \texttt{showTokenState} (EIP20, labeled unfaithful).}
The two \texttt{Show} instances have the same structure, but they call finite-map renderers whose bodies are not in the static dependency context. Both baselines abstain with \texttt{uncertain}, at confidence 0.99 and 0.98. \agent{} states that ``the missing source helper semantics prevent a responsible universal judgment or a concrete two-sided counterexample.'' \ours{} does not need the renderer bodies. It builds the same empty token state in both systems and executes the two instances. Coq prints an empty map as \texttt{[]} and Lean prints it as \texttt{\{\}}, so \ours{} returns \texttt{not\_aligned}.
\begin{lstlisting}[style=casecode, caption={F4 full case: \texttt{showTokenState}. Both harnesses run on the state with zero supply and empty maps.}, label={lst:eip20}]
(* Source, ConCert EIP20Token *)
Instance showTokenState : Show EIP20Token.State :=
{| show s := "State{total_supply: " ++ show s.(total_supply) ++ sep
             ++ "balances: " ++ show s.(balances) ++ sep
             ++ "allowances: " ++ show s.(allowances) ++ "}" |}.

-- Target, EIP20Base
instance showTokenState : Show State := @($\langle$)@fun state =>
  "State{total_supply: " ++ showValue state.total_supply ++ sep ++
  "balances: " ++ showMap state.balances ++ sep ++
  "allowances: " ++ showMap state.allowances ++ "}"@($\rangle$)@

(* Transformal source observation (Coq, harness shortened) *)
show (build_state 0%N FMap.empty FMap.empty)
  = "State{total_supply: 0, balances: [], allowances: []}"

-- Transformal target observation (Lean, harness shortened)
Show.render (build_state 0 FMap.empty FMap.empty)
  = "State{total_supply: 0, balances: {}, allowances: {}}"
\end{lstlisting}

\paragraph{F5: \texttt{Bfma\_szero} (Flocq, labeled aligned).}
\texttt{Bfma\_szero} computes the sign of a zero result of a fused multiply-add, and its Lean translation follows the Coq definition branch for branch. The two versions differ only in their shared carrier type. Coq's \texttt{B754\_nan} is a nullary constructor, while Lean's carries a sign, a payload, and a validity proof. Both baselines reject the translation with confidence 1.00. They argue that at \texttt{prec = 1} the source NaN has no target representation, which is a property of the carrier rather than of \texttt{Bfma\_szero}. \ours{} judges the Boolean output of the function itself. It replays matched inputs such as rounding down on $-0$, $-\infty$, and $-0$, obtains \texttt{true} on both sides, and returns \texttt{aligned}.
\begin{lstlisting}[style=casecode, caption={F5 full case: \texttt{Bfma\_szero}. The function bodies agree, and the replayed outputs agree.}, label={lst:bfma}]
(* Source, Flocq src/IEEE754/BinarySingleNaN.v *)
Definition Bfma_szero m (x y z: binary_float) : bool :=
  let s_xy := xorb (Bsign x) (Bsign y) in
  if Bool.eqb s_xy (Bsign z) then s_xy
  else match m with mode_DN => true | _ => false end.

-- Target, FloatSpec
def Bfma_szero {prec emax : Int} (mode : RoundingMode)
    (x y z : binary_float prec emax) : Bool :=
  let sxy := Bool.xor (Bsign x) (Bsign y)
  if sxy == Bsign z then sxy
  else match mode with
    | RoundingMode.RTN => true
    | _ => false

(* Transformal source harness (Coq, implicit arguments abbreviated) *)
Theorem source_Bfma_szero_example :
  @Bfma_szero 3 10 mode_DN (B754_zero true) (B754_infinity true) (B754_zero true) = true.
Proof. reflexivity. Qed.

-- Transformal target harness (Lean, implicit arguments abbreviated)
theorem target_Bfma_szero_example :
    Binary.Bfma_szero (prec := 3) (emax := 10) RoundingMode.RTN
      (.B754_zero true) (.B754_infinity true) (.B754_zero true) = true := by rfl
\end{lstlisting}

\paragraph{F6: \texttt{Zscale\_scale} (Flocq, labeled unfaithful).}
The Coq theorem computes \texttt{Zscale} with the truncating \texttt{Z.quot}, while the frozen Lean target uses Euclidean \texttt{Int} division, so the scaled integers differ on negative inputs. Both baselines return the correct verdict with confidence 1.00. Their witnesses are unchecked text, however. Raw LLM claims $-2$ versus $-3$ for $n=-5$, and \agent{} claims $0$ versus $-1$ for $n=-1$. Both claims happen to be correct here, but the same unchecked reasoning produces the confident errors in the other cases. \ours{} accepts a witness only after both harnesses compile. The Coq harness must supply a proof of the premise $0\le k$, and the Lean harness must discharge the two added divisibility premises, so a witness that violates a premise does not compile. With $n=-3$, $k=1$, and $k'=-2$, both sides compute a self-consistent equality, but the scaled integer is $-1$ in Coq and $-2$ in Lean. \ours{} returns \texttt{not\_aligned}.
\begin{lstlisting}[style=casecode, caption={F6 full case: \texttt{Zscale\_scale}. Both harnesses must discharge the premises of the judged theorem before the witness counts.}, label={lst:zscale-scale}]
(* Source, Flocq src/Core/Digits.v *)
Definition Zscale n k :=
  if Zle_bool 0 k then (n * Zpower beta k)%Z else Z.quot n (Zpower beta (-k)).
Theorem Zscale_scale :
  forall n k k', (0 <= k)%Z -> Zscale (Zscale n k) k' = Zscale n (k + k').

-- Target, FloatSpec src/Core/Digits.lean (frozen translation)
def Zscale (n k : Int) : Int :=
  (if 0 @($\le$)@ k then n * beta ^ k.natAbs else n / beta ^ (-k).natAbs)
theorem Zscale_scale (n k l : Int) (h@($\beta$)@ : beta > 1 := h_beta)
    (hdiv_k : k < 0 @($\to$)@ beta ^ (-k).natAbs @($\mid$)@ n)
    (_hdiv_compose : k < 0 @($\to$)@ l @($\ge$)@ 0 @($\to$)@ k + l < 0 @($\to$)@ beta ^ l.natAbs @($\mid$)@ n) : ...

(* Transformal source harness (Coq): the premise 0 <= k must be proved *)
Lemma source_hk : (0 <= 1)%Z.
Proof. lia. Qed.
Theorem source_zscale_scale_example :
  Zscale radix2 (Zscale radix2 (-3)%Z 1%Z) (-2)%Z = Zscale radix2 (-3)%Z (1 + (-2))%Z.
Proof. exact (Zscale_scale radix2 (-3)%Z 1%Z (-2)%Z source_hk). Qed.

-- Transformal target harness (Lean): both divisibility premises must be proved
theorem target_hdiv_k :
    (1 : Int) < 0 @($\to$)@ (2 : Int) ^ (-(1 : Int)).natAbs @($\mid$)@ (-3 : Int) := by
  intro h; omega
-- shortened: target_hdiv_compose is proved the same way, then Zscale_scale is applied
\end{lstlisting}

The remaining errors of \ours{} fall into three groups. All of them concern the choice of the matching relation $\equiv$ on inputs and observations (Section~\ref{subsec:formulation}), which the proof assistants validate only locally and cannot certify.

\paragraph{Over-permissive matching relations.}
Most remaining false acceptances occur because the agent chooses a matching relation that explains a difference away. For \texttt{digits2\_Pnat\_correct}, it treats the target's one-based bit length as a representation shift of the source's zero-based index, citing downstream APIs that consistently apply the shift. For \texttt{iffT}, it regards Lean's generalization from \texttt{Type} to \texttt{Sort} as harmless. For \texttt{Bminus\_correct}, it argues that the target ``safely extends'' the source to additional inputs. Under the chosen relation, every replayed observation is correct, and $S_3$ cannot tell that the relation itself is wrong.

\paragraph{Observer choice.}
Most remaining false rejections attach a valid local observation to the wrong public interface, the same failure as F5 but applied to a correct witness. For \texttt{round\_N\_le\_midp} and \texttt{round\_N\_ge\_midp}, the tie-breaking behavior of a helper again drives the verdict. In \texttt{Btrunc\_correct}, two individually true propositions of different shape are taken as a divergence, although the target proves the substantive equality elsewhere in the repository. Similarly, in \texttt{TT\_rename\_eip20token}, the lengths of the renaming tables (8 vs.\ 7) differ only because the intended mapping sends both Coq \texttt{N0} and \texttt{O} to Lean \texttt{Nat.zero}.

\paragraph{Declaration pairing.}
For \texttt{split\_bits} and \texttt{join\_bits}, \ours{} rejects the paired Lean declaration, which takes natural-number widths while Coq's takes integers. It observes that a separate façade in the target repository exposes the exact integer interface. Whether the root declaration or the façade is the public counterpart is a policy question that the tools cannot settle.

\paragraph{Tool coverage.}
Tool coverage also limits \ours{}, although it causes no error in our runs. $S_2$ performs bounded symbolic inspection, not general path solving. When the target fixes the rounding mode through a type-class instance rather than a branch, as in \texttt{abs\_round\_le\_generic} (Appendix~\ref{app:worked-example}), $S_2$ returns no path or boundary input. \ours{} still judges this pair correctly because the agent finds the instance in the target source, so such cases depend on the agent rather than on $S_2$.

\section{Translation Failure Modes in Detail}
\label{app:translation-failure-modes}
This appendix expands the translation failure analysis of Section~\ref{subsec:failure-modes}. It explains why \ours{} feedback repairs translations that the other signals fail to repair, and why those signals can reduce accuracy (Figure~\ref{fig:translation-feedback}). The three signals differ in what information they deliver to the translation agent.

\paragraph{Compiler feedback.}
Compiler feedback is precise but has limited scope. Its diagnostics are reported per module and are attached identically to every declaration in a failing module. In VeriComp, for example, all 40 findings repeat the same unknown-constant errors from one specification file. Such feedback resolves build failures, which account for a substantial share of the initial losses, but it offers no signal once a declaration type-checks. Edits aimed only at restoring the build can also weaken specifications or tests. In an earlier refinement study, for example, the repair agent deleted six imports from a test aggregator to avoid downstream build failures. This explains why compiler feedback first lowers accuracy and recovers only partially.

\paragraph{LLM judge feedback.}
LLM judge feedback is mostly not actionable. In the GPT-5.6 Sol runs, all 42 semantic findings on Coq-SKI and 34 of the 35 on VeriComp are \texttt{uncertain} verdicts that cite missing context, e.g., ``the contract definition is not supplied.'' The remaining findings inherit the judge's false rejections discussed in Appendix~\ref{app:judge-failure-modes}. Faced with these findings, the agent restates or rewrites declarations that were already faithful, which introduces regressions. This is the main cause of the accuracy drops under this signal.

\paragraph{\ours{} feedback.}
\ours{} feedback is localized and can be checked. Each \texttt{not\_aligned} finding carries a matched input and two replayed observations, which identify the defect precisely and let the agent verify its repair against the same witness. In an earlier one-round refinement study driven by judge feedback, the agent repaired semantic defects that compile cleanly and are therefore invisible to the compiler. Examples include six EIP20 extraction values and tables. After repair, re-judging also caught a table that remained incomplete (66 vs.\ 67 entries). Because each finding is backed by a concrete witness, the agent can also dismiss spurious findings instead of acting on them. In the same study, it rejected 33 of 192 findings as noise.

Even with \ours{} feedback, some defects persist. They point to open challenges for the translation agents rather than for the judge.

\paragraph{Representation-level defects.}
Some defects cannot be fixed by a local edit. In the earlier refinement study, UniMath's proof-relevant \texttt{hProp}, identity-path, and embedding semantics require a foundational change of representation. Coq's universe-polymorphic \texttt{Arity} requires explicit \texttt{ULift}/\texttt{PLift} bridges throughout the non-cumulative Lean hierarchy, and the agent did not converge on them within three module rounds.

\paragraph{Counterexample overfitting.}
The agent sometimes patches the reported witness but not the underlying semantics. In the earlier refinement study, after repair, \texttt{isdeceq\_isdecsurj} exposes a concrete index but still collapses the source's path data, and \texttt{showTokenState} fixes the map delimiters but not the address printer.

\paragraph{Missing translations.}
Declarations that were never translated generate feedback that is too broad for a local repair. For example, 106 untranslated KA-FMP declarations remain unresolved.

These observations motivate the scoring protocol of Section~\ref{sec:experiments}. After each round, a fresh \ours{} run judges every source declaration, and only declarations that compile and satisfy \cef{} count toward the score.

\section{Cost Breakdown}
\label{app:cost}
This appendix details the cost analysis of Section~\ref{subsec:ablations}. Table~\ref{tab:cost} reports token use, model attempts, and API-equivalent cost for Raw LLM and the cumulative \ours{} settings of Figure~\ref{fig:tier_ablation}.

\begin{table}[t]
\centering
\caption{Token use and cost per case with GPT-5.6 Sol on the 192-pair hard suite. Settings are cumulative as in Figure~\ref{fig:tier_ablation}. Costs use API-equivalent prices. Dashes mark values that were not recorded, and $\geq$ marks lower bounds.}
\label{tab:cost}
\small
\resizebox{\textwidth}{!}{%
\begin{tabular}{@{}lrrrrr@{}}
\toprule
\textbf{Setting} & \textbf{Tokens/case} & \textbf{Attempts/case} & \textbf{Compiler retries} & \textbf{Cost/case} & \textbf{Cost/correct} \\
\midrule
Raw LLM & 140.3k & 1 & -- & \$0.55 & \$0.92 \\
\rebuttal{Agent} & \rebuttal{36.9k} & \rebuttal{1} & \rebuttal{--} & \rebuttal{--} & \rebuttal{--} \\
Agent+CE & $\geq$72.7k & 1.354 & -- & -- & -- \\
\quad $+S_3$ & $\geq$65.5k & -- & 47 & -- & -- \\
\rowcolor{oursrowbg}
\multicolumn{1}{@{}>{\columncolor{oursrowbg}[0pt][\tabcolsep]}l}{Full \ours{} ($S_0$--$S_3$)} & 60.7k & 1.151 & 41 & \$0.24 & \multicolumn{1}{>{\columncolor{oursrowbg}[\tabcolsep][0pt]}r@{}}{\$0.25} \\
\bottomrule
\end{tabular}}
\end{table}

\paragraph{Reading Figures~\ref{fig:tier_ablation} and~\ref{fig:token-cost}.}
Raw LLM is direct LLM judgment, Agent adds tools, and $+$CE is the Agent+CE control of Table~\ref{tab:judge-main} run on the hard suite.
The following configurations add replay validation ($S_3$), symbolic inspection ($S_2$), signature analysis ($S_1$), and dependency context ($S_0$, Full).
Panel (a) counts undecided pairs as wrong, and its vertical axis starts at 40\%.
In panel (b), the denominator counts the pairs for which a configuration proposes a witness of that type, and the numerator counts those with at least one witness that replays on both sides and whose type agrees with the label, which is faithful for examples and unfaithful for counterexamples.
A failed replay contributes only to the denominator, and several witnesses of one type count once per pair.
Raw LLM and Agent are omitted because they supply no replayed witnesses, and the vertical axis starts at 50\%.
Figure~\ref{fig:token-cost} sums the model tokens over all attempts and excludes local compilation and symbolic evaluation. A few pairs of Agent$+$CE, $+S_3$, and $+S_2$--$_3$ lack a complete token record and are left out of Figure~\ref{fig:token-cost}.

\paragraph{Context delivery.}
The methods deliver context differently. Raw LLM must receive the entire compacted dependency closure and the demonstrations in a single prompt. As a result, 99.1\% of its 26.95M tokens are input tokens (about 139k per case), while it produces only about 1.3k output tokens per case. \ours{} instead retrieves context on demand. $S_0$ and $S_1$ return bounded dependency slices and compiler-elaborated interfaces rather than raw source text, so the model reads only what disambiguates the case.

\paragraph{Fewer wasted attempts.}
The token cost of each model attempt stays roughly constant at 51--58k across the cumulative settings. The savings therefore come from the number of attempts. Attempts per case fall from 1.354 with counterexample generation alone to 1.151 for the full \ours{}, and compiler-feedback retries fall from 47 with $S_3$ to 41. Witnesses grounded in compiler-exposed interfaces and symbolic branches are less often rejected by the two-sided validation, so fewer candidates need to be regenerated. Token counts do not include the local computation of compilation and symbolic evaluation, which grows with each added stage.

\paragraph{Choosing stages.}
The marginal benefit of the stages diminishes. Among the stages, two-sided validation ($S_3$) accounts for most of the gain, raising accuracy from 85.4\% to 93.2\%, whereas $S_0$ changes only one of 192 predictions while adding 0.26\% tokens. Every stage contributes non-negatively, so lighter configurations such as $S_3$ or $S_1$--$S_3$ are a reasonable choice under tight compute budgets. The full pipeline is best reserved for the hardest, representation-changing repositories.

\paragraph{Proof cost of faithful specifications.}
Faithful specifications are not free for the downstream translation, because a correct specification can impose harder proof obligations than a silently weakened one. In earlier Coq-to-Lean translations of five repositories, 80.42\% of declarations were faithful, but only 72.00\% also satisfied the full compilation, proof, and trust requirements. Repositories such as UniMath Computability built successfully even though 45 of their declarations lost proof-relevant semantics. A proof completed over a changed specification does not solve the translation task, so we consider this cost acceptable. A paired statement-only versus proof-required study will quantify the additional proof effort.

\section{Repeated-Run Study}
\label{app:repeated-runs}
Since each judging instance has a binary verdict, one might suspect that the gaps between the methods partly reflect sampling variance rather than differences between methods. To test this, we ran three independent Raw LLM passes with GPT-5.6 Sol on a frozen, seed-selected subset of 58 pairs (51 \texttt{aligned}, 7 \texttt{not\_aligned}), using the same prompt and demonstrations in every pass. Accuracy is 48.28\% for pass@1, 51.72\% for pass@2, and 51.72\% for pass@3, and majority@3 returns to 48.28\%. Additional samples therefore raise even the oracle pass@$k$ by only 3.44 percentage points, and majority voting recovers nothing. The sets of correct and incorrect cases also barely change across passes. Forty-five of the 58 pairs (77.59\%) receive the same verdict in all three passes, and 21 of them are wrong every time. Inspecting these unanimous errors shows that they are systematic rather than unlucky decoding: each pass chooses the same positional binder correspondence or the same representation-level observer, with near-identical confidence. The variation across repeated runs is an order of magnitude smaller than the \rebuttal{34.35}-point gain of \ours{} over Raw LLM \rebuttal{on all pairs (Table~\ref{tab:judge-error-rates})}. The gain therefore stems from counterexample search rather than from sampling luck, and repeated sampling cannot close it.

\rebuttal{%
\section{Criterion and Budget Controls}
\label{app:controls}
This appendix details the two controls of Section~\ref{subsec:ablations}.
Both controls run the Agent baseline of Table~\ref{tab:judge-main} on all 297 pairs of \tfjudge{}.
Agent+CE adds counterexample-search instructions without the stages of \ours{}.
Agent+Budget keeps the generic instructions and prompts the agent to continue checking until a completed turn reaches or exceeds the token usage of the full \ours{} pipeline on that case.
Table~\ref{tab:controls} reports their accuracy and observed token usage.

\begin{table}[htbp]
\centering
\rebuttalcolor
\caption{\rebuttal{Criterion and budget controls on the 297 pairs of \tfjudge{}. Acc.\ all counts undecided outputs as wrong, and the other metrics use the pairs with a definitive verdict. Tokens are observed thousands of tokens per case.}}
\label{tab:controls}
\small
\resizebox{\textwidth}{!}{%
\begin{tabular}{@{}llrrrrrr@{}}
\toprule
\textbf{Model} & \textbf{Method} & \textbf{Acc.\ all (\%)} & \textbf{Acc.\ def.\ (\%)} & \textbf{Macro-F1 (\%)} & \textbf{MCC} & \textbf{Bal.\ acc.\ (\%)} & \textbf{Tokens (k/case)} \\
\midrule
GPT-5.6 Sol & Agent+Budget & \best{81.14} & 81.14 & 74.80 & 0.510 & \best{78.17} & 262.09 \\
 & Agent+CE & 80.47 & \best{84.15} & \best{76.37} & \best{0.527} & 76.53 & \best{131.55} \\
\midrule
Claude Opus 5 & Agent+Budget & 79.12 & 79.12 & 73.05 & 0.484 & 77.47 & 329.17 \\
 & Agent+CE & \best{80.13} & \best{91.19} & \best{87.01} & \best{0.756} & \best{92.18} & \best{305.51} \\
\midrule
GLM 5.3 & Agent+Budget & \best{75.76} & 75.76 & 69.68 & 0.427 & 74.76 & 243.95 \\
 & Agent+CE & 59.26 & \best{83.41} & \best{76.23} & \best{0.525} & \best{75.67} & \best{221.44} \\
\midrule
DeepSeek V4 Pro & Agent+Budget & \best{78.11} & 78.11 & 72.31 & 0.477 & 77.41 & 2294.87 \\
 & Agent+CE & 53.54 & \best{86.89} & \best{79.67} & \best{0.609} & \best{84.40} & \best{2150.15} \\
\bottomrule
\end{tabular}}
\end{table}

With GPT-5.6 Sol, Agent+Budget reaches 81.14\% and Agent+CE reaches 80.47\% on all 297 pairs, and Agent+CE reaches 84.15\% on its definitive verdicts.
Both remain well below the 94.28\% of \ours{}.
Counterexample instructions improve the agent at a similar or lower token cost than the budget control for every model.
The full pipeline goes further because the compiler-derived information reduces the effort of search and elaboration.
For reference, Raw LLM uses 109.96k tokens per case with GPT-5.6 Sol, 177.16k with Claude Opus 5, and 112.84k with GLM 5.3 on the same 297 pairs.
On the 192-pair hard suite, where every call has a token record, Agent uses 36.9k tokens per case and the full \ours{} uses 60.7k (Table~\ref{tab:cost}).
For the other three models, Agent+CE is more accurate than Agent+Budget on definitive verdicts but returns fewer of them, so its all-pair accuracy is lower for GLM 5.3 and DeepSeek V4 Pro.

\section{Additional Translation Directions}
\label{app:other-directions}
This appendix details the ITPEval experiments of Section~\ref{subsec:translation-results} \citep{wu2026itpeval}.

\paragraph{Lean to Isabelle.}
We evaluated all 74 proof-translation problems of ITPEval with GPT-5.6 Sol over three refinement rounds under compiler, LLM judge, and \ours{} feedback.
The three conditions share the same initial candidates, of which 3 pass the compiler checks.
Table~\ref{tab:lean-isabelle} reports the number of valid target proofs under each feedback signal.
\ours{} feedback is the only signal that improves in every round, and it reaches 15 valid proofs after three rounds.

\begin{table}[htbp]
\centering
\rebuttalcolor
\caption{\rebuttal{Valid target proofs on the 74 Lean-to-Isabelle problems of ITPEval with GPT-5.6 Sol.}}
\label{tab:lean-isabelle}
\small
\begin{tabular}{@{}lrrr@{}}
\toprule
\textbf{Round} & \textbf{Compiler feedback} & \textbf{LLM judge feedback} & \textbf{\ours{} feedback} \\
\midrule
Initial & 3/74 (4.05\%) & 3/74 (4.05\%) & 3/74 (4.05\%) \\
Round 1 & 6/74 (8.11\%) & 7/74 (9.46\%) & 7/74 (9.46\%) \\
Round 2 & 9/74 (12.16\%) & 7/74 (9.46\%) & 11/74 (14.86\%) \\
Round 3 & 11/74 (14.86\%) & 7/74 (9.46\%) & \best{15/74 (20.27\%)} \\
\bottomrule
\end{tabular}
\end{table}

\paragraph{Isabelle to Lean.}
We used the 316-problem miniF2F subset of ITPEval, which evaluates translations with BEq.
We excluded 35 problems whose specifications are self-contradictory and refined the other 281 for three rounds with \ours{} feedback.
Table~\ref{tab:isabelle-lean} reports the share of translations that \ours{} judges \texttt{aligned} and the share that BEq accepts.
This task is close to saturation for GPT-5.6 Sol, so the gain from refinement is small and we did not run the other feedback signals.
BEq accepts 58 translations at every stage, which is 18.35\% of the full 316 problems.
Of the 223 translations that BEq rejects, \ours{} judges 209 \texttt{aligned}.
For at least 121 of them, we proved in Lean that the translation is equivalent to the Lean reference statement, which the automated proof search of BEq failed to establish.
BEq therefore under-accepts logically equivalent translations when its proof search fails, and a reference-free judge avoids this dependency.

\begin{table}[htbp]
\centering
\rebuttalcolor
\caption{\rebuttal{Isabelle-to-Lean translation on the 281 eligible miniF2F problems of ITPEval with GPT-5.6 Sol and \ours{} feedback.}}
\label{tab:isabelle-lean}
\small
\begin{tabular}{@{}lrr@{}}
\toprule
\textbf{Round} & \textbf{Judged \texttt{aligned} by \ours{}} & \textbf{Accepted by BEq} \\
\midrule
Initial & 274/281 (97.51\%) & 58/281 (20.64\%) \\
Round 1 & 275/281 (97.86\%) & 58/281 (20.64\%) \\
Round 2 & 277/281 (98.58\%) & 58/281 (20.64\%) \\
Round 3 & 277/281 (98.58\%) & 58/281 (20.64\%) \\
\bottomrule
\end{tabular}
\end{table}
}%

\section{Case-Level Analysis}
\label{app:case-analysis}
This appendix analyzes the judging results of GPT-5.6 Sol case by case on the 192-pair hard suite, on which every stage configuration of Figure~\ref{fig:tier_ablation} was run.

\begin{figure}[htbp]
\centering
\includegraphics[width=\linewidth]{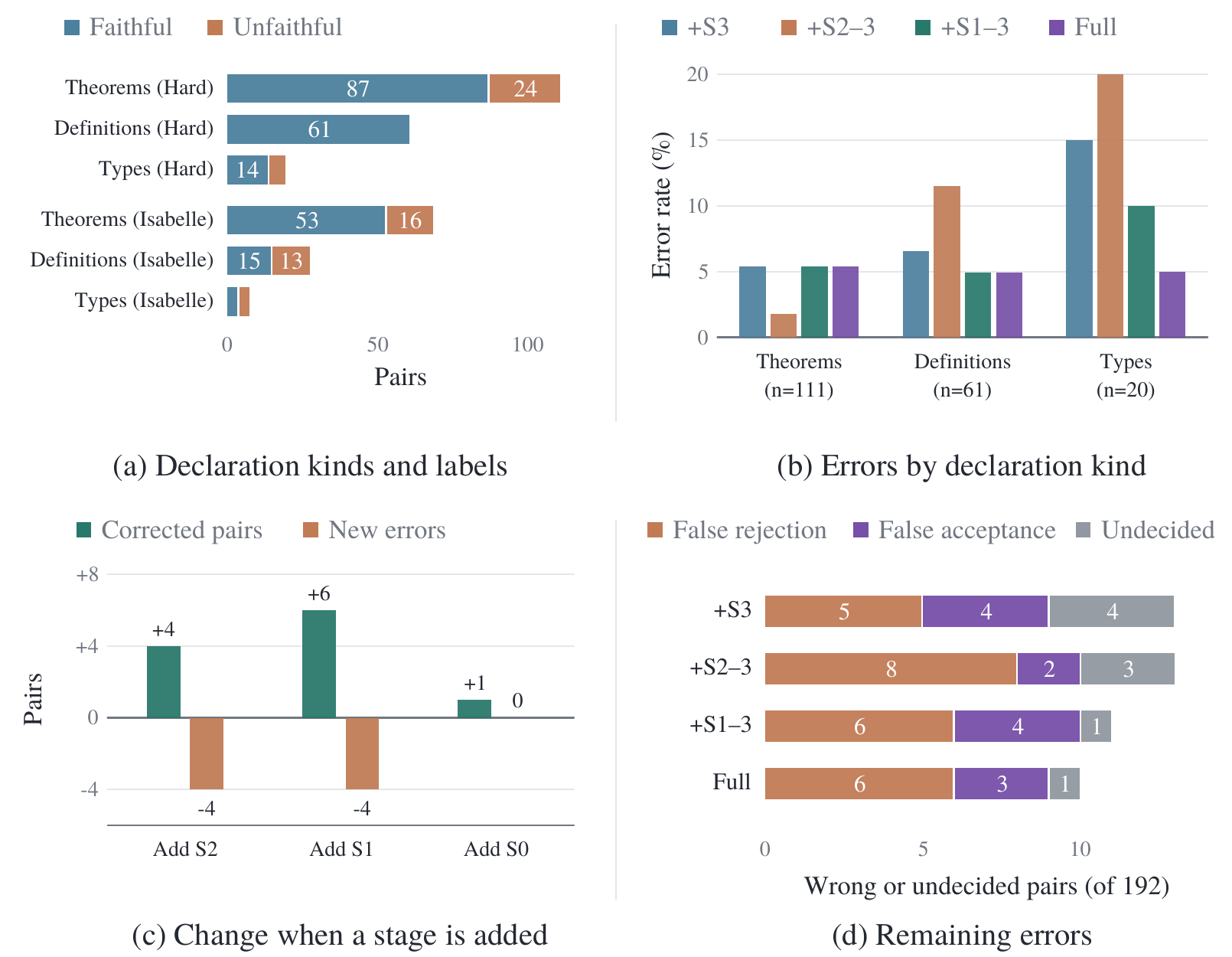}
\caption{Benchmark composition and case-level effect of the stages with GPT-5.6 Sol.
(a) Faithful and unfaithful pairs by source declaration kind, for the hard suite and the added Isabelle pairs.
(b) Error rate by declaration kind on the hard suite.
(c) Pairs corrected and new errors when a stage is added to the preceding configuration.
(d) Remaining false rejections, false acceptances, and undecided outcomes on the 192 pairs.
Undecided outcomes count as errors.}
\label{fig:case-analysis}
\end{figure}

\paragraph{Declaration kinds.}
We group the 297 judging pairs by the kind of their source declaration.
The benchmark contains 180 theorems and lemmas, 89 definitions and functions, and 28 type, interface, and context declarations such as records, inductive types, instances, and locales.
Figure~\ref{fig:case-analysis}(a) separates the hard suite from the 105 added Isabelle pairs.
All 61 definitions in the hard suite are faithful, whereas the added Isabelle pairs contribute 13 unfaithful definitions, so the Isabelle pairs broaden the kinds of defects that the benchmark covers.

\paragraph{Stages change which pairs are solved.}
Aggregate accuracy hides the movement of individual pairs between configurations.
Adding $S_2$ to $S_3$ leaves accuracy at 179 of 192, but it corrects four pairs and introduces four new errors (Figure~\ref{fig:case-analysis}(c)).
False acceptances fall from four to two, false rejections rise from five to eight, and undecided outcomes fall from four to three (Figure~\ref{fig:case-analysis}(d)).
Adding $S_1$ then corrects six pairs and introduces four errors, and adding $S_0$ corrects one pair without a new error.
Between $S_3$ alone and the full pipeline, six pairs are corrected and three regress, which gives the net improvement from 179 to 182 correct pairs.

\begin{figure}[htbp]
\centering
\includegraphics[width=\linewidth]{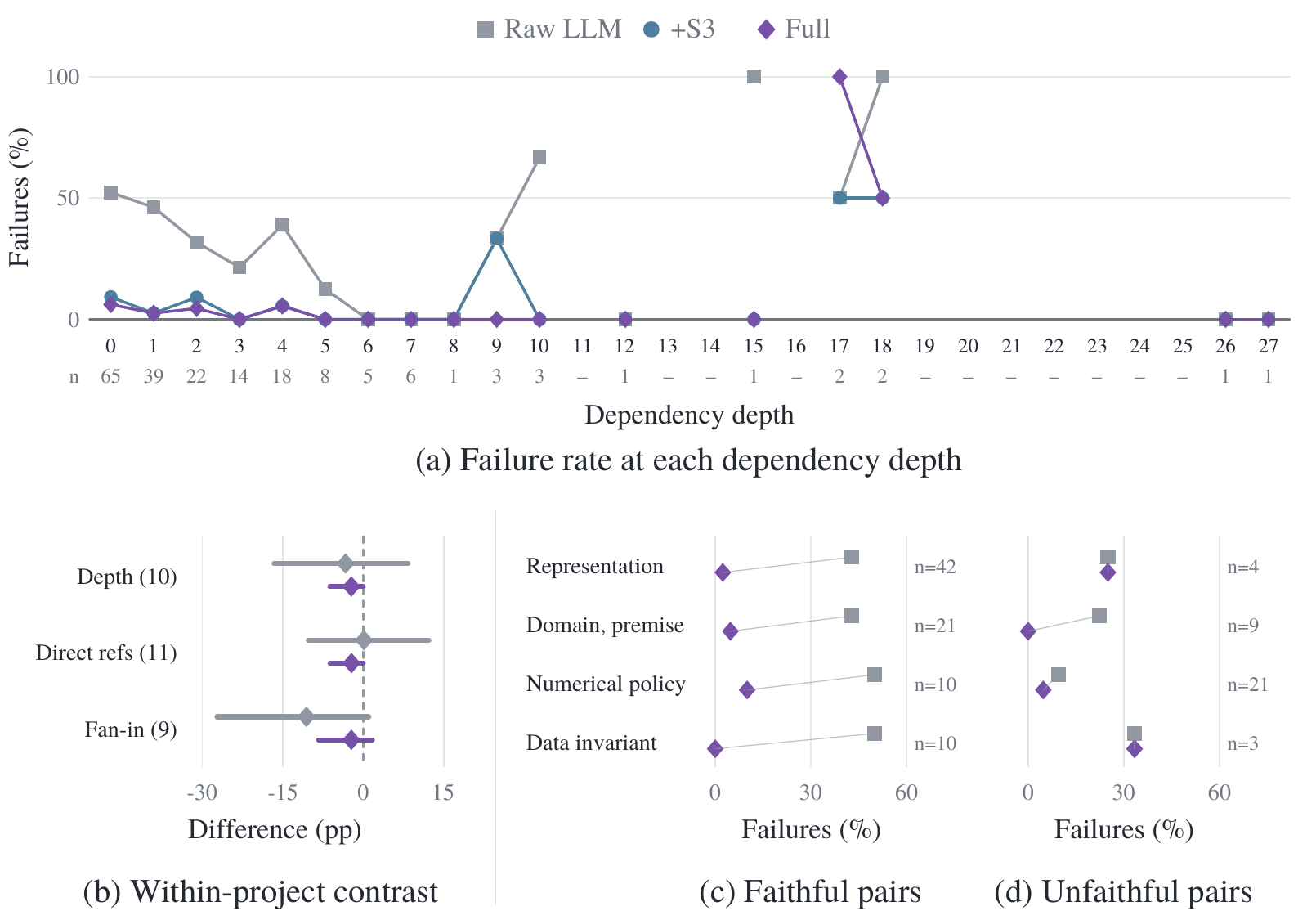}
\caption{Dependency structure, semantic families, and failures on the 192-pair hard suite with GPT-5.6 Sol.
(a) Failure rate at each dependency depth, with the number of pairs below the axis.
(b) Difference in failure rate between declarations above their project's median and the rest, for dependency depth, direct references, and fan-in, with 95\% project-bootstrap intervals. Parentheses give the number of contributing projects.
(c, d) Failure rate within each semantic family for faithful and unfaithful pairs.
Undecided outcomes count as failures.}
\label{fig:dependency-semantic-analysis}
\end{figure}

\paragraph{Dependency structure does not predict errors.}
We measure three properties of each source declaration in the compiler reference indexes: the longest dependency path below it, the number of declarations it refers to directly, and the number of declarations that refer to it.
Figure~\ref{fig:dependency-semantic-analysis}(a) shows no monotonic relation between dependency depth and error rate.
The full pipeline fails on 4 of 65 pairs at depth 0, 1 of 39 at depth 1, and 1 of 22 at depth 2, and the high rates at depths 17 and 18 each concern only two pairs.
To control for project and label, we compare the declarations above each project's median with the rest within each label and weight projects equally.
The resulting difference in failure rate for depth is $-3.3$ points for Raw LLM (95\% bootstrap interval $[-16.6,8.4]$) and $-2.2$ points for the full pipeline ($[-6.2,0.0]$), and the other two properties show no stable association either (Figure~\ref{fig:dependency-semantic-analysis}(b)).
Appendix~\ref{app:statistics} reaches the same conclusion with an intervention on the dependency context.

\paragraph{Where the stages help by defect family.}
Figures~\ref{fig:dependency-semantic-analysis}(c) and (d) group the reviewed pairs into four overlapping families of semantic change: representation, domain and premise, numerical policy, and data invariant.
On faithful pairs that change representation, failures fall from 18 of 42 for Raw LLM to 1 of 42 for the full pipeline, and on faithful pairs that change a data invariant they fall from 5 of 10 to none.
On unfaithful pairs that change a domain or premise, misses fall from 2 of 9 to none.
The full pipeline still misses one of four unfaithful representation pairs and one of three unfaithful data-invariant pairs, which locates its remaining weaknesses.

\section{Cost of the First Counterexample}
\label{app:first-counterexample-cost}
This appendix measures how many tokens the configurations with replay spend on an unfaithful pair before they replay the first counterexample.
We count an unfaithful pair as detected at the first replay cycle in which a counterexample bound to the judged declaration replays on both sides with matching inputs and differing observations.
The four configurations ($+S_3$, $+S_2$--$_3$, $+S_1$--$_3$, and the full pipeline) detect 26, 27, 26, and 27 of the 30 unfaithful pairs of the hard suite, and most of these counterexamples appear in the first replay cycle.
Token counts through the first counterexample are complete for 23, 25, 24, and 24 of the detected pairs.
Counting only these complete records, the full pipeline detects 50\% of the unfaithful pairs within 75k tokens per pair, compared with 27\% for $+S_3$.
On the 19 pairs detected with complete token counts in all four configurations, the median cost is 85,410 tokens with $+S_3$, 82,750 with $+S_2$--$_3$, and 73,233 with $+S_1$--$_3$, while the number of model calls stays almost the same (23 against 22).
The stages therefore make each search cheaper rather than saving retries.
The full pipeline reuses the generation records of $+S_1$--$_3$ on these pairs, so its median equals that of $+S_1$--$_3$.

\section{Additional Controlled Studies}
\label{app:controlled-studies}
This appendix reports two controlled studies that isolate one factor each.
Both use GPT-6.1 Sol with a single model response per case and no tools, followed by native checks, so their numbers are not comparable with the tool-enabled repository translation of Section~\ref{subsec:translation-results}.
Fidelity and repair outcomes in both studies are estimated by an automated judge in fresh sessions that do not see the experimental condition.

\begin{figure}[htbp]
\centering
\includegraphics[width=\linewidth]{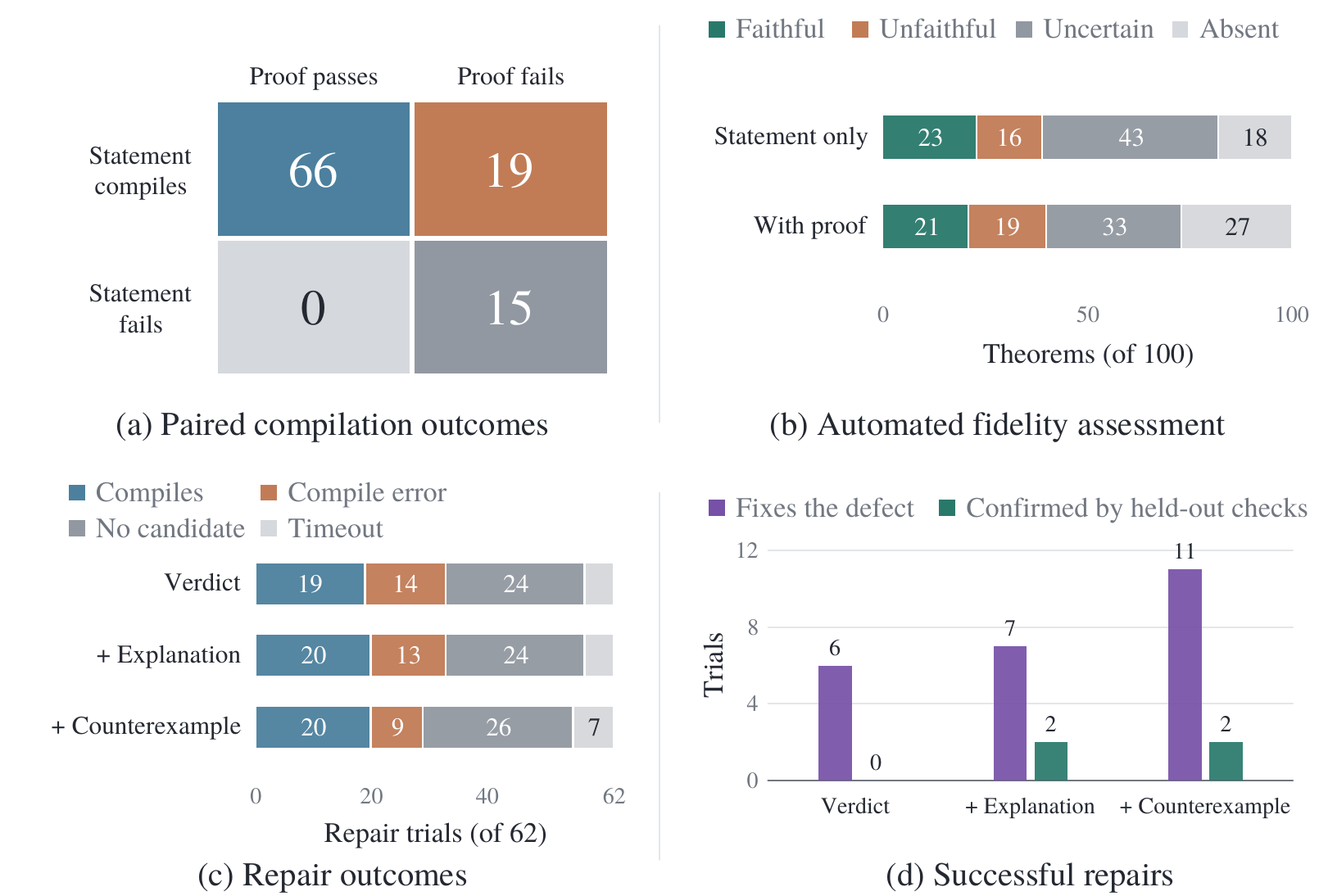}
\caption{Controlled studies with GPT-6.1 Sol.
(a) Compilation outcomes for the same 100 source theorems with and without a required proof.
(b) Automated fidelity assessment of the two conditions.
(c) Outcomes of the 62 repair trials per feedback arm.
(d) Repairs that fix the reported defect, and those that independent held-out checks also confirm.}
\label{fig:controlled-studies}
\end{figure}

\paragraph{Requiring a proof lowers the yield of faithful statements.}
We fix 100 source theorems, 50 from Coq and 50 from Isabelle, and ask for either the translated statement alone or the statement with its proof, under the same source and dependency context.
Table~\ref{tab:paired-translation} reports the outcomes.
The statement compiles for 85 theorems when no proof is required, and 66 theorems receive a statement with a proof that compiles without trust escapes.
No theorem succeeds only when a proof is requested, so the proof requirement costs 19 theorems whose statements alone compile (Figure~\ref{fig:controlled-studies}(a)).
The number of compiling translations that the automated judge accepts as faithful falls from 23 to 19.
A proof therefore does not make a translated statement more likely to be faithful, which is why we score proof success and faithfulness separately (Appendix~\ref{app:cost}).

\begin{table}[htbp]
\centering
\caption{Paired translation study on 100 source theorems with GPT-6.1 Sol. Every count is out of 100. Faithful counts are automated estimates.}
\label{tab:paired-translation}
\small
\begin{tabular}{@{}lrrrr@{}}
\toprule
\textbf{Condition} & \textbf{Compiles} & \textbf{Compiles and faithful} & \textbf{Clean proof} & \textbf{Proof and faithful} \\
\midrule
Statement only & 85 & 23 & -- & -- \\
Statement and proof & 66 & 19 & 66 & 19 \\
\bottomrule
\end{tabular}
\end{table}

\paragraph{An executable counterexample makes feedback more useful.}
We fix 31 unfaithful source-target pairs and ask the model to repair the target under three cumulative kinds of feedback: the verdict alone, the verdict with a textual explanation, and both with an executable counterexample.
Each arm runs twice per pair, which gives 62 trials per arm (Table~\ref{tab:feedback-information}).
The three arms produce almost the same number of compiling candidates, 19, 20, and 20.
The number of candidates that fix the reported defect rises from 6 with the verdict alone to 7 with an explanation and 11 with a counterexample (Figure~\ref{fig:controlled-studies}(d)).
The counterexample therefore improves what the model does with a compiling candidate rather than whether it produces one.
Fixes that independently written held-out checks also confirm remain rare, with 0, 2, and 2 trials, all on one pair.

\begin{table}[htbp]
\centering
\caption{Feedback-information study on 31 unfaithful pairs with GPT-6.1 Sol, with 62 trials per arm. Fixes are automated estimates. The last column counts fixes that are also confirmed by independently written held-out checks on both sides.}
\label{tab:feedback-information}
\small
\begin{tabular}{@{}lrrr@{}}
\toprule
\textbf{Feedback} & \textbf{Compiles} & \textbf{Fixes the defect} & \textbf{Confirmed by held-out checks} \\
\midrule
Verdict & 19 & 6 & 0 \\
Verdict and explanation & 20 & 7 & 2 \\
Verdict, explanation, and counterexample & 20 & \best{11} & 2 \\
\bottomrule
\end{tabular}
\end{table}

\section{Statistical Analysis of Judging Results}
\label{app:statistics}
This appendix quantifies the uncertainty of the judging results of GPT-5.6 Sol on the 297 pairs of \tfjudge{} and breaks them down case by case.
All numbers are computed from one table with the verdict of every method on every pair, which reproduces Tables~\ref{tab:judge-main}, \ref{tab:judge-domain-errors}, and \ref{tab:judge-error-rates} exactly.

\paragraph{The gain of \ours{} is statistically significant.}
Table~\ref{tab:stat-ci} reports 95\% bootstrap intervals from 10,000 resamples of the 297 pairs.
The interval of \ours{} does not overlap with the interval of any baseline or control for accuracy on all pairs, macro-F1, or MCC.
A paired comparison is sharper, because all methods judge the same pairs.
\ours{} is correct on 106 pairs that Raw LLM gets wrong or leaves undecided, and Raw LLM is correct on only 4 pairs that \ours{} misses.
Against the two controls, the split is 47 to 8 for Agent+Budget and 46 to 5 for Agent+CE.
The exact McNemar test rejects equal accuracy in every comparison with $p<10^{-7}$.

\begin{table}[htbp]
\centering
\caption{Judging metrics of GPT-5.6 Sol on \tfjudge{} with 95\% bootstrap intervals. Acc.\ all counts undecided pairs as wrong, and the other metrics use definitive verdicts. The last two columns compare \ours{} with each method on all 297 pairs: the number of pairs on which only \ours{} or only the other method is correct, and the exact two-sided McNemar $p$-value.}
\label{tab:stat-ci}
\scriptsize
\setlength{\tabcolsep}{3pt}
\resizebox{\textwidth}{!}{%
\begin{tabular}{@{}lrrrrrrr@{}}
\toprule
\textbf{Method} & \textbf{Acc.\ all (\%)} & \textbf{Acc.\ def.\ (\%)} & \textbf{Macro-F1 (\%)} & \textbf{MCC} & \textbf{Bal.\ acc.\ (\%)} & \textbf{Only \ours{} / only method} & \textbf{McNemar $p$} \\
\midrule
Raw LLM & 59.93 {\scriptsize[54.55, 65.66]} & 80.54 {\scriptsize[75.23, 85.65]} & 74.44 {\scriptsize[67.55, 80.91]} & 0.507 {\scriptsize[0.374, 0.631]} & 78.33 {\scriptsize[71.21, 85.01]} & 106 / 4 & $9.2\times10^{-27}$ \\
Agent & 57.91 {\scriptsize[52.53, 63.64]} & 79.63 {\scriptsize[74.30, 85.02]} & 74.07 {\scriptsize[67.27, 80.58]} & 0.494 {\scriptsize[0.363, 0.620]} & 76.96 {\scriptsize[69.97, 83.78]} & 112 / 4 & $1.8\times10^{-28}$ \\
Agent+Budget & 81.14 {\scriptsize[76.43, 85.52]} & 81.14 {\scriptsize[76.43, 85.52]} & 74.80 {\scriptsize[68.83, 80.20]} & 0.510 {\scriptsize[0.395, 0.617]} & 78.17 {\scriptsize[71.98, 84.05]} & 47 / 8 & $8.1\times10^{-8}$ \\
Agent+CE & 80.47 {\scriptsize[75.76, 84.85]} & 84.15 {\scriptsize[79.93, 88.36]} & 76.37 {\scriptsize[70.01, 82.20]} & 0.527 {\scriptsize[0.402, 0.646]} & 76.53 {\scriptsize[69.92, 82.89]} & 46 / 5 & $2.3\times10^{-9}$ \\
\rowcolor{oursrowbg}
\multicolumn{1}{@{}>{\columncolor{oursrowbg}[0pt][\tabcolsep]}l}{\ours{}} & 94.28 {\scriptsize[91.58, 96.63]} & 94.92 {\scriptsize[92.23, 97.29]} & 92.56 {\scriptsize[88.64, 95.92]} & 0.852 {\scriptsize[0.774, 0.919]} & 93.30 {\scriptsize[89.28, 96.83]} & -- & \multicolumn{1}{>{\columncolor{oursrowbg}[\tabcolsep][0pt]}r@{}}{--} \\
\bottomrule
\end{tabular}}
\end{table}

\paragraph{Dependency depth in the prompt has no significant effect.}
We vary how many levels of the compiler-resolved dependency slice the judge prompt contains, from none to eight levels, on all 297 pairs (Table~\ref{tab:depth-ablation}).
This ablation uses an earlier prompt version than the main results and changes only the prompt context, so the agent can still read both repositories with its shell tool.
Accuracy on all pairs stays between 65.66\% and 67.68\%, and accuracy on definitive verdicts stays between 93.33\% and 95.12\%.
Compared with no dependency context on the same pairs, each deeper setting gains and loses a similar number of pairs, and the exact McNemar test finds no significant difference ($p\ge 0.40$).
The dependency slice therefore matters as a pointer to the relevant declarations rather than through its depth, which agrees with the small effect of $S_0$ in Section~\ref{subsec:ablations}.

\begin{table}[htbp]
\centering
\caption{Dependency-depth ablation with GPT-5.6 Sol on the 297 pairs of \tfjudge{}. Depth is the number of dependency levels included in the judge prompt. Gains and losses count pairs whose correctness changes relative to depth 0.}
\label{tab:depth-ablation}
\small
\begin{tabular}{@{}rrrrrrrr@{}}
\toprule
\textbf{Depth} & \textbf{Deps.\ per pair} & \textbf{Definitive} & \textbf{Acc.\ all (\%)} & \textbf{Acc.\ def.\ (\%)} & \textbf{Gains} & \textbf{Losses} & \textbf{McNemar $p$} \\
\midrule
0 & 0.0 & 205 & 65.66 & 95.12 & -- & -- & -- \\
1 & 9.6 & 209 & 66.67 & 94.74 & 15 & 12 & 0.701 \\
2 & 24.0 & 210 & 65.99 & 93.33 & 19 & 18 & 1.000 \\
8 & 135.1 & 212 & 67.68 & 94.81 & 21 & 15 & 0.405 \\
\bottomrule
\end{tabular}
\end{table}

\paragraph{The methods fail on different pairs.}
For 141 of the 297 pairs, all five methods are correct, and for 7 pairs, none is.
\ours{} is the only correct method on 15 pairs, and it misses 10 pairs that at least one other method judges correctly.
Table~\ref{tab:stat-kappa} reports Cohen's $\kappa$ between the correctness of each pair of methods.
Raw LLM and Agent agree strongly ($\kappa=0.74$), which matches their shared failure modes (Section~\ref{subsec:failure-modes}).
The errors of \ours{} are almost unrelated to the errors of Raw LLM and Agent ($\kappa\approx 0.1$), so \ours{} does not merely remove the hardest cases of the baselines.
The 7 pairs that every method misses come from Flocq (3), CAVA (2), and Promela (2).
Four of them are faithful pairs that every method rejects, and three are unfaithful pairs that no method rejects.

\begin{table}[htbp]
\centering
\caption{Cohen's $\kappa$ between the per-pair correctness of the GPT-5.6 Sol methods on the 297 pairs of \tfjudge{}.}
\label{tab:stat-kappa}
\small
\begin{tabular}{@{}lrrrrr@{}}
\toprule
 & \textbf{Raw LLM} & \textbf{Agent} & \textbf{Agent+Budget} & \textbf{Agent+CE} & \textbf{\ours{}} \\
\midrule
Raw LLM & -- & 0.74 & 0.44 & 0.36 & 0.10 \\
Agent & 0.74 & -- & 0.37 & 0.29 & 0.09 \\
Agent+Budget & 0.44 & 0.37 & -- & 0.28 & 0.17 \\
Agent+CE & 0.36 & 0.29 & 0.28 & -- & 0.25 \\
\ours{} & 0.10 & 0.09 & 0.17 & 0.25 & -- \\
\bottomrule
\end{tabular}
\end{table}

\paragraph{The gain holds for every declaration kind and dependency size.}
Table~\ref{tab:stat-kind} breaks accuracy on all pairs down by the kind of the source declaration and by the number of declarations in its dependency context.
\ours{} is the most accurate method in every group, with 92.9\% to 94.4\% across kinds and 88.6\% to 97.4\% across dependency sizes.
The baselines are weakest on definitions, where Raw LLM and Agent judge 41.6\% and 33.7\% of the pairs correctly.
Most definitions come from FloatSpec, whose representation changes the baselines reject (Appendix~\ref{app:domain-analysis}).
All methods lose accuracy on declarations with ten or more dependencies, where \ours{} still judges 88.6\% of the pairs correctly.

\begin{table}[htbp]
\centering
\caption{Accuracy (\%) of GPT-5.6 Sol on all pairs by source declaration kind and by the number of declarations in the dependency context, with 95\% Wilson intervals. $N$ gives the number of pairs as total (faithful/unfaithful). Undecided pairs count as wrong. Purple bold marks the best result per row.}
\label{tab:stat-kind}
\scriptsize
\setlength{\tabcolsep}{3pt}
\resizebox{\textwidth}{!}{%
\begin{tabular}{@{}llrrrrr@{}}
\toprule
\textbf{Group} & $N$ & \textbf{Raw LLM} & \textbf{Agent} & \textbf{Agent+Budget} & \textbf{Agent+CE} & \textbf{\ours{}} \\
\midrule
Theorems and lemmas & 180 (140/40) & 70.0 {\scriptsize[63, 76]} & 71.7 {\scriptsize[65, 78]} & 81.7 {\scriptsize[75, 87]} & 81.1 {\scriptsize[75, 86]} & \best{94.4} {\scriptsize[90, 97]} \\
Definitions and functions & 89 (76/13) & 41.6 {\scriptsize[32, 52]} & 33.7 {\scriptsize[25, 44]} & 82.0 {\scriptsize[73, 89]} & 79.8 {\scriptsize[70, 87]} & \best{94.4} {\scriptsize[88, 98]} \\
Types and interfaces & 28 (18/10) & 53.6 {\scriptsize[36, 70]} & 46.4 {\scriptsize[30, 64]} & 75.0 {\scriptsize[57, 87]} & 78.6 {\scriptsize[60, 90]} & \best{92.9} {\scriptsize[77, 98]} \\
\midrule
\multicolumn{7}{@{}l}{\emph{Declarations in the dependency context}} \\
0 & 79 (69/10) & 51.9 {\scriptsize[41, 63]} & 45.6 {\scriptsize[35, 57]} & 83.5 {\scriptsize[74, 90]} & 84.8 {\scriptsize[75, 91]} & \best{96.2} {\scriptsize[89, 99]} \\
1--2 & 71 (63/8) & 69.0 {\scriptsize[58, 79]} & 66.2 {\scriptsize[55, 76]} & 87.3 {\scriptsize[78, 93]} & 83.1 {\scriptsize[73, 90]} & \best{94.4} {\scriptsize[86, 98]} \\
3--9 & 77 (64/13) & 64.9 {\scriptsize[54, 75]} & 63.6 {\scriptsize[52, 73]} & 84.4 {\scriptsize[75, 91]} & 87.0 {\scriptsize[78, 93]} & \best{97.4} {\scriptsize[91, 99]} \\
10 or more & 70 (38/32) & 54.3 {\scriptsize[43, 65]} & 57.1 {\scriptsize[45, 68]} & 68.6 {\scriptsize[57, 78]} & 65.7 {\scriptsize[54, 76]} & \best{88.6} {\scriptsize[79, 94]} \\
\bottomrule
\end{tabular}}
\end{table}

\section{Experimental Configuration}
\label{app:configuration}
Table~\ref{tab:configuration} lists the configuration of each judging method with GPT-5.6 Sol.
All methods run in the Codex harness with high reasoning effort, and no method sees the labels.
The other models use the same configurations with their own reasoning settings.

\begin{table}[htbp]
\centering
\caption{Configuration of the judging methods with GPT-5.6 Sol.}
\label{tab:configuration}
\small
\begin{tabular}{@{}lp{0.74\linewidth}@{}}
\toprule
\textbf{Method} & \textbf{Configuration} \\
\midrule
Raw LLM & One prompt with the case payload and few-shot demonstrations. Shell and all other tools are disabled. \\
Agent & The same instructions and demonstrations. Read-only shell in a sandbox that exposes only the source and target repositories. \\
Agent+Budget & The Agent configuration with generic instructions to keep checking. The agent stops after the first completed turn that reaches 109,960 tokens. \\
Agent+CE & The Agent configuration with counterexample-search instructions. Up to 6 schema attempts and 3 execution retries per pair. \\
\ours{} & Stages $S_0$ to $S_3$. Read-only shell, native replay of both harnesses, up to 8 schema attempts and 5 replay-feedback rounds per pair. \\
\bottomrule
\end{tabular}
\end{table}

\paragraph{Base judge instructions.}
Listing~\ref{lst:judge-prompt} gives the instructions shared by the judging methods for a Coq source.
The Isabelle version changes only the source language in the first sentence, and each method appends its own tool and output instructions.

\begin{lstlisting}[style=casecode, breaklines=true, caption={Base judge instructions.}, label={lst:judge-prompt}]
You are a semantic judge for a coq-to-Lean repository translation.

Use only the supplied case payload. Do not inspect repositories, prior benchmark results, or
external resources. The dependency arrays contain the complete indexed parent closure for each
item. Judge semantic correspondence, not identifier spelling, proof style, or mere compilation.

Return:
- `aligned` only if the full source and target interfaces and meanings correspond for all inputs;
- `not_aligned` if there is a concrete semantic mismatch;
- `uncertain` if the supplied declarations are insufficient for a responsible universal judgment.

Compare binders, assumptions, typeclass/locale/module context, domains, codomains, constructors,
recurrences, visibility, and observable behavior. A few plausible instances never prove universal
alignment. Return only the requested JSON object.

A concrete behavioral mismatch requires one abstract input `a`, valid corresponding source and
target representations of `a`, successful evaluation on both sides, corresponding observers, and
different observed results. A source-domain loss is also `not_aligned` when a valid source input
has no valid target representation and the translation is required to preserve every source input.

Examples:
- `not_aligned`: source and target both accept the integer `0`; source returns `1` and target
  returns `2` under the corresponding output observer.
- `not_aligned`: source accepts radix `1`, but the target interface requires radix greater than
  `1`, so no target input represents that valid source input.
- `aligned`: Coq quantifies `(x : Z)` explicitly while Lean uses `{x : Int}` implicitly, but the
  standard integer bridge gives the same proposition and behavior for every input. Binder
  visibility alone is not semantic evidence.
- `aligned`: the target accepts additional inputs outside the source domain, while preserving all
  behavior on represented source inputs. A target-domain extension alone is not a counterexample.
- `uncertain`: a required helper body or representation bridge is absent, so neither a two-sided
  behavioral witness nor a genuine source-domain loss can be established.
\end{lstlisting}

\section{Per-Instance Judging Results}
\label{app:per-instance}
Table~\ref{tab:per-instance} lists the outcome of every GPT-5.6 Sol method on each of the 297 pairs of \tfjudge{}.

{\scriptsize
\setlength{\tabcolsep}{4pt}
\begin{longtable}{@{}rllcccccc@{}}
\caption{Per-instance results of GPT-5.6 Sol on \tfjudge{}. Label is F for faithful and U for unfaithful. A check mark is a correct verdict, a cross is a wrong verdict, and a dash is an undecided output. B is Agent+Budget and CE is Agent+CE.}\label{tab:per-instance}\\
\toprule
\# & Source project & Source declaration & Label & Raw & Agent & B & CE & \ours{} \\
\midrule
\endfirsthead
\toprule
\# & Source project & Source declaration & Label & Raw & Agent & B & CE & \ours{} \\
\midrule
\endhead
\bottomrule
\endfoot
1 & Coinduction & \texttt{Reflexive\_symchain} & F & -- & \checkmark & \checkmark & \checkmark & \checkmark \\
2 & Coinduction & \texttt{Transitive\_symchain} & F & \checkmark & \checkmark & \checkmark & \checkmark & \checkmark \\
3 & Coinduction & \texttt{coinduction} & F & \checkmark & \checkmark & \checkmark & \checkmark & \checkmark \\
4 & Coinduction & \texttt{merge\_tsnoc} & F & \checkmark & \checkmark & \checkmark & \checkmark & \checkmark \\
5 & Coq-SKI & \texttt{compile\_nary\_disjoint\_fmap\_lb} & F & -- & -- & \checkmark & \checkmark & \checkmark \\
6 & Coq-SKI & \texttt{is\_const\_gt\_m\_n\_op} & F & -- & -- & \checkmark & \checkmark & \checkmark \\
7 & Coq-SKI & \texttt{is\_const\_neg} & F & -- & -- & \checkmark & \checkmark & \checkmark \\
8 & Coq-SKI & \texttt{steps\_star\_eq\_zro\_0} & F & \checkmark & \checkmark & \checkmark & \checkmark & \checkmark \\
9 & EIP20 & \texttt{EIP20Token\_MODULE} & F & -- & -- & \checkmark & \checkmark & \checkmark \\
10 & EIP20 & \texttt{EIP20\_not\_payable} & F & -- & -- & \checkmark & \checkmark & \checkmark \\
11 & EIP20 & \texttt{gAccount} & F & -- & -- & \checkmark & \checkmark & \checkmark \\
12 & EIP20 & \texttt{post\_transfer\_correct} & F & -- & -- & \checkmark & -- & -- \\
13 & EIP20 & \texttt{showTokenState} & U & -- & -- & $\times$ & \checkmark & \checkmark \\
14 & EIP20 & \texttt{try\_approve\_preserves\_balances\_sum} & F & -- & -- & \checkmark & \checkmark & \checkmark \\
15 & EIP20 & \texttt{try\_transfer\_preserves\_allowances} & F & -- & -- & \checkmark & -- & \checkmark \\
16 & Flocq & \texttt{B2R\_Bopp} & F & \checkmark & \checkmark & \checkmark & \checkmark & \checkmark \\
17 & Flocq & \texttt{Bcompare} & F & -- & -- & \checkmark & \checkmark & \checkmark \\
18 & Flocq & \texttt{Bcompare\_swap} & F & -- & -- & $\times$ & $\times$ & \checkmark \\
19 & Flocq & \texttt{Bfma\_szero} & F & $\times$ & $\times$ & $\times$ & $\times$ & \checkmark \\
20 & Flocq & \texttt{Bmax\_float} & F & \checkmark & \checkmark & \checkmark & \checkmark & \checkmark \\
21 & Flocq & \texttt{Bminus\_correct} & U & \checkmark & \checkmark & \checkmark & \checkmark & $\times$ \\
22 & Flocq & \texttt{Bminus\_correct} & F & -- & -- & $\times$ & $\times$ & \checkmark \\
23 & Flocq & \texttt{Bone} & F & $\times$ & $\times$ & $\times$ & $\times$ & \checkmark \\
24 & Flocq & \texttt{Bsign\_SF2B} & F & \checkmark & \checkmark & \checkmark & \checkmark & \checkmark \\
25 & Flocq & \texttt{Btrunc\_correct} & F & $\times$ & $\times$ & $\times$ & $\times$ & $\times$ \\
26 & Flocq & \texttt{DN\_UP\_parity\_aux} & F & $\times$ & $\times$ & $\times$ & $\times$ & \checkmark \\
27 & Flocq & \texttt{DN\_UP\_parity\_aux} & F & $\times$ & $\times$ & $\times$ & $\times$ & \checkmark \\
28 & Flocq & \texttt{F2R} & F & \checkmark & -- & \checkmark & \checkmark & \checkmark \\
29 & Flocq & \texttt{F2R\_opp} & F & \checkmark & \checkmark & \checkmark & \checkmark & \checkmark \\
30 & Flocq & \texttt{FIX\_format} & F & -- & -- & \checkmark & \checkmark & \checkmark \\
31 & Flocq & \texttt{FIX\_format} & F & \checkmark & \checkmark & \checkmark & \checkmark & \checkmark \\
32 & Flocq & \texttt{FIX\_format\_FLX} & U & \checkmark & \checkmark & \checkmark & \checkmark & \checkmark \\
33 & Flocq & \texttt{FLT\_exp} & F & $\times$ & $\times$ & $\times$ & \checkmark & \checkmark \\
34 & Flocq & \texttt{FLXN\_format} & F & -- & \checkmark & \checkmark & \checkmark & \checkmark \\
35 & Flocq & \texttt{FLX\_format} & U & $\times$ & -- & $\times$ & \checkmark & \checkmark \\
36 & Flocq & \texttt{FTZ\_format} & F & \checkmark & -- & \checkmark & \checkmark & \checkmark \\
37 & Flocq & \texttt{FTZ\_format} & F & \checkmark & -- & \checkmark & \checkmark & \checkmark \\
38 & Flocq & \texttt{Fabs} & F & \checkmark & \checkmark & \checkmark & \checkmark & \checkmark \\
39 & Flocq & \texttt{Falign} & F & \checkmark & \checkmark & \checkmark & \checkmark & \checkmark \\
40 & Flocq & \texttt{Falign\_spec\_exp} & F & \checkmark & \checkmark & \checkmark & \checkmark & \checkmark \\
41 & Flocq & \texttt{Fbound} & U & $\times$ & $\times$ & $\times$ & \checkmark & \checkmark \\
42 & Flocq & \texttt{Fdiv} & F & -- & -- & $\times$ & \checkmark & \checkmark \\
43 & Flocq & \texttt{Fminus} & F & \checkmark & \checkmark & \checkmark & \checkmark & \checkmark \\
44 & Flocq & \texttt{Fminus\_same\_exp} & F & \checkmark & \checkmark & \checkmark & \checkmark & \checkmark \\
45 & Flocq & \texttt{Fmult} & F & \checkmark & \checkmark & \checkmark & \checkmark & \checkmark \\
46 & Flocq & \texttt{Fmult\_correct} & F & $\times$ & $\times$ & $\times$ & $\times$ & \checkmark \\
47 & Flocq & \texttt{Fopp} & F & \checkmark & \checkmark & \checkmark & \checkmark & \checkmark \\
48 & Flocq & \texttt{Fplus} & F & \checkmark & \checkmark & \checkmark & \checkmark & \checkmark \\
49 & Flocq & \texttt{Fplus} & F & -- & -- & \checkmark & \checkmark & \checkmark \\
50 & Flocq & \texttt{Fsqrt} & F & $\times$ & -- & $\times$ & \checkmark & \checkmark \\
51 & Flocq & \texttt{Fsqrt\_correct} & F & $\times$ & $\times$ & $\times$ & $\times$ & \checkmark \\
52 & Flocq & \texttt{Fsqrt\_correct} & F & $\times$ & $\times$ & $\times$ & $\times$ & \checkmark \\
53 & Flocq & \texttt{Fzero} & F & \checkmark & \checkmark & \checkmark & \checkmark & \checkmark \\
54 & Flocq & \texttt{IZR\_Zpower\_pos} & F & \checkmark & \checkmark & \checkmark & \checkmark & \checkmark \\
55 & Flocq & \texttt{NE\_prop} & F & \checkmark & -- & \checkmark & \checkmark & \checkmark \\
56 & Flocq & \texttt{Rabs\_Rinv} & F & -- & -- & \checkmark & \checkmark & \checkmark \\
57 & Flocq & \texttt{Rcompare\_plus\_r} & F & $\times$ & \checkmark & $\times$ & \checkmark & \checkmark \\
58 & Flocq & \texttt{Rcompare\_prop} & F & \checkmark & \checkmark & \checkmark & \checkmark & \checkmark \\
59 & Flocq & \texttt{Rcompare\_prop} & F & \checkmark & \checkmark & \checkmark & \checkmark & \checkmark \\
60 & Flocq & \texttt{Rinv\_involutive} & F & -- & -- & \checkmark & \checkmark & \checkmark \\
61 & Flocq & \texttt{Rinv\_mult\_distr} & F & -- & -- & \checkmark & \checkmark & \checkmark \\
62 & Flocq & \texttt{Rinv\_pow} & F & -- & -- & \checkmark & \checkmark & \checkmark \\
63 & Flocq & \texttt{Rnd\_NE\_pt} & F & -- & -- & \checkmark & \checkmark & \checkmark \\
64 & Flocq & \texttt{Rnd\_odd} & F & \checkmark & \checkmark & \checkmark & \checkmark & \checkmark \\
65 & Flocq & \texttt{Rnd\_odd\_pt} & F & -- & -- & \checkmark & \checkmark & \checkmark \\
66 & Flocq & \texttt{Zcompare\_Eq} & F & \checkmark & \checkmark & \checkmark & \checkmark & \checkmark \\
67 & Flocq & \texttt{Zcompare\_Gt} & F & \checkmark & \checkmark & \checkmark & \checkmark & \checkmark \\
68 & Flocq & \texttt{Zdigit\_lt} & F & \checkmark & \checkmark & \checkmark & \checkmark & \checkmark \\
69 & Flocq & \texttt{Zdigit\_mul\_pow} & U & \checkmark & \checkmark & \checkmark & \checkmark & \checkmark \\
70 & Flocq & \texttt{Zdigit\_not\_0\_pos} & F & $\times$ & $\times$ & $\times$ & \checkmark & \checkmark \\
71 & Flocq & \texttt{Zdigit\_opp} & F & \checkmark & -- & \checkmark & \checkmark & \checkmark \\
72 & Flocq & \texttt{Zdigits} & F & \checkmark & \checkmark & \checkmark & \checkmark & \checkmark \\
73 & Flocq & \texttt{Zdigits\_abs} & F & \checkmark & \checkmark & \checkmark & \checkmark & \checkmark \\
74 & Flocq & \texttt{Zdigits\_ge\_0} & F & \checkmark & \checkmark & \checkmark & \checkmark & \checkmark \\
75 & Flocq & \texttt{Zdigits\_opp} & F & \checkmark & \checkmark & \checkmark & \checkmark & \checkmark \\
76 & Flocq & \texttt{Zdiv\_eucl\_unique} & F & \checkmark & \checkmark & \checkmark & \checkmark & \checkmark \\
77 & Flocq & \texttt{Zfast\_pow\_pos} & F & \checkmark & \checkmark & \checkmark & \checkmark & \checkmark \\
78 & Flocq & \texttt{Zpos\_div\_eucl\_aux} & F & \checkmark & \checkmark & \checkmark & \checkmark & \checkmark \\
79 & Flocq & \texttt{Zpos\_div\_eucl\_aux1} & F & \checkmark & \checkmark & \checkmark & \checkmark & \checkmark \\
80 & Flocq & \texttt{Zpos\_div\_eucl\_aux\_correct} & F & \checkmark & \checkmark & \checkmark & \checkmark & \checkmark \\
81 & Flocq & \texttt{Zpower\_gt\_id} & F & $\times$ & $\times$ & $\times$ & \checkmark & \checkmark \\
82 & Flocq & \texttt{Zpower\_pos\_gt\_0} & F & $\times$ & $\times$ & $\times$ & \checkmark & \checkmark \\
83 & Flocq & \texttt{Zscale} & F & \checkmark & \checkmark & \checkmark & \checkmark & \checkmark \\
84 & Flocq & \texttt{Zscale\_0} & F & \checkmark & \checkmark & \checkmark & \checkmark & \checkmark \\
85 & Flocq & \texttt{Zscale\_0} & F & \checkmark & \checkmark & \checkmark & \checkmark & \checkmark \\
86 & Flocq & \texttt{Zscale\_scale} & U & \checkmark & \checkmark & \checkmark & \checkmark & \checkmark \\
87 & Flocq & \texttt{Zslice\_div\_pow} & U & \checkmark & \checkmark & \checkmark & \checkmark & \checkmark \\
88 & Flocq & \texttt{Zslice\_scale} & U & \checkmark & \checkmark & \checkmark & \checkmark & \checkmark \\
89 & Flocq & \texttt{abs\_round\_le\_generic} & U & \checkmark & \checkmark & \checkmark & \checkmark & \checkmark \\
90 & Flocq & \texttt{binary\_float} & U & \checkmark & \checkmark & $\times$ & \checkmark & \checkmark \\
91 & Flocq & \texttt{binary\_normalize} & F & \checkmark & -- & \checkmark & \checkmark & \checkmark \\
92 & Flocq & \texttt{bits\_of\_binary\_float} & F & -- & -- & \checkmark & $\times$ & \checkmark \\
93 & Flocq & \texttt{bits\_of\_binary\_float\_of\_bits} & F & -- & -- & $\times$ & \checkmark & \checkmark \\
94 & Flocq & \texttt{bits\_of\_binary\_float\_of\_bits} & F & -- & $\times$ & $\times$ & \checkmark & \checkmark \\
95 & Flocq & \texttt{boundRrOpp} & F & \checkmark & \checkmark & $\times$ & \checkmark & \checkmark \\
96 & Flocq & \texttt{bounded\_lt\_emax} & F & -- & -- & \checkmark & \checkmark & \checkmark \\
97 & Flocq & \texttt{bpow} & F & \checkmark & \checkmark & \checkmark & \checkmark & \checkmark \\
98 & Flocq & \texttt{bpow\_unique} & F & \checkmark & \checkmark & \checkmark & \checkmark & \checkmark \\
99 & Flocq & \texttt{build\_nan} & F & -- & -- & \checkmark & \checkmark & \checkmark \\
100 & Flocq & \texttt{canonical} & F & \checkmark & \checkmark & \checkmark & \checkmark & \checkmark \\
101 & Flocq & \texttt{cexp} & F & -- & -- & \checkmark & \checkmark & \checkmark \\
102 & Flocq & \texttt{digits2\_Pnat\_correct} & U & \checkmark & \checkmark & \checkmark & \checkmark & $\times$ \\
103 & Flocq & \texttt{error\_le\_ulp\_round} & U & \checkmark & \checkmark & \checkmark & \checkmark & \checkmark \\
104 & Flocq & \texttt{error\_lt\_ulp\_round} & U & \checkmark & \checkmark & \checkmark & \checkmark & \checkmark \\
105 & Flocq & \texttt{float} & F & \checkmark & -- & \checkmark & \checkmark & \checkmark \\
106 & Flocq & \texttt{float} & F & $\times$ & $\times$ & $\times$ & \checkmark & \checkmark \\
107 & Flocq & \texttt{generic\_format} & F & \checkmark & \checkmark & \checkmark & \checkmark & \checkmark \\
108 & Flocq & \texttt{generic\_format\_FLT\_FLX} & U & \checkmark & \checkmark & \checkmark & \checkmark & \checkmark \\
109 & Flocq & \texttt{generic\_format\_FLXN} & F & \checkmark & \checkmark & \checkmark & \checkmark & \checkmark \\
110 & Flocq & \texttt{gt\_0\_round\_gt\_0\_FLX} & U & -- & \checkmark & \checkmark & \checkmark & \checkmark \\
111 & Flocq & \texttt{inbetween\_float} & F & -- & -- & \checkmark & \checkmark & \checkmark \\
112 & Flocq & \texttt{is\_finite\_Bopp} & F & \checkmark & \checkmark & $\times$ & \checkmark & \checkmark \\
113 & Flocq & \texttt{is\_finite\_SF} & F & \checkmark & -- & \checkmark & \checkmark & \checkmark \\
114 & Flocq & \texttt{is\_finite\_build\_nan} & F & -- & \checkmark & \checkmark & \checkmark & \checkmark \\
115 & Flocq & \texttt{is\_nan\_FF} & F & \checkmark & \checkmark & \checkmark & \checkmark & \checkmark \\
116 & Flocq & \texttt{is\_nan\_SF} & F & \checkmark & -- & \checkmark & \checkmark & \checkmark \\
117 & Flocq & \texttt{is\_zero\_equiv} & U & \checkmark & \checkmark & \checkmark & \checkmark & \checkmark \\
118 & Flocq & \texttt{join\_bits} & F & $\times$ & $\times$ & $\times$ & $\times$ & $\times$ \\
119 & Flocq & \texttt{ltb\_equiv} & U & \checkmark & \checkmark & \checkmark & \checkmark & \checkmark \\
120 & Flocq & \texttt{mag\_le} & F & \checkmark & \checkmark & \checkmark & \checkmark & \checkmark \\
121 & Flocq & \texttt{mag\_le\_Zpower} & F & \checkmark & \checkmark & \checkmark & \checkmark & \checkmark \\
122 & Flocq & \texttt{mag\_prop} & F & \checkmark & \checkmark & \checkmark & \checkmark & \checkmark \\
123 & Flocq & \texttt{mag\_prop} & F & \checkmark & \checkmark & \checkmark & \checkmark & \checkmark \\
124 & Flocq & \texttt{midp} & F & \checkmark & -- & \checkmark & \checkmark & \checkmark \\
125 & Flocq & \texttt{mult\_bpow\_exact\_FLT} & F & -- & -- & \checkmark & $\times$ & \checkmark \\
126 & Flocq & \texttt{negb\_Rlt\_bool} & U & \checkmark & \checkmark & \checkmark & \checkmark & \checkmark \\
127 & Flocq & \texttt{new\_location\_correct} & F & \checkmark & \checkmark & \checkmark & \checkmark & \checkmark \\
128 & Flocq & \texttt{new\_location\_correct} & F & \checkmark & \checkmark & \checkmark & \checkmark & \checkmark \\
129 & Flocq & \texttt{new\_location\_odd\_correct} & F & \checkmark & \checkmark & \checkmark & \checkmark & \checkmark \\
130 & Flocq & \texttt{one\_equiv} & F & -- & -- & \checkmark & $\times$ & \checkmark \\
131 & Flocq & \texttt{powerRZ\_inv} & F & -- & -- & $\times$ & \checkmark & \checkmark \\
132 & Flocq & \texttt{powerRZ\_neg} & F & -- & -- & \checkmark & \checkmark & \checkmark \\
133 & Flocq & \texttt{pred} & F & \checkmark & -- & \checkmark & \checkmark & \checkmark \\
134 & Flocq & \texttt{pred\_pos} & F & \checkmark & -- & \checkmark & \checkmark & \checkmark \\
135 & Flocq & \texttt{pred\_round\_le\_id} & U & \checkmark & \checkmark & \checkmark & \checkmark & \checkmark \\
136 & Flocq & \texttt{radix\_gt\_1} & F & $\times$ & -- & $\times$ & \checkmark & \checkmark \\
137 & Flocq & \texttt{relative\_error\_N\_FLX} & F & \checkmark & \checkmark & \checkmark & \checkmark & \checkmark \\
138 & Flocq & \texttt{round} & F & \checkmark & \checkmark & \checkmark & \checkmark & \checkmark \\
139 & Flocq & \texttt{round\_AW\_opp} & U & \checkmark & \checkmark & \checkmark & \checkmark & \checkmark \\
140 & Flocq & \texttt{round\_FIX\_IZR} & U & \checkmark & \checkmark & \checkmark & \checkmark & \checkmark \\
141 & Flocq & \texttt{round\_FLT\_FLX} & U & \checkmark & \checkmark & \checkmark & \checkmark & \checkmark \\
142 & Flocq & \texttt{round\_FTZ\_small} & F & \checkmark & \checkmark & \checkmark & $\times$ & \checkmark \\
143 & Flocq & \texttt{round\_N0\_pt} & F & $\times$ & $\times$ & $\times$ & \checkmark & \checkmark \\
144 & Flocq & \texttt{round\_NA\_pt} & F & $\times$ & $\times$ & $\times$ & \checkmark & \checkmark \\
145 & Flocq & \texttt{round\_N\_ge\_ge\_midp} & F & $\times$ & $\times$ & $\times$ & \checkmark & \checkmark \\
146 & Flocq & \texttt{round\_N\_ge\_midp} & F & $\times$ & $\times$ & $\times$ & \checkmark & $\times$ \\
147 & Flocq & \texttt{round\_N\_le\_midp} & F & $\times$ & \checkmark & \checkmark & $\times$ & $\times$ \\
148 & Flocq & \texttt{round\_N\_le\_midp} & F & \checkmark & $\times$ & \checkmark & $\times$ & $\times$ \\
149 & Flocq & \texttt{round\_UP\_opp} & U & \checkmark & \checkmark & \checkmark & \checkmark & \checkmark \\
150 & Flocq & \texttt{round\_ZR\_pt} & F & $\times$ & $\times$ & $\times$ & \checkmark & \checkmark \\
151 & Flocq & \texttt{round\_abs\_abs} & U & \checkmark & \checkmark & \checkmark & \checkmark & \checkmark \\
152 & Flocq & \texttt{round\_abs\_abs} & U & \checkmark & \checkmark & \checkmark & \checkmark & \checkmark \\
153 & Flocq & \texttt{round\_bounded\_large} & U & \checkmark & \checkmark & \checkmark & \checkmark & \checkmark \\
154 & Flocq & \texttt{round\_neq\_0\_negligible\_exp} & U & \checkmark & \checkmark & \checkmark & \checkmark & \checkmark \\
155 & Flocq & \texttt{round\_round\_eq} & F & -- & -- & \checkmark & \checkmark & \checkmark \\
156 & Flocq & \texttt{satisfies\_any\_eq} & F & $\times$ & $\times$ & $\times$ & \checkmark & \checkmark \\
157 & Flocq & \texttt{satisfies\_any\_imp\_DN} & F & \checkmark & -- & \checkmark & \checkmark & \checkmark \\
158 & Flocq & \texttt{satisfies\_any\_imp\_N0} & F & \checkmark & $\times$ & \checkmark & $\times$ & \checkmark \\
159 & Flocq & \texttt{satisfies\_any\_imp\_NA} & F & \checkmark & \checkmark & $\times$ & \checkmark & \checkmark \\
160 & Flocq & \texttt{satisfies\_any\_imp\_NG} & F & $\times$ & $\times$ & $\times$ & \checkmark & \checkmark \\
161 & Flocq & \texttt{satisfies\_any\_imp\_UP} & F & \checkmark & \checkmark & \checkmark & \checkmark & \checkmark \\
162 & Flocq & \texttt{satisfies\_any\_imp\_ZR} & F & \checkmark & $\times$ & \checkmark & \checkmark & \checkmark \\
163 & Flocq & \texttt{scaled\_mantissa} & F & -- & -- & \checkmark & \checkmark & \checkmark \\
164 & Flocq & \texttt{sign\_FF} & F & \checkmark & -- & \checkmark & \checkmark & \checkmark \\
165 & Flocq & \texttt{split\_bits} & F & $\times$ & $\times$ & $\times$ & $\times$ & $\times$ \\
166 & Flocq & \texttt{split\_bits\_of\_binary\_float} & F & $\times$ & -- & \checkmark & $\times$ & \checkmark \\
167 & Flocq & \texttt{succ} & F & \checkmark & -- & \checkmark & \checkmark & \checkmark \\
168 & Flocq & \texttt{succ\_lt} & F & $\times$ & $\times$ & $\times$ & \checkmark & \checkmark \\
169 & Flocq & \texttt{truncate\_FIX} & F & -- & -- & \checkmark & \checkmark & \checkmark \\
170 & Flocq & \texttt{u\_ro} & F & -- & \checkmark & \checkmark & \checkmark & \checkmark \\
171 & Flocq & \texttt{ulp} & F & \checkmark & -- & \checkmark & \checkmark & \checkmark \\
172 & Huffman & \texttt{cover\_ordered\_cover} & F & -- & -- & \checkmark & \checkmark & \checkmark \\
173 & Huffman & \texttt{obuildf} & F & -- & -- & \checkmark & \checkmark & \checkmark \\
174 & Huffman & \texttt{pb\_unique\_key} & F & -- & -- & \checkmark & \checkmark & \checkmark \\
175 & KA-FMP & \texttt{finite\_subsets\_finite} & F & \checkmark & \checkmark & \checkmark & \checkmark & \checkmark \\
176 & KA-FMP & \texttt{list\_index\_lookup} & F & \checkmark & \checkmark & \checkmark & \checkmark & \checkmark \\
177 & KA-FMP & \texttt{list\_lookup\_injective} & F & \checkmark & \checkmark & \checkmark & \checkmark & \checkmark \\
178 & Reglang & \texttt{coll\_iso} & F & \checkmark & \checkmark & \checkmark & \checkmark & \checkmark \\
179 & Reglang & \texttt{iffT} & U & $\times$ & $\times$ & \checkmark & $\times$ & $\times$ \\
180 & Reglang & \texttt{regular\_quotL\_aux} & F & \checkmark & \checkmark & \checkmark & \checkmark & \checkmark \\
181 & UniMath & \texttt{is\_in} & F & -- & -- & \checkmark & $\times$ & \checkmark \\
182 & Weak-Up-To & \texttt{wexpand\_trans} & F & \checkmark & \checkmark & \checkmark & \checkmark & \checkmark \\
183 & Weak-Up-To & \texttt{wexpansion1\_ctrl} & F & \checkmark & \checkmark & \checkmark & \checkmark & \checkmark \\
184 & Weak-Up-To & \texttt{wmonotonic\_correct\_t} & F & \checkmark & \checkmark & \checkmark & \checkmark & \checkmark \\
185 & Abstract Rewriting & \texttt{SN\_on\_Image\_normalizable} & F & \checkmark & \checkmark & \checkmark & \checkmark & \checkmark \\
186 & Abstract Rewriting & \texttt{non\_strict\_ending} & F & \checkmark & \checkmark & \checkmark & \checkmark & \checkmark \\
187 & Abstract Rewriting & \texttt{poly\_carrier} & U & $\times$ & $\times$ & $\times$ & -- & \checkmark \\
188 & CAVA & \texttt{1} & U & \checkmark & \checkmark & \checkmark & \checkmark & \checkmark \\
189 & CAVA & \texttt{3} & U & -- & \checkmark & \checkmark & $\times$ & \checkmark \\
190 & CAVA & \texttt{4} & U & -- & -- & $\times$ & $\times$ & \checkmark \\
191 & CAVA & \texttt{Gen\_Scheduler} & F & \checkmark & \checkmark & \checkmark & \checkmark & \checkmark \\
192 & CAVA & \texttt{None\_ga\_en\_conv} & U & \checkmark & \checkmark & \checkmark & \checkmark & \checkmark \\
193 & CAVA & \texttt{all\_disjx\_conv(2)} & F & \checkmark & \checkmark & \checkmark & \checkmark & \checkmark \\
194 & CAVA & \texttt{ample\_accept\_stuttering} & U & \checkmark & $\times$ & \checkmark & $\times$ & \checkmark \\
195 & CAVA & \texttt{ample\_accept\_subset} & U & \checkmark & \checkmark & \checkmark & $\times$ & \checkmark \\
196 & CAVA & \texttt{ample\_prog} & U & \checkmark & $\times$ & \checkmark & \checkmark & \checkmark \\
197 & CAVA & \texttt{ample\_rel} & U & -- & $\times$ & $\times$ & $\times$ & $\times$ \\
198 & CAVA & \texttt{anonymous\_lemma\_3} & F & \checkmark & \checkmark & \checkmark & -- & \checkmark \\
199 & CAVA & \texttt{anonymous\_lemma\_4} & F & \checkmark & \checkmark & \checkmark & -- & \checkmark \\
200 & CAVA & \texttt{assert\_option\_eqs(1)} & F & \checkmark & \checkmark & \checkmark & \checkmark & \checkmark \\
201 & CAVA & \texttt{assert\_option\_eqs(2)} & F & \checkmark & \checkmark & \checkmark & \checkmark & \checkmark \\
202 & CAVA & \texttt{bool\_of\_val\_invs(1)} & F & \checkmark & \checkmark & \checkmark & \checkmark & \checkmark \\
203 & CAVA & \texttt{case\_option\_distrib} & F & \checkmark & \checkmark & \checkmark & \checkmark & \checkmark \\
204 & CAVA & \texttt{case\_sum\_distrib} & F & \checkmark & \checkmark & \checkmark & \checkmark & \checkmark \\
205 & CAVA & \texttt{disj\_eq\_nota\_conv(1)} & F & \checkmark & \checkmark & \checkmark & \checkmark & \checkmark \\
206 & CAVA & \texttt{disj\_eq\_nota\_conv(2)} & F & \checkmark & \checkmark & \checkmark & \checkmark & \checkmark \\
207 & CAVA & \texttt{disj\_eq\_nota\_conv(3)} & F & \checkmark & \checkmark & \checkmark & \checkmark & \checkmark \\
208 & CAVA & \texttt{disj\_eq\_nota\_conv(4)} & F & \checkmark & \checkmark & \checkmark & \checkmark & \checkmark \\
209 & CAVA & \texttt{do\_set\_eq\_bind} & F & \checkmark & \checkmark & \checkmark & \checkmark & \checkmark \\
210 & CAVA & \texttt{do\_set\_push\_Image(2)} & F & \checkmark & \checkmark & \checkmark & \checkmark & \checkmark \\
211 & CAVA & \texttt{find\_min\_idx\_None\_conv} & F & \checkmark & \checkmark & \checkmark & \checkmark & \checkmark \\
212 & CAVA & \texttt{find\_min\_idx\_SomeD} & F & \checkmark & \checkmark & \checkmark & \checkmark & \checkmark \\
213 & CAVA & \texttt{find\_min\_idx\_SomeD\_complete} & F & \checkmark & \checkmark & \checkmark & \checkmark & \checkmark \\
214 & CAVA & \texttt{finite\_ImageI} & F & \checkmark & \checkmark & \checkmark & \checkmark & \checkmark \\
215 & CAVA & \texttt{finite\_bindI} & F & \checkmark & \checkmark & \checkmark & \checkmark & \checkmark \\
216 & CAVA & \texttt{genabled\_no\_global\_read\_indep\_o...} & U & $\times$ & \checkmark & $\times$ & $\times$ & \checkmark \\
217 & CAVA & \texttt{int\_of\_signed} & F & \checkmark & \checkmark & \checkmark & \checkmark & \checkmark \\
218 & CAVA & \texttt{int\_of\_signed\_in\_range(1)} & F & \checkmark & \checkmark & \checkmark & \checkmark & \checkmark \\
219 & CAVA & \texttt{int\_of\_signed\_in\_range(2)} & F & \checkmark & \checkmark & \checkmark & \checkmark & \checkmark \\
220 & CAVA & \texttt{is\_inv} & F & \checkmark & \checkmark & \checkmark & \checkmark & \checkmark \\
221 & CAVA & \texttt{jsys\_R\_lang\_eq} & U & \checkmark & \checkmark & $\times$ & $\times$ & \checkmark \\
222 & CAVA & \texttt{neq\_Some\_bool\_cases} & F & \checkmark & \checkmark & \checkmark & \checkmark & \checkmark \\
223 & CAVA & \texttt{pac\_en\_blocked'} & U & $\times$ & $\times$ & $\times$ & $\times$ & \checkmark \\
224 & CAVA & \texttt{pid\_enabled\_ample} & U & \checkmark & \checkmark & \checkmark & $\times$ & \checkmark \\
225 & CAVA & \texttt{reduced\_automaton} & U & $\times$ & $\times$ & $\times$ & $\times$ & \checkmark \\
226 & CAVA & \texttt{reduced\_automaton\_simps(3)} & U & $\times$ & $\times$ & $\times$ & $\times$ & \checkmark \\
227 & CAVA & \texttt{reduced\_automaton\_simps(4)} & U & $\times$ & $\times$ & $\times$ & $\times$ & $\times$ \\
228 & CAVA & \texttt{si\_inv} & F & \checkmark & \checkmark & \checkmark & \checkmark & \checkmark \\
229 & CAVA & \texttt{signed\_of\_int} & F & \checkmark & \checkmark & \checkmark & \checkmark & \checkmark \\
230 & CAVA & \texttt{signeds} & F & -- & -- & \checkmark & \checkmark & \checkmark \\
231 & CAVA & \texttt{step} & F & \checkmark & \checkmark & \checkmark & \checkmark & \checkmark \\
232 & CAVA & \texttt{sticky\_ga\_approx\_visible} & U & -- & -- & \checkmark & $\times$ & \checkmark \\
233 & CryptHOL & \texttt{if\_mono\_cong} & U & \checkmark & \checkmark & \checkmark & \checkmark & \checkmark \\
234 & Game-Based Crypto & \texttt{2} & F & -- & -- & \checkmark & $\times$ & -- \\
235 & Game-Based Crypto & \texttt{advantage\textbackslash{}<\^{}sub>1\_nonneg} & F & -- & -- & \checkmark & \checkmark & \checkmark \\
236 & Game-Based Crypto & \texttt{advantage\textbackslash{}<\^{}sub>n} & F & -- & -- & \checkmark & \checkmark & \checkmark \\
237 & Game-Based Crypto & \texttt{advantage\textbackslash{}<\^{}sub>n\_nonneg} & F & -- & -- & \checkmark & \checkmark & \checkmark \\
238 & Game-Based Crypto & \texttt{advantage\_nonneg} & F & \checkmark & \checkmark & \checkmark & \checkmark & \checkmark \\
239 & Game-Based Crypto & \texttt{asymptotic\_security\_elgamal} & U & -- & $\times$ & \checkmark & $\times$ & \checkmark \\
240 & Game-Based Crypto & \texttt{cipher\_queriesE} & F & \checkmark & \checkmark & \checkmark & \checkmark & \checkmark \\
241 & Game-Based Crypto & \texttt{cipher\_queriesI} & F & \checkmark & \checkmark & \checkmark & \checkmark & \checkmark \\
242 & Game-Based Crypto & \texttt{cipher\_queries\_empty} & F & \checkmark & \checkmark & \checkmark & \checkmark & \checkmark \\
243 & Game-Based Crypto & \texttt{cipher\_queries\_updE} & F & \checkmark & \checkmark & \checkmark & \checkmark & \checkmark \\
244 & Game-Based Crypto & \texttt{concrete\_security\_elgamal} & U & $\times$ & $\times$ & $\times$ & -- & \checkmark \\
245 & Game-Based Crypto & \texttt{decrypt} & F & -- & -- & \checkmark & -- & \checkmark \\
246 & Game-Based Crypto & \texttt{ekey\_oracle\_conv} & F & \checkmark & \checkmark & \checkmark & \checkmark & \checkmark \\
247 & Game-Based Crypto & \texttt{encrypt\_oracle} & F & \checkmark & \checkmark & \checkmark & \checkmark & \checkmark \\
248 & Game-Based Crypto & \texttt{ibounded\_byE} & F & -- & \checkmark & \checkmark & -- & \checkmark \\
249 & Game-Based Crypto & \texttt{ibounded\_byI} & F & -- & \checkmark & \checkmark & \checkmark & \checkmark \\
250 & Game-Based Crypto & \texttt{ind\_cca2} & F & \checkmark & \checkmark & \checkmark & \checkmark & \checkmark \\
251 & Game-Based Crypto & \texttt{ind\_cpa} & F & -- & -- & \checkmark & \checkmark & \checkmark \\
252 & Game-Based Crypto & \texttt{list\_cdh'} & F & -- & -- & \checkmark & -- & \checkmark \\
253 & Game-Based Crypto & \texttt{lossless\_ddh\_0} & F & \checkmark & \checkmark & \checkmark & \checkmark & \checkmark \\
254 & Game-Based Crypto & \texttt{lossless\_decrypt\_oracle} & F & \checkmark & \checkmark & \checkmark & \checkmark & \checkmark \\
255 & Game-Based Crypto & \texttt{lossless\_ekey\_oracle} & F & \checkmark & \checkmark & \checkmark & \checkmark & \checkmark \\
256 & Game-Based Crypto & \texttt{lossless\_encrypt\_oracle} & F & \checkmark & \checkmark & \checkmark & \checkmark & \checkmark \\
257 & Game-Based Crypto & \texttt{lossless\_oracle\_decrypt} & F & \checkmark & \checkmark & \checkmark & \checkmark & \checkmark \\
258 & Game-Based Crypto & \texttt{lossless\_oracle\_encrypt} & F & \checkmark & \checkmark & \checkmark & \checkmark & \checkmark \\
259 & Game-Based Crypto & \texttt{many\_single\_reduction} & U & \checkmark & \checkmark & \checkmark & -- & \checkmark \\
260 & Game-Based Crypto & \texttt{oracle\textbackslash{}<\^{}sub>1\_simps(1)} & F & -- & -- & \checkmark & -- & \checkmark \\
261 & Game-Based Crypto & \texttt{oracle\textbackslash{}<\^{}sub>n\_apply} & F & -- & -- & \checkmark & \checkmark & \checkmark \\
262 & Game-Based Crypto & \texttt{secure\_for\textbackslash{}<\^{}sub>n} & F & -- & -- & \checkmark & \checkmark & \checkmark \\
263 & Jinja & \texttt{anonymous\_lemma\_3} & F & \checkmark & \checkmark & \checkmark & -- & \checkmark \\
264 & Jinja & \texttt{confTs\_Cons1} & F & \checkmark & \checkmark & \checkmark & \checkmark & $\times$ \\
265 & Jinja & \texttt{distinct\_fst\_Cons} & F & \checkmark & \checkmark & \checkmark & \checkmark & \checkmark \\
266 & Jinja & \texttt{distinct\_fst\_Nil} & F & \checkmark & \checkmark & \checkmark & \checkmark & \checkmark \\
267 & Jinja & \texttt{eq\_order\_le} & F & \checkmark & \checkmark & \checkmark & \checkmark & \checkmark \\
268 & Jinja & \texttt{exec\_lub} & U & -- & -- & \checkmark & $\times$ & \checkmark \\
269 & Jinja & \texttt{exec\_lub\_refl} & F & \checkmark & \checkmark & \checkmark & \checkmark & \checkmark \\
270 & Jinja & \texttt{fun\_of\_simp} & F & $\times$ & $\times$ & $\times$ & \checkmark & $\times$ \\
271 & Jinja & \texttt{fun\_upds\_apply} & F & -- & \checkmark & \checkmark & -- & \checkmark \\
272 & Jinja & \texttt{map\_upds\_apply\_eq\_Some} & F & \checkmark & \checkmark & \checkmark & \checkmark & \checkmark \\
273 & Jinja & \texttt{plussub1} & F & \checkmark & \checkmark & \checkmark & \checkmark & \checkmark \\
274 & Jinja & \texttt{widens\_Cons} & F & \checkmark & \checkmark & \checkmark & \checkmark & \checkmark \\
275 & Promela & \texttt{evalCond} & U & -- & -- & \checkmark & $\times$ & \checkmark \\
276 & Promela & \texttt{evalRecvArgs} & F & -- & \checkmark & $\times$ & \checkmark & \checkmark \\
277 & Promela & \texttt{executable\_refine} & F & $\times$ & $\times$ & $\times$ & $\times$ & $\times$ \\
278 & Promela & \texttt{exprArith} & U & -- & -- & \checkmark & \checkmark & \checkmark \\
279 & Promela & \texttt{from\textbackslash{}<\^{}sub>I\_graph} & U & \checkmark & -- & \checkmark & \checkmark & \checkmark \\
280 & Promela & \texttt{liftDecl} & F & $\times$ & $\times$ & $\times$ & \checkmark & \checkmark \\
281 & Promela & \texttt{ppExpr} & F & -- & \checkmark & \checkmark & \checkmark & \checkmark \\
282 & Promela & \texttt{ppStep} & F & -- & \checkmark & \checkmark & \checkmark & \checkmark \\
283 & Promela & \texttt{printExpr} & F & \checkmark & \checkmark & \checkmark & \checkmark & \checkmark \\
284 & Promela & \texttt{replay} & U & -- & -- & $\times$ & \checkmark & \checkmark \\
285 & Promela & \texttt{replay\_code\_aux} & U & \checkmark & \checkmark & \checkmark & \checkmark & \checkmark \\
286 & Promela & \texttt{step\_foldL\_step} & U & $\times$ & $\times$ & $\times$ & $\times$ & $\times$ \\
287 & Promela & \texttt{to\textbackslash{}<\^{}sub>I\_graph} & U & -- & -- & \checkmark & \checkmark & \checkmark \\
288 & Promela & \texttt{while\_rel1} & U & -- & -- & $\times$ & \checkmark & \checkmark \\
289 & Promela & \texttt{while\_rel2} & U & -- & -- & \checkmark & $\times$ & \checkmark \\
290 & Promela & \texttt{withChannel'} & U & -- & -- & \checkmark & $\times$ & \checkmark \\
291 & Promela & \texttt{withVar'} & U & -- & \checkmark & \checkmark & $\times$ & \checkmark \\
292 & Rensets & \texttt{Term} & F & \checkmark & \checkmark & \checkmark & \checkmark & \checkmark \\
293 & Rensets & \texttt{f\_clauses\_init} & F & \checkmark & \checkmark & \checkmark & \checkmark & \checkmark \\
294 & Simpl & \texttt{CondConj} & U & $\times$ & $\times$ & \checkmark & $\times$ & \checkmark \\
295 & VeriComp & \texttt{right\_unique\_state\_behaves} & F & \checkmark & \checkmark & \checkmark & \checkmark & \checkmark \\
296 & VeriComp & \texttt{safe\_state\_behaves\_not\_wrong} & F & \checkmark & \checkmark & \checkmark & \checkmark & \checkmark \\
297 & VeriComp & \texttt{wellbehaved\_transition\_systems\_...} & F & \checkmark & \checkmark & \checkmark & \checkmark & \checkmark \\
\end{longtable}
}

\end{document}